\pdfoutput=1
\documentclass{article} 
\usepackage{iclr2027_conference,times}

\usepackage{amsmath,amsfonts,bm}

\def\eqref#1{equation~\ref{#1}}

\def\1{\bm{1}}

\DeclareMathAlphabet{\mathsfit}{\encodingdefault}{\sfdefault}{m}{sl}
\SetMathAlphabet{\mathsfit}{bold}{\encodingdefault}{\sfdefault}{bx}{n}

\usepackage{graphicx,array,booktabs,float,tabularx,longtable}
\usepackage{amsmath,amssymb}
\usepackage{algorithm}
\usepackage{algorithmic}
\usepackage[section]{placeins}
\usepackage{tikz}
\usetikzlibrary{arrows.meta,positioning,shapes.geometric,calc,fit,backgrounds}
\usepackage{url}
\usepackage[hidelinks]{hyperref} 
\renewcommand{\eqref}[1]{(\ref{#1})} 

\title{Right Feature, Right Place: Residual-Driven Construction of Cauchy-Adaptive Physics-Informed Neural Networks}

\author{%
  \parbox[t]{\dimexpr\textwidth-2\tabcolsep\relax}{%
    \centering
    {\bf Xin Li$^{1,2}$\thanks{Equal contribution.}\hspace{2.4em}%
    Yunyang Li$^{3}$\footnotemark[1]\hspace{2.4em}%
    Zhihong Jeff Xia$^{2}$\thanks{Corresponding author: \texttt{xiazh@gbu.edu.cn}.}\hspace{0.4em}}\\[6pt]
    \normalfont
    $^{1}$Dongguan University of Technology\hspace{1.4em}%
    $^{2}$Great Bay University\hspace{1.4em}%
    $^{3}$Weizhishan Technology
  }%
}

\iclrfinalcopy 
\begin{document}

\maketitle
\lhead{}
\renewcommand{\headrulewidth}{0pt}

\begin{abstract}
At finite network size, physics-informed neural networks must represent distinct spatial structures that coexist and evolve. We introduce Cauchy-Adaptive Physics-Informed Neural Networks (CAPINN), which use PDE residuals to jointly select feature families, locations, and scales from a supplied Cauchy, tanh-derived, and Gaussian dictionary. Selected geometry is frozen, coefficients are jointly refitted, and bases are reconstructed across time intervals without interior solution labels. Candidate evaluation is parallelized on GPUs. Experiments span one- and two-dimensional PDEs and structured $5$D--$100$D radial benchmarks. CAPINN reaches relative $L^2$ errors below $10^{-6}$ on Benjamin--Ono and Peregrine rational waves, and $0.023\,\%$ vector-velocity error on two-dimensional sine-lid cavity flow versus $0.152\,\%$ for parameter-matched Physics-Informed Gaussians. Controlled ablations distinguish dictionary access from effective construction: removing Cauchy features raises rational-wave errors by over three orders of magnitude, while fixed or random construction from the full dictionary leaves errors of $0.47$--$1.01$ on Benjamin--Ono and wide Peregrine at budgets where residual-guided construction reaches below $10^{-5}$. Smooth heat controls select no Cauchy features, while dominant Cauchy components on rational waves align with analytic pole trajectories withheld from training. Together, these results support compact representations built through joint adaptation of feature family and geometry to spatial structure and temporal evolution.
\end{abstract}

\addtocontents{toc}{\protect\setcounter{tocdepth}{-1}}
\section{Introduction}
\label{sec:intro}

Physics-informed neural networks (PINNs) turn governing equations and initial and boundary data into a training objective \citep{raissi2019physics}, where accuracy depends on both optimization and representation. While extensive work addresses ill-conditioning and loss-landscape pathologies \citep{krishnapriyan2021characterizing,wang2021understanding,rathore2024challenges}, building a compact representation suited to the solution matters just as much. A single PDE solution can contain smooth regions, localized peaks, and sharp transitions, and in time-dependent problems their locations, scales, and relative prominence can also change. Capturing these structures with a limited number of features raises a basic question: which feature shapes should be used, where should they be placed, and how should these choices adapt as the solution evolves?

Although Gaussian, tanh, and Cauchy networks each enjoy universal approximation and favorable theoretical approximation rates \citep{mhaskar1996neural,li2025xnet,li2025shallow}, asymptotic expressiveness alone does not ensure finite-budget PDE convergence in practice. Appendix~\ref{app:frozen-uat} summarizes the approximation background and its scope. Just as numerical methods match Fourier modes to periodic fields and rational functions to singularities \citep{nakatsukasa2018aaa,gopal2019solving}, feature shape governs how compactly a basis captures local structure: Gaussian profiles fit smooth bumps, tanh-derived profiles fit transitions, and Cauchy profiles capture rational structure and power-law tails. For example, the Benjamin--Ono soliton $u(x,t)=4v/[1+v^2(x-vt)^2]$ is represented exactly at any fixed time by one placed and scaled Cauchy feature, whose required location moves with the wave, while more complex fields combine several families. Still, a dictionary of suitable functions does not specify which ones to use or where to place them without interior solution labels.

Existing neural PDE methods adapt different parts of this representation. Adaptive activations adjust slopes or combinations of functions \citep{jagtap2020adaptive,wang2023specialized}, Physics-Informed Gaussians learn the positions and shapes of Gaussian features \citep{kang2025pig}, and Kolmogorov--Arnold architectures such as AC-PKAN combine Chebyshev polynomial layers with learnable wavelet activations and attention to counter feature-rank collapse during end-to-end gradient training \citep{zhang2026acpkan}. Meanwhile, frozen-feature solvers such as Frozen-PINN avoid gradient-descent bottlenecks by separating basis construction from coefficient fitting and renewing their bases over successive time windows, typically sampling features from a single family \citep{datar2024sampled}, while residual-guided greedy methods use the governing equation to expand an approximation space \citep{dang2024adaptive,siegel2023greedy}. These developments motivate studying family choice and geometric placement together within a constructive frozen-feature framework: can the equation residual select useful functions from several families and configure them as the solution develops? The aim is to turn a rich candidate dictionary into a compact representation through choices made during the solve.

We introduce the Cauchy-Adaptive Physics-Informed Neural Network (CAPINN), which constructs compact bases from Cauchy, tanh-derived, and Gaussian blocks over successive time intervals. On each interval, candidate blocks are scored in parallel on GPUs by their residual reduction orthogonal to the current basis, locally refined in location and scale, frozen in geometry, and accepted when a joint coefficient refit reduces the objective, with an independent residual grid selecting the retained prefix before propagating to the next interval.

Across one- and two-dimensional PDEs and structured $5$D--$100$D radial benchmarks, family ablations show large gains from Cauchy enrichment on rational waves and algebraic profiles alongside smooth and front-dominated controls where Gaussian or tanh bases excel, while matched-capacity construction tests show that dictionary access alone leaves order-one errors under static or random placement. Two-dimensional cavity flow, $5$D--$100$D radial PDEs, and time-dependent reaction dynamics further demonstrate spatial and temporal adaptation of mixed-family bases, exploratory tests examine regularized branch profiles and 1D Airy and Bessel equations, and on rational waves the dominant Cauchy blocks align with withheld analytic pole trajectories.

Our contributions are threefold:

\begin{enumerate}
\item \textbf{Residual-guided heterogeneous construction.} CAPINN selects feature families and refines their geometry within a common construction process, with frozen accepted features, joint coefficient fitting, and adaptation across time intervals.
\item \textbf{Controlled evidence for joint adaptation.} Family ablations and matched-capacity construction experiments establish the complementary roles of dictionary enrichment and geometric refinement; spatial and temporal studies show how the selected representation changes with solution structure.
\item \textbf{Accurate, interpretable, and practical solvers.} We demonstrate the method across one-, two-, and structured high-dimensional PDEs, quantify empirical pole alignment, and accelerate construction through GPU candidate evaluation.
\end{enumerate}

\section{Related work}
\label{sec:related}
\textbf{Frozen-feature and constructive PDE solvers.}
Physics-informed extreme learning machines approximate PDE solutions by fitting output coefficients over fixed hidden features \citep{dwivedi2020pielm}. Local extreme learning machines and random-feature methods extend this approach through domain decomposition and alternative feature constructions \citep{dong2021local,chen2022bridging}. Frozen-PINN combines frozen spatial features with causal time integration and supports solution-aware sampling and basis renewal across time windows \citep{datar2024sampled}. AG-RaNN uses residual information to grow randomized networks \citep{dang2024adaptive}, while IFeF-PINN separates feature construction from coefficient regression \citep{wu2025ifef}. While these solvers typically sample features from a single activation family, CAPINN builds on their separation of basis construction and coefficient fitting to select and locally refine blocks across multiple analytic families.

\textbf{Greedy approximation and neural PDE training.}
Orthogonal matching pursuit selects dictionary elements through residual correlation and jointly refits their coefficients \citep{pati1993omp,tropp2004greed}. Block methods select groups of functions together \citep{eldar2010block}. Orthogonal least squares ranks candidates by the residual decrease after refitting, accounting for overlap with the current approximation space \citep{soussen2013joint}. \citet{siegel2023greedy} develop greedy training algorithms for neural PDE approximation and establish convergence results. This line of work connects dictionary-based approximation with constructive neural PDE solvers; we pair Block-OLS subspace scoring with per-family coordinate refinement before freezing each accepted block.

\textbf{Adaptive activations and structured neural representations.}
Adaptive activation functions learn slopes to improve training \citep{jagtap2020adaptive}. Specialized activation learning optimizes combinations of candidate functions and their slopes \citep{wang2023specialized}, while Kronecker networks provide a framework for adaptive activations, including Rowdy functions \citep{jagtap2022kronecker}. Physics-Informed Gaussians learn the positions and shapes of Gaussian features \citep{kang2025pig}. Addressing Jacobian rank diminution and derivative stiffness in stacked Chebyshev Kolmogorov--Arnold layers, AC-PKAN combines Chebyshev-based Kolmogorov--Arnold layers with learnable wavelet activations, internal attention, and residual-gradient loss weighting \citep{zhang2026acpkan}. Rather than training adaptive activations, single-family Gaussian centers, or Chebyshev--wavelet KAN layers end to end by gradient descent, CAPINN constructs a compact basis from a heterogeneous dictionary and freezes accepted geometry during coefficient refits.

\textbf{Rational approximation and analytic structure.}
Cauchy activations and XNet introduce rational neural building blocks with universal approximation and analytic-function approximation results \citep{li2025xnet,li2025shallow}. Classical ridge-network theory also relates approximation rates to target smoothness, analyticity, and input dimension \citep{mhaskar1996neural}. Related numerical methods exploit singularity structure directly. AAA constructs rational approximants from function samples \citep{nakatsukasa2018aaa}, while rational Laplace solvers place poles near corner singularities and fit coefficients from boundary data \citep{gopal2019solving}. Combining singularity-resolving rational functions with a smooth approximation space can improve accuracy and convergence \citep{herremans2023resolution}. Rational neural networks have also been developed for numerical analytic continuation and tracking complex singularities \citep{derevianko2026rational}. These approaches connect approximation quality and interpretable geometric parameters with analytic structure; in our forward PDE setting, Cauchy center and scale parameters are selected directly from the real-axis equation residual without interior solution samples.

\textbf{Adaptive sampling, quadrature, and evaluation.}
The accuracy of physics-informed solvers also depends on how the training objective is evaluated. RAD and RAR-D adapt collocation distributions using residual information \citep{wu2023sampling}. R3 uses retain--resample--release sampling to address propagation failures \citep{daw2023r3}, and LearnQuad learns problem-adapted quadrature rules \citep{pal2025learnquad}. PDEBench and PINNacle provide broad evaluation suites spanning different equations and solution regimes \citep{takamoto2022pdebench,hao2024pinnacle}. \citet{mcgreivy2024weak} further emphasize the importance of strong baselines and careful comparisons. These studies motivate evaluating representation, sampling, optimization, and computational cost together when assessing neural PDE solvers.

\section{Method}
\label{sec:method}

\subsection{Heterogeneous representation on time intervals}
\label{sec:features}

We consider evolution equations $u_t=\mathcal N[u]$ with prescribed initial and boundary conditions, where $\mathcal N$ may be nonlinear or nonlocal. To adapt the representation as the solution evolves, CAPINN constructs a new spatial basis on each time interval $I_s=[t_s,t_{s+1}]$. Within an interval, accepted feature geometry is fixed and the coefficients vary with time. In one spatial dimension, the resulting representation is

\begin{equation}
u_s(x,t) = b(x,t) +\sum_{\ell=1}^{q}\beta_{s\ell}(t)\psi_\ell(x) +\sum_{k=1}^{K_s} \mathbf a_{sk}(t)^\top \boldsymbol\phi_{f_{sk}}(x;c_{sk},d_{sk}).
\label{eq:ansatz}
\end{equation}

Here $b$ is a prescribed background and $\psi_\ell$ are shared spatial functions. Each selected block $\boldsymbol\phi_f(x;c,d)$ consists of two basis functions from the same family, sharing a center $c$ and scale $d>0$. The two functions have separate time-dependent coefficients and are selected together as one block. Once a block is accepted, its hidden-layer parameters---feature family, center, and scale---are held fixed within the interval, while its output coefficients remain trainable and are jointly refitted with those of all previously accepted blocks.

We expand each time-dependent coefficient in $M$ Chebyshev polynomials $T_m(\tau)$, $m=0,\ldots,M-1$, with $\tau=2(t-t_s)/(t_{s+1}-t_s)-1$. A representation with $K_s$ selected blocks and $q$ shared functions therefore has $M(2K_s+q)$ fitted coefficients per real output component. Feature geometry is counted separately.

We use a dictionary of Cauchy, tanh-derived, and Gaussian blocks, providing rational profiles with algebraic decay, transitions, and smooth localized profiles, respectively. Each candidate is specified by its family $f$, center $c$, and scale $d$. Section~\ref{sec:selection} describes how residual-based scoring and local refinement determine these choices. Explicit one-dimensional channel definitions and their periodic variants are given in Appendix~\ref{app:dictionary}. For steady PDEs, we use time-independent coefficients and the same residual-guided spatial construction without incoming-state fitting or interval propagation.

This separation of hidden-feature construction and output-weight fitting is motivated by constructive approximation results (Appendix~\ref{app:frozen-uat}). CAPINN builds a compact feature representation through residual-guided selection and refinement, followed by coefficient-only fitting.

\subsection{Residual-guided network construction}
\label{sec:selection}

\begin{figure}[!htb]
\centering
\includegraphics[width=\textwidth]{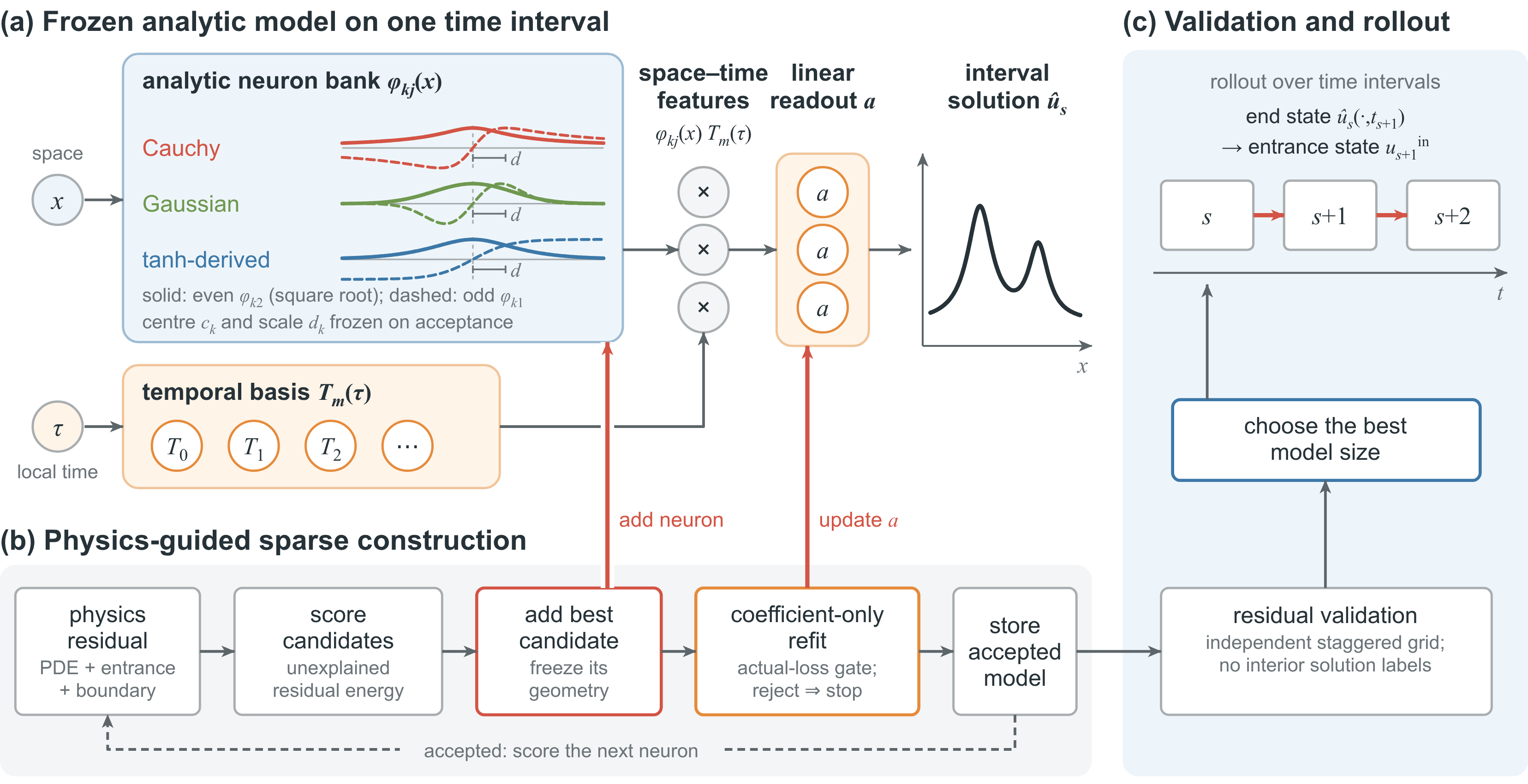}
\caption{Residual-guided construction on one time interval $I_s$: entrance initialization (Step~1), coarse Block-OLS scoring (Step~2), local $(c,d)$ refinement (Step~3), frozen-geometry coefficient refitting with an acceptance test (Step~4), and independent residual validation before propagating the endpoint to $I_{s+1}$ (Step~5).}
\label{fig:method}
\end{figure}

\textbf{Dictionary and objective.} Figure~\ref{fig:method} and Algorithm~\ref{alg:method} summarize how CAPINN grows the basis on each interval $I_s$. Each family starts from a prescribed candidate pool of centers and scales (Appendix~\ref{app:experiments}). With collocation sets $X^{\mathrm{pde}},X^{\mathrm{in}},X^{\mathrm{bc}}$ for the PDE, incoming state, and boundary constraints and fixed weights, we define

\begin{equation}
R_s(a)= \begin{bmatrix} \omega_{\mathrm{pde}}(\partial_tu_s-\mathcal N[u_s])|_{X^{\mathrm{pde}}}\\ \omega_{\mathrm{in}}(u_s-u_s^{\mathrm{in}})|_{X^{\mathrm{in}}}\\ \omega_{\mathrm{bc}}(\mathcal Bu_s-g)|_{X^{\mathrm{bc}}} \end{bmatrix}, \qquad L_s(a)=\|R_s(a)\|_2^2,
\label{eq:residual}
\end{equation}

where $a$ collects all fitted coefficients, including those of the shared functions, and $\mathcal Bu_s=g$ denotes the boundary conditions. Construction and validation use no interior solution labels.

\begin{algorithm}[!t]
\caption{Residual-guided block construction on time intervals}
\label{alg:method}
\begin{algorithmic}[1]
\REQUIRE PDE and initial/boundary data; families $\mathcal F$ and candidate pools; block cap $K$; $\varepsilon,\eta$
\FOR{each interval $I_s$}
  \STATE Obtain the incoming state from the initial condition or preceding predicted endpoint.
  \STATE Fit shared functions; select and refine an entrance block; freeze its geometry.
  \STATE Jointly refit coefficients on $L_s$; store the first prefix.
  \WHILE{block count $<K$ and residual tolerance is not met}
    \STATE Score coarse candidates using $S(C)$ in~\eqref{eq:score}.
    \STATE Refine the best candidate within each family; select the best refined block.
    \STATE Tentatively add it with fixed geometry; jointly refit all coefficients.
    \IF{$L_s(a_{\mathrm{trial}})\geq\eta L_s(a)$} \STATE \textbf{break} \ENDIF
    \STATE Accept the block and coefficients; store the accepted prefix.
  \ENDWHILE
  \STATE Retain the prefix minimizing independent validation residual; propagate its endpoint.
\ENDFOR
\end{algorithmic}
\end{algorithm}

\textbf{Step 1: Entrance initialization.} We fit the shared spatial functions to the incoming state $u_s^{\mathrm{in}}$, then select and locally refine one initial block to approximate the remaining entrance residual. Its geometry is frozen, all coefficients are refitted against the full objective $L_s$, and the resulting model is stored as the first prefix. The incoming state is the prescribed initial condition on the first interval and the preceding interval's endpoint prediction thereafter.

\textbf{Step 2: Coarse candidate scoring.} A useful new block should explain residual directions that cannot already be adjusted through the current coefficients. Let $r=R_s(a)$ and $J_{\mathcal V}=\partial R_s/\partial a$ for the current basis $\mathcal V$. A candidate block contributes residual-response columns $C$, evaluated at zero new coefficients using the current linearization for nonlinear PDEs. Writing $P_A$ for the orthogonal projector onto the column space of $A$, we define

\begin{equation}
r_\perp=(I-P_{J_{\mathcal V}})r,\qquad C_\perp=(I-P_{J_{\mathcal V}})C,\qquad S(C)=\|P_{C_\perp}r_\perp\|_2^2.
\label{eq:score}
\end{equation}

This Block-OLS criterion accounts for overlap with the existing span \citep{soussen2013joint}. For linear residuals, exact projections, and an exact least-squares current fit, $S(C)$ equals the decrease in squared residual after adding the block and refitting. For nonlinear residuals, it measures the additional reduction available in the local linearized problem. Appendix~\ref{app:selection} gives the projection identity and its assumptions.

\textbf{Step 3: Local coordinate refinement.} We locally refine the geometry of the highest-scoring coarse candidate within each family. In the one-dimensional implementation, refinement uses four $3\times3$ search rounds in center and log-scale, halving the search increments at each round. Multidimensional parameterizations use problem-specific refinement settings. The refined candidates are compared using the same score, and the overall winner is selected. Family choice therefore depends on the contribution achievable at its refined location and scale.

\textbf{Step 4: Coefficient refitting and acceptance.} We tentatively add the winning block, freeze its geometry, and jointly refit all output coefficients. Linear problems use least squares; nonlinear problems use coefficient-only Gauss--Newton iterations with step-size control and truncated-SVD solves. The addition is accepted when

\begin{equation}
L_s(a_{\mathrm{trial}})<\eta L_s(a), \qquad \eta=0.995.
\label{eq:accept}
\end{equation}

This checks the proposed block against the actual objective. Accepted models are stored as successive prefixes. Steps 2--4 repeat until the block cap or residual tolerance is reached, or an addition fails the acceptance test.

\textbf{Step 5: Validation and propagation.} We evaluate the stored prefixes on an independent residual grid. For the one-dimensional time-dependent implementation, this grid is staggered in space and uses one additional time node. The prefix with the lowest validation residual is retained, and its endpoint prediction initializes the next interval.

\textbf{Computation.} Within each growth step, candidate blocks are evaluated against the same current residual and Jacobian, allowing their scores to be computed in parallel. Candidate evaluation, scoring, and local refinement dominate the measured single-thread construction cost, while coefficient refitting is performed only for the winning candidate. The GPU implementation used for the one-dimensional benchmarks uses a top-32 shortlist per family before explicit projection scoring. The shortlist is an implementation approximation to full-pool scoring. Problem-specific numerical settings are listed in Appendix~\ref{app:experiments}.

\FloatBarrier
\section{Experiments}
\label{sec:experiments}
{\setlength{\textfloatsep}{8pt plus 2pt minus 2pt}
\setlength{\floatsep}{6pt plus 2pt minus 2pt}
\setlength{\intextsep}{6pt plus 2pt minus 2pt}
We evaluate CAPINN against Vanilla PINN \citep{raissi2019physics}, Frozen-PINN \citep{datar2024sampled}, Physics-Informed Gaussians (PIG; \citealp{kang2025pig}), and matched published baselines across 1D and multidimensional PDEs, plus heavy-tailed flow matching. All solves use only initial and boundary data and are scored on separate test grids against exact or spectral references (Appendix~\ref{app:experiments}).

\subsection{Results on benchmark PDEs}
\label{sec:experiment-benchmarks}

\begin{table}[!htb]
\centering
\caption{Relative $L^2$ error over space and time (amplitude $|u|$ for Peregrine-C; grids in Table~\ref{tab:scoring-grids}; per-method runtimes in Table~\ref{tab:wall-time}). Published: ESA \citep{hu2025esa}, vRBA \citep{toscano2026variational}, AC-PKAN \citep{zhang2026acpkan}, Allen--Cahn PIG \citep{kang2025pig}. $\dagger$: not converged; n/a: unsupported by Frozen-PINN.}
\label{tab:benchmark-results}
{\footnotesize
\renewcommand{\arraystretch}{0.94}
\setlength{\tabcolsep}{3.6pt}
\begin{tabular}{@{}lrrrrll@{}}
\toprule
Problem & CAPINN & Vanilla PINN & Frozen-PINN & PIG & Published & Num.\ ref. \\
\midrule
Peregrine (conv.) & \textbf{5.77e-7} & 2.32e-5 & n/a & 2.84e-3 & 2.48e-5 ESA & 8.0e-9 \\
Peregrine (wide) & \textbf{4.23e-7} & 5.66e-1$^\dagger$ & n/a & 5.20e-1$^\dagger$ & --- & 6.3e-9 \\
Benjamin--Ono & \textbf{4.22e-7} & 6.97e-2 & n/a & 7.21e-1$^\dagger$ & --- & 2.6e-6 \\
Voigt & \textbf{6.74e-6} & 3.77e-3 & n/a & 1.57e-3 & --- & 2.7e-6 \\
Periodic heat & \textbf{4.87e-9} & 4.69e-5 & 2.1e-5 & 1.85e-4 & --- & 8.2e-16 \\
Michelson--Sivashinsky & \textbf{1.34e-3} & 8.45e-1$^\dagger$ & n/a & 9.88e-1$^\dagger$ & --- & 1.7e-11 \\
Burgers & 3.91e-6 & 9.91e-4 & 3.43e-7 & 1.15e-1$^\dagger$ & \textbf{8.25e-9} vRBA & 1.40e-6 \\
Allen--Cahn & 4.05e-5 & 9.92e-1$^\dagger$ & 6.23e-3 & 1.04e-4 & \textbf{1.88e-6} vRBA & 3.71e-6 \\
1D-Reaction & \textbf{6.07e-5} & 1.99e-2 & 1.66e-4 & 1.04e-2 & 9.69e-2 AC-PKAN & --- \\
1D-Wave & \textbf{2.08e-6} & 4.47e-1$^\dagger$ & 4.62e-6 & 7.50e-1$^\dagger$ & 1.10e-3 AC-PKAN & --- \\
\bottomrule
\end{tabular}}
\end{table}

Table~\ref{tab:benchmark-results} reports ten benchmark problems under the recorded settings (Appendix~\ref{app:capinn-settings}; per-method runtimes in Table~\ref{tab:wall-time}). CAPINN reaches relative $L^2$ errors below $10^{-6}$ on both Peregrine boxes and Benjamin--Ono, $6.7\times10^{-6}$ on Voigt ($10$--$29\,\mathrm{s}$), $4.9\times10^{-9}$ on periodic heat ($8.3\,\mathrm{s}$), and $6.1\times10^{-5}$ and $2.1\times10^{-6}$ on 1D-Reaction and 1D-Wave ($7.2$--$11.3\,\mathrm{s}$). Michelson--Sivashinsky is the least accurate case at $1.34\times10^{-3}$, and on the steep non-rational fronts of Burgers and Allen--Cahn, Frozen-PINN ($3.43\times10^{-7}$ in $3.3\,\mathrm{s}$) and vRBA achieve lower errors.

\textbf{Runtime scaling, baseline sweeps, and sensitivity (Appendices~\ref{app:sensitivity}--\ref{app:multiseed-rad}).} Candidate screening and local refinement account for $83.6\%$--$99.4\%$ of single-thread fitting time (Appendix~\ref{app:cost-scaling}); parallel float64 GPU evaluation (top-32 shortlist per family) speeds up the eight-problem suite by $37.4\times$ ($17{,}759\,\mathrm{s}\to474\,\mathrm{s}$; $102.7\times$ on Benjamin--Ono, $88.2\times$ on Voigt), selecting the identical basis on all $127/127$ intervals of rows 1--5 and staying within $0.67\times$--$1.05\times$ of full-pool CPU error on rows 6--8 (Table~\ref{tab:cpu-gpu-parity}). An 89-run GPU sensitivity study (Appendix~\ref{app:sensitivity}) shows that accuracy stays in the $10^{-7}$ range under up to $512\times$ wider candidate scale brackets once $w_{\min}$ resolves the finest feature scale, and that acceptance stopping halts at $5.00$ and $4.79$ mean blocks per interval on Benjamin--Ono and wide Peregrine across all tested caps. Multi-seed baseline evaluations, periodic PIG resampling, temporal RAD and RAR-D on Benjamin--Ono ($1.62\times10^{-3}$ and $3.59\times10^{-3}$ under a $3{,}600\,\mathrm{s}$ GPU cap), and bidirectional AC-PKAN transfer are reported in Appendix~\ref{app:multiseed-rad}.

\subsection{Basis-family and construction ablations}
\label{sec:experiment-ablation}
\label{sec:experiment-control}
\label{sec:experiment-cases}
\label{sec:case-error-patterns}

\begin{table}[!htb]
\centering
\caption{Matched basis-family ablations (relative $L^2$ error). ``No C'' allows tanh-derived and Gaussian blocks; heat uses the untuned setting here. C/T/G gives selected Cauchy/tanh/Gaussian blocks summed over intervals.}
\label{tab:main-family-ablation}
{\footnotesize
\renewcommand{\arraystretch}{0.94}
\setlength{\tabcolsep}{4.5pt}
\begin{tabular}{@{}lrrrrrr@{}}
\toprule
Problem & Cauchy & tanh & Gaussian & No C & Mixed & C/T/G \\
\midrule
Peregrine, wide & \textbf{4.13e-7} & 1.22e-3 & 3.24e-2 & 2.08e-3 & 4.23e-7 & 109/3/3 \\
Benjamin--Ono & \textbf{4.22e-7} & 4.52e-4 & 2.55e-3 & 5.93e-4 & \textbf{4.22e-7} & 275/0/0 \\
Voigt, $t\in[0,2]$ & 5.19e-5 & 2.65e-4 & 8.54e-4 & 2.32e-4 & \textbf{6.74e-6} & 85/31/87 \\
Periodic heat & 2.85e-5 & 9.47e-7 & \textbf{3.23e-7} & \textbf{3.23e-7} & \textbf{3.23e-7} & 0/0/72 \\
\bottomrule
\end{tabular}}
\end{table}

\begin{table}[!htb]
\centering
\caption{Matched-capacity construction at exact per-interval block count $K$ ($154$, $77$, and $189$ linear coefficients): whole-field relative $L^2$ error under a common coarse entrance procedure and refitting (5-seed mean $\pm$ SD for Random; Appendix~\ref{app:construction-controls}).}
\label{tab:fixed-budget-construction}
{\footnotesize
\renewcommand{\arraystretch}{0.94}
\setlength{\tabcolsep}{2.7pt}
\begin{tabular}{@{}lrrrrr@{}}
\toprule
Problem (budget) & Fixed pool & Random (5 seeds) & Block-OLS & Block-OLS + refine & Gain vs.\ random \\
\midrule
Peregrine, wide ($K=5$) & 4.69e-1 & 4.75e-1 $\pm$ 1.11e-2 & 1.16e-3 & \textbf{1.46e-6} & 3.24e+5$\times$ \\
Benjamin--Ono ($K=5$) & 9.29e-1 & 1.01e+0 $\pm$ 3.29e-2 & 2.91e-2 & \textbf{8.52e-6} & 1.18e+5$\times$ \\
Voigt ($K=13$) & 1.23e-1 & 1.14e-1 $\pm$ 1.88e-2 & 3.19e-5 & \textbf{2.60e-5} & 4.41e+3$\times$ \\
\bottomrule
\end{tabular}}
\end{table}

\textbf{Dictionary composition, geometric refinement, and temporal renewal.} Varying the allowed families at a fixed block cap (Table~\ref{tab:main-family-ablation}) shows that removing Cauchy raises error by $1{,}404\times$ on Benjamin--Ono and $4{,}900\times$ on wide Peregrine ($1{,}119\times$ and $24.9\times$ on Benjamin--Ono and Voigt under a shared padded-FFT nonlocal operator; Appendix~\ref{app:construction-controls}), mixing all three improves Voigt by $7.7\times$ over any single family, and periodic heat selects only Gaussians (0/0/72; other problems in Appendix~\ref{app:experiments}). Access to the three-family dictionary is not enough on its own (Table~\ref{tab:fixed-budget-construction}). At a locked per-interval budget $K$, static or random placement from the same pool leaves $0.11$--$1.01$ error. Block-OLS scoring (Step~2) lowers error by $35\times$--$3{,}584\times$, and local $(c,d)$ refinement (Step~3) lowers it by another $790\times$ on wide Peregrine and $3{,}414\times$ on Benjamin--Ono ($1.23\times$ on stationary Voigt, whose $x=0$ center already lies on the coarse grid; Appendix~\ref{app:construction-controls}). Across time intervals on 1D-Reaction, basis renewal shifts both family mixture ($19/47/93$ line and $42/50/65$ periodic C/T/G blocks) and scale, broadening median Gaussian width from $0.56$ to $2.46$ as the plateau expands (Appendix~\ref{app:tail-and-poles}). In exploratory tests beyond simple poles (Appendix~\ref{app:extended-1d}), multiscale Cauchy superpositions approximate regularized $\log(r^2+\varepsilon^2)$, $(r^2+\varepsilon^2)^{1/2}$, and $(r^2+\varepsilon^2)^{1/4}$ profiles to $10^{-9}$ at $K=32$ ($12\times$--$535\times$ below No~C), while on 1D Airy and Bessel equations unchanged CAPINN reaches $6.9\times10^{-6}$ across the Airy turning point and optional Airy/Bessel blocks reach $2.5\times10^{-10}$ and $6.0\times10^{-14}$ on Airy and Helmholtz.

\begin{figure}[!htb]\centering
\includegraphics[width=\textwidth]{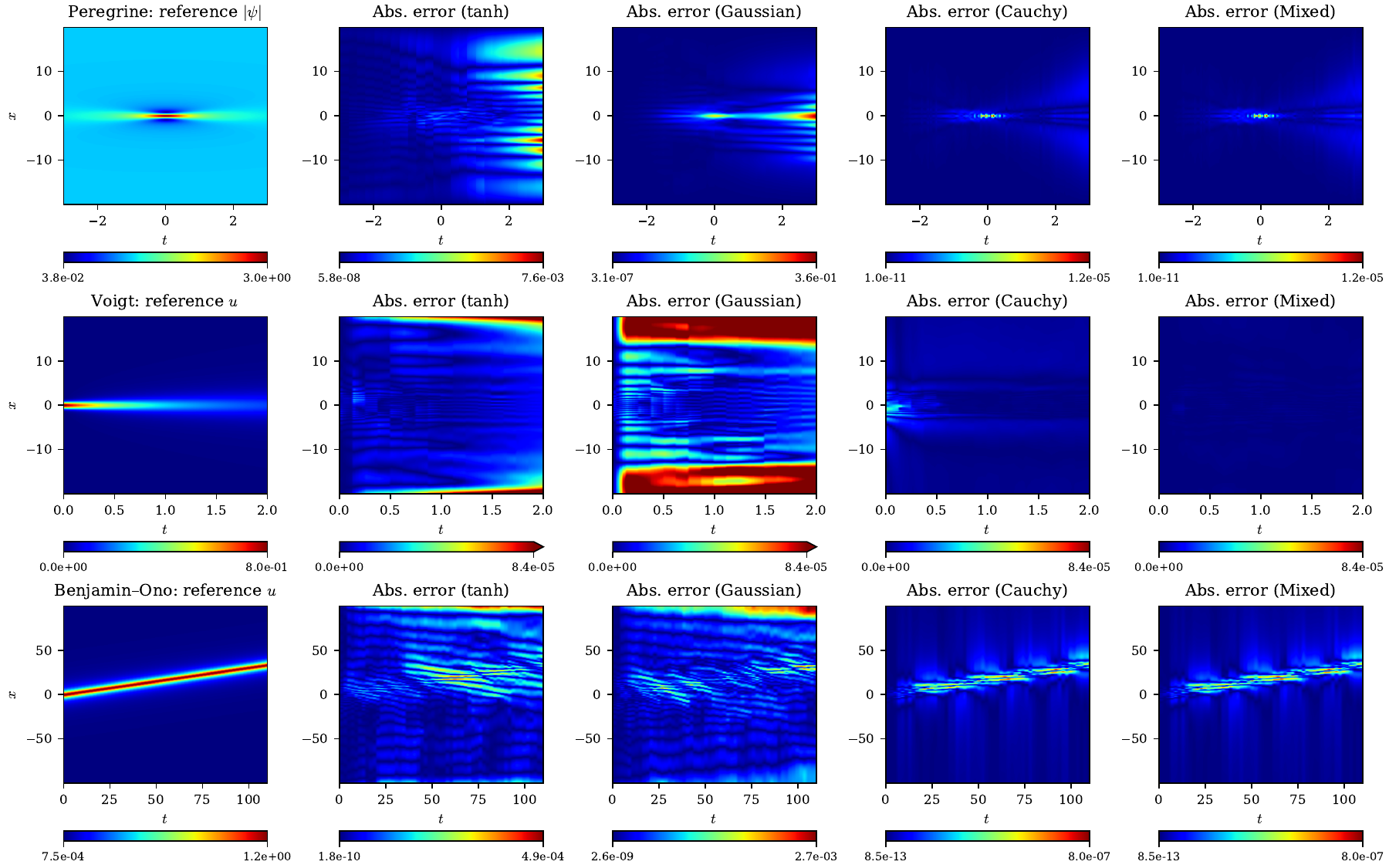}
\caption{Reference fields and absolute errors for wide-box Peregrine (top), Voigt (middle), and Benjamin--Ono (bottom). Peregrine displays reference amplitude and complex-field error. Color scales are linear and individual, except Voigt errors share a scale capped at the tanh 99th percentile ($8.4\times10^{-5}$).}
\label{fig:case-errors}
\end{figure}

\begin{table}[!htb]
\centering
\caption{Regional relative $L^2$ errors across core, mid-tail, and far-tail zones on Figure~\ref{fig:case-errors} (Peregrine $\psi-e^{\mathrm{i}t}$, $|x|\le2,>2,>5$; BO $\xi=x-0.3t$, $|\xi|\le10,>10,>20$; Voigt $|x|\le5,>5,>10$; Appendix~\ref{app:tail-and-poles}).}
\label{tab:tail-progression}
{\footnotesize
\renewcommand{\arraystretch}{0.90}
\setlength{\tabcolsep}{4.0pt}
\begin{tabular}{@{}llrrrrr@{}}
\toprule
Problem & Method / arm & Whole-field & Core & Mid-tail & Far-tail & Far / Core \\
\midrule
Peregrine, wide & CAPINN Mixed & \textbf{4.23e-7} & \textbf{9.52e-7} & \textbf{2.59e-6} & \textbf{5.40e-6} & 5.7$\times$ \\
 & CAPINN No C & 2.08e-3 & 3.39e-3 & 1.67e-2 & 4.20e-2 & 12.4$\times$ \\
Benjamin--Ono & CAPINN Mixed & \textbf{4.22e-7} & \textbf{3.70e-7} & \textbf{1.77e-6} & \textbf{3.35e-6} & 9.1$\times$ \\
 & CAPINN No C & 5.93e-4 & 3.04e-4 & 4.34e-3 & 1.05e-2 & 34.5$\times$ \\
 & PINN + RAD (3 seeds) & 1.62e-3 & 1.45e-3 & 6.23e-3 & 1.35e-2 & 9.3$\times$ \\
Voigt, $t\in[0,2]$ & CAPINN Mixed & \textbf{6.74e-6} & \textbf{3.91e-6} & \textbf{9.36e-5} & \textbf{2.32e-4} & 59.4$\times$ \\
 & CAPINN Cauchy & 5.19e-5 & 4.37e-5 & 4.79e-4 & 1.08e-3 & 24.7$\times$ \\
 & CAPINN No C & 2.32e-4 & 3.72e-5 & 3.90e-3 & 1.11e-2 & 300$\times$ \\
 & CAPINN Gaussian & 8.54e-4 & 8.49e-5 & 1.45e-2 & 4.17e-2 & 491$\times$ \\
\bottomrule
\end{tabular}}
\end{table}

\textbf{Spatial error patterns.} Figure~\ref{fig:case-errors} and Table~\ref{tab:tail-progression} compare spatial errors across the core and algebraic tails. On Peregrine, Gaussian errors concentrate near the core and remain visible in the tails, while tanh develops far-field oscillations; on Benjamin--Ono, both leave errors across the domain. On Voigt ($G_\sigma*P_{\gamma t}$, with a Gaussian core and $\gamma t/(\pi x^2)$ tails), Gaussian and No~C fit the core ($|x|\le5$) slightly better than Cauchy alone ($3.72\times10^{-5}$ vs.\ $4.37\times10^{-5}$), but their relative errors jump by $491\times$ and $300\times$ in the far tail ($|x|>10$). Cauchy alone resolves the tail ($1.08\times10^{-3}$) but leaves larger core errors, whereas Mixed CAPINN achieves the lowest error in every spatial zone ($48\times$ below No~C in the Voigt far tail, $3{,}126\times$ on Benjamin--Ono, and $7{,}780\times$ on wide Peregrine; Appendix~\ref{app:tail-and-poles}).

\subsection{Empirical pole alignment and multidimensional PDEs}
\label{sec:case-pole-geometry}
\label{sec:experiment-2d}

\begin{figure}[!htb]\centering
\includegraphics[width=0.96\textwidth]{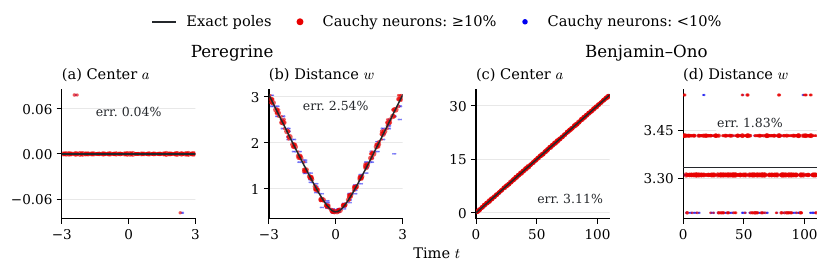}
\caption{Cauchy-block pole geometry in the mixed models: Peregrine center and pole distance (left), then Benjamin--Ono center and pole distance (right). Black curves are exact trajectories used only after fitting. Red points have contribution share $q_j\geq0.1$ and blue points have $q_j<0.1$, where $q_j=\|v_j\|_{L^2}/\sum_k\|v_k\|_{L^2}$; annotations give contribution-weighted mean errors normalized by exact pole depth.}
\label{fig:pole-geometry}
\end{figure}

\textbf{Empirical pole alignment.} Figure~\ref{fig:pole-geometry} compares the selected Cauchy geometry directly with the solution's pole structure. For a Cauchy block with poles $z=a\pm\mathrm{i}w$, the center $a$ and width $w$ can be compared post hoc with the exact pole's real part and distance from the real axis (Appendix~\ref{app:structure}). Blocks with larger fitted contributions ($q_j\ge0.1$, carrying $91.5\%$ and $90.6\%$ of the summed contribution norm) align closely with $(0,\tfrac12\sqrt{1+4t^2})$ on Peregrine ($0.04\%$ in center, $2.54\%$ in distance) and lie near $(x_0+ct,1/c)$ on Benjamin--Ono ($3.11\%$ in center, $1.83\%$ in distance; Appendix~\ref{app:tail-and-poles}). The Benjamin--Ono widths form several bands, so this second agreement is approximate. Related work fits rational networks to numerical solutions to track singularities \citep{derevianko2026rational}; here the plotted parameters are selected during the PDE solve.

\begin{table}[!htb]
\centering
\caption{Two-dimensional PDEs (relative $L^2$ error in $\%$; Appendix~\ref{app:2d-pdes}). Top: sine-lid NS speed error against COMSOL (\citealp[Table~1]{shishehbor2024pgcan}; PIG from \citealp[App.~A.7]{kang2025pig}). Bottom: local 2D controls (sine-lid $193^2$ FEM128, $1{,}290$ vs.\ $1{,}291$ scalars; unit-lid $193^2$ FEM96 and KP-I full-time error, 3 seeds).}
\label{tab:ns-2d}
{\footnotesize
\renewcommand{\arraystretch}{0.90}
\setlength{\tabcolsep}{4.2pt}
\begin{tabular}{@{}lrrrrrr@{}}
\toprule
Sine-lid NS benchmark (COMSOL ref.) & CAPINN & PINN & M4 & PIXEL & PGCAN & PIG \\
\midrule
$\mathrm{Re}=100$ & \textbf{0.0279} & 3.84 & 1.19 & 25.6 & 0.122 & 0.0404 \\
$\mathrm{Re}=500$ & 1.45 & 66.1 & 27.9 & 62.5 & \textbf{1.42} & --- \\
\bottomrule
\end{tabular}
\par\vspace{2pt}
\setlength{\tabcolsep}{3.8pt}
\begin{tabular}{@{}lrrrrr@{}}
\toprule
Matched local 2D control & Cauchy & Mixed & Gaussian & Comparator baseline & Gain \\
\midrule
Sine-lid NS, $\mathrm{Re}=100$ & --- & \textbf{0.0228} & --- & $0.1518\pm0.0104$ (2D PIG) & $6.65\times$ \\
Unit-lid NS, $\mathrm{Re}=100$ & \textbf{2.83$\,\pm\,$0.07} & $3.49\pm0.66$ & $5.51\pm0.60$ & $8.93$ (Fixed Gauss.) & $3.16\times$ \\
$(2+1)$D KP-I lump & \textbf{0.335$\,\pm\,$0.018} & --- & $5.30\pm1.62$ & $2.78\pm1.23$ (Fixed-IC C) & $15.8\times$ \\
\bottomrule
\end{tabular}}
\end{table}

\begin{figure}[!htb]\centering
\includegraphics[width=\textwidth]{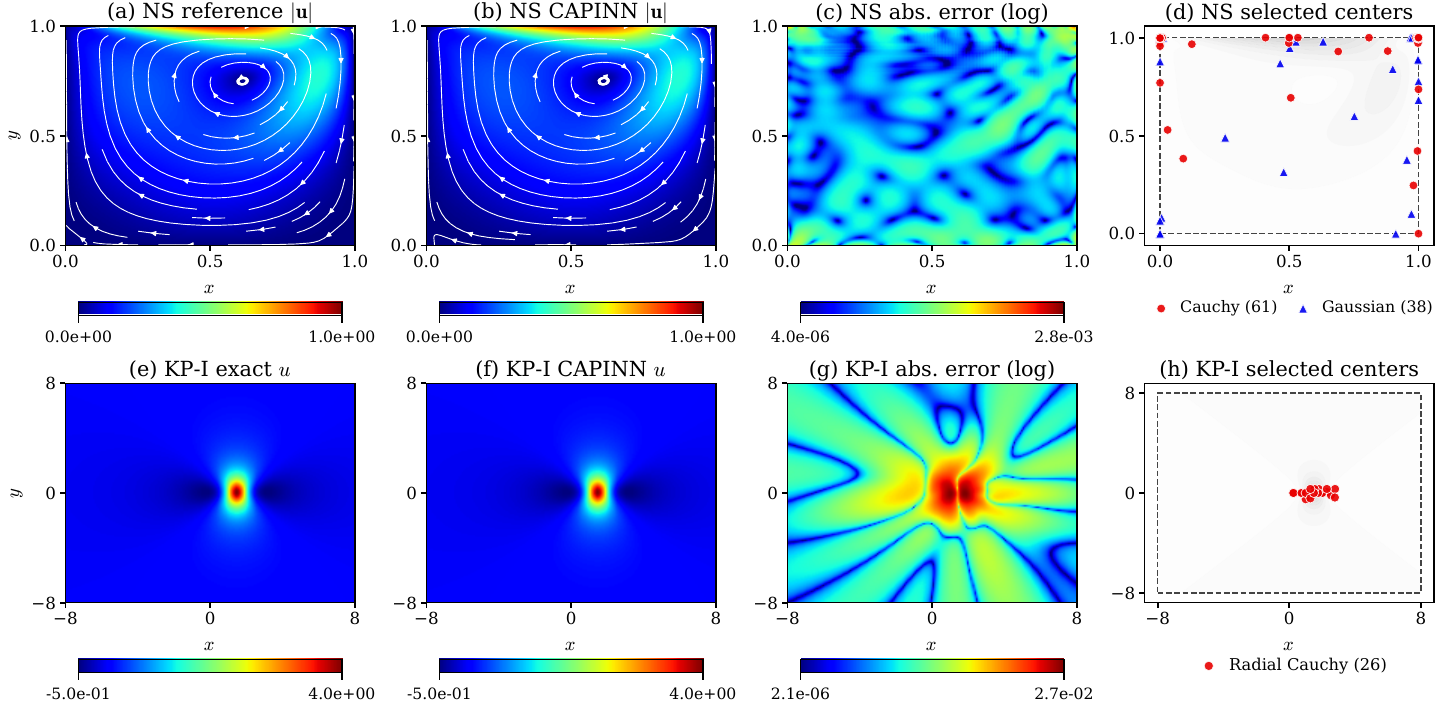}
\caption{Two-dimensional reference fields, CAPINN reconstructions, log absolute errors (1st percentile to maximum), and selected block centers for steady sine-lid Navier--Stokes at $\mathrm{Re}=100$ ($|\mathbf{u}|$ with streamlines, top) and the $(2+1)$D KP-I lump $u(x,y,t)$ at $t=0.5$ (bottom).}
\label{fig:ns-2d}
\end{figure}

\textbf{Two-dimensional PDEs.} Table~\ref{tab:ns-2d} and Figure~\ref{fig:ns-2d} evaluate steady incompressible Navier--Stokes and $(2+1)$D KP-I (Appendix~\ref{app:2d-pdes}). On sine-lid Navier--Stokes, Mixed CAPINN improves on PGCAN and PIG at $\mathrm{Re}=100$ ($0.028\%$ vs.\ $0.122\%$ and $0.040\%$ speed error), matches PGCAN at $\mathrm{Re}=500$ ($1.45\%$ vs.\ $1.42\%$), and achieves $6.65\times$ lower vector error than parameter-matched 2D PIG at $\mathrm{Re}=100$ with 61 Cauchy and 38 Gaussian centers (Figure~\ref{fig:ns-2d}a--d); on the singular unit-lid cavity, Cauchy and Mixed bases reach $2.83\%$ and $3.49\%$ versus $8.93\%$ for fixed Gaussians. On $(2+1)$D KP-I lump propagation (cf.\ \citealp{miao2022kpi}), radial Cauchy blocks reduce full-time error $15.8\times$ over matched radial Gaussians (Figure~\ref{fig:ns-2d}e--h).

\begin{table}[!htb]
\centering
\caption{Structured $5$D--$100$D PDEs: 3-seed mean relative $L^2$ error on radial Allen--Cahn \citep{han2018solving} and unit-ball heat (\citealp[Table~3]{hao2024pinnacle}; \citealp[Table~31]{datar2024sampled}; Appendix~\ref{app:high-d}).}
\label{tab:high-d}
{\footnotesize
\renewcommand{\arraystretch}{0.90}
\setlength{\tabcolsep}{3.2pt}
\begin{tabular}{@{}lrrrrrrl@{}}
\toprule
Problem & Cauchy & tanh & Gaussian & No C & Mixed & C/T/G & Published baseline \\
\midrule
Allen--Cahn 10D & 5.28e-6 & 2.76e-4 & 2.34e-4 & 1.20e-4 & \textbf{3.04e-6} & 22/5/2 & --- \\
Allen--Cahn 50D & \textbf{1.71e-5} & 2.66e-3 & 2.36e-3 & 1.89e-3 & \textbf{1.71e-5} & 12/1/0 & --- \\
Unit-ball HNd 5D & \textbf{1.14e-6} & --- & 1.15e-6 & \textbf{1.14e-6} & \textbf{1.14e-6} & 6/10/1 & 1.19e-4 PINN-LBFGS \\
Unit-ball HNd 10D & \textbf{1.04e-6} & --- & \textbf{1.04e-6} & \textbf{1.04e-6} & 1.09e-6 & 7/10/2 & --- \\
Unit-ball Heat 100D & 1.38e-13 & --- & 1.85e-14 & \textbf{6.62e-15} & \textbf{6.62e-15} & 0/5/25 & 4.12e-4 Frozen-ELM \\
\bottomrule
\end{tabular}}
\end{table}

\textbf{Structured high-dimensional PDEs ($5$D--$100$D).} Using isotropic radial blocks $r=\|\mathbf{x}-\mathbf{c}\|_2$ in ambient dimensions $5$--$100$ (Table~\ref{tab:high-d}; Appendix~\ref{app:high-d}), Mixed CAPINN lowers $10$D and $50$D radial Allen--Cahn error by $39.5\times$ and $110.5\times$ over No~C ($1.4$--$2.8\,\mathrm{s}$ on GPU), reaches $1.04$--$1.14\times10^{-6}$ across radial arms on smooth $5$D/$10$D HNd (vs.\ $1.19\times10^{-4}$ PINN-LBFGS in $5$D), and selects zero Cauchy blocks (0/5/25) on $100$D polynomial unit-ball heat ($6.62\times10^{-15}$ in $5.4\,\mathrm{s}$).

\subsection{Beyond PDEs: heavy-tailed generative transport}
\label{sec:experiment-beyond-pdes}

Flow matching fits a velocity field transporting source samples to a target distribution \citep{lipman2023flow}. Applying CAPINN to the regression residual of Student-t Flow \citep{pandey2025heavy} at a 120-coefficient budget over 20 pre-registered paired seeds, Mixed CAPINN retains a Cauchy block in every run (choosing one first in 19 of 20), lowers generated sliced Wasserstein-1 (SW1) relative to No~C in 18 runs (exact paired sign-flip test, $p=3.8\times10^{-6}$), and reduces mean SW1 by 24\% (0.185 vs.\ 0.243; 95\% bootstrap CI $[0.042,0.074]$; Appendix~\ref{app:tflow-selection}).
\label{sec:experiment-end}
}

\FloatBarrier
\section{Conclusion and limitations}
\label{sec:conclusion}

CAPINN uses the PDE residual to jointly select feature families, locations, and scales, then freezes accepted geometry while refitting coefficients. Family and construction ablations show that both choices matter at finite capacity. GPU candidate evaluation makes this construction practical, while spatial and temporal diagnostics reveal how compact bases adapt to solution structure and empirically align with withheld rational-wave poles.

The method selects within a supplied dictionary and search range. For nonlinear PDEs, Block-OLS provides a local proposal that must be checked by refitting and validation, not a global convergence or inverse pole-recovery guarantee (Appendix~\ref{app:theory}). Frozen-PINN on Burgers \citep{datar2024sampled} and vRBA on Burgers and Allen--Cahn \citep{toscano2026variational} remain stronger on steep non-rational fronts. Future work includes broader dictionaries (Appendix~\ref{app:extended-1d}), joint basis and quadrature adaptation \citep{wu2023sampling,pal2025learnquad}, and general anisotropic high-dimensional geometry.

\section*{Use of AI tools}
In this work, we used generative AI tools to implement methods (drafting and refactoring parts of the experiment and analysis code), to provide feedback on experimental methodology (including the design of the pre-registered Student-t Flow confirmation and the choice of its statistical tests), and to assist in interpreting results (checking reported numbers against raw outputs and discussing which conclusions the evidence supports). We have not used generative AI tools to develop the theoretical models or conceptual framework, to formulate mathematical claims, to provide ingredients for or to write proofs, or to propose or refine hypotheses; generating synthetic datasets, translation, cleaning or reformatting datasets, and qualitative or thematic data analysis are not applicable to this work. Additionally, we used generative AI tools for editing and proofreading the text, for literature search, and for checking bibliographic entries. We have reviewed all AI-assisted work: every reference was verified against the original publication, AI-drafted code was reviewed by the authors and the reported Student-t Flow results were reproduced from the released package, all theoretical statements and their proofs were written and checked by the authors, and all interpretations and claims in the paper were decided by the authors. We take responsibility for the final content of this work, including text, claims, or artifacts produced with the aid of generative AI.

\section*{Reproducibility statement}
Section~\ref{sec:method} specifies the dictionary, selection score, acceptance rule, and validation procedure, and Appendix~\ref{app:experiments} lists every problem, grid, budget, and baseline setting. All CAPINN runs are deterministic given their configuration. The Student-t Flow experiment, its pre-registered protocol, raw per-seed outputs, and a reproduction command are included in the supplementary material.

\section*{Acknowledgments}
We thank Shifeng Li (Weizhishan Technology) for his valuable insights, active involvement in experimental design and validation, and continuous support throughout this project.

\bibliography{references}

\begin{thebibliography}{43}
\providecommand{\natexlab}[1]{#1}
\providecommand{\url}[1]{\texttt{#1}}
\expandafter\ifx\csname urlstyle\endcsname\relax
  \providecommand{\doi}[1]{doi: #1}\else
  \providecommand{\doi}{doi: \begingroup \urlstyle{rm}\Url}\fi

\bibitem[Chen et~al.(2022)Chen, Chi, E, and Yang]{chen2022bridging}
Jingrun Chen, Xurong Chi, Weinan E, and Zhouwang Yang.
\newblock Bridging traditional and machine learning-based algorithms for
  solving {PDE}s: The random feature method.
\newblock \emph{Journal of Machine Learning}, 1\penalty0 (3):\penalty0
  268--298, 2022.

\bibitem[Dang et~al.(2024)Dang, Wang, and Jiang]{dang2024adaptive}
Haoning Dang, Fei Wang, and Song Jiang.
\newblock Adaptive-growth randomized neural networks for {PDE}s: Algorithms and
  numerical analysis.
\newblock \emph{arXiv preprint arXiv:2408.17225}, 2024.

\bibitem[Datar et~al.(2026)Datar, Kapoor, Chandra, Sun, Bolager, Burak,
  Veselovska, Fornasier, and Dietrich]{datar2024sampled}
Chinmay Datar, Taniya Kapoor, Abhishek Chandra, Qing Sun, Erik~Lien Bolager,
  Iryna Burak, Anna Veselovska, Massimo Fornasier, and Felix Dietrich.
\newblock Fast training of accurate physics-informed neural networks without
  gradient descent.
\newblock In \emph{International Conference on Learning Representations}, 2026.

\bibitem[Daw et~al.(2023)Daw, Bu, Wang, Perdikaris, and Karpatne]{daw2023r3}
Arka Daw, Jie Bu, Sifan Wang, Paris Perdikaris, and Anuj Karpatne.
\newblock Mitigating propagation failures in physics-informed neural networks
  using retain-resample-release ({R}3) sampling.
\newblock In \emph{International Conference on Machine Learning}, pp.\
  7264--7302, 2023.

\bibitem[Derevianko et~al.(2026)Derevianko, Bungartz, and
  Dietrich]{derevianko2026rational}
Nadiia Derevianko, Hans-Joachim Bungartz, and Felix Dietrich.
\newblock Rational neural networks for tracking complex singularities of
  nonlinear {PDEs}.
\newblock \emph{arXiv preprint arXiv:2608.08134}, 2026.
\newblock URL \url{https://arxiv.org/abs/2608.08134v1}.

\bibitem[Dong \& Li(2021)Dong and Li]{dong2021local}
Suchuan Dong and Zongwei Li.
\newblock Local extreme learning machines and domain decomposition for solving
  linear and nonlinear partial differential equations.
\newblock \emph{Computer Methods in Applied Mechanics and Engineering},
  387:\penalty0 114129, 2021.

\bibitem[Dwivedi \& Srinivasan(2020)Dwivedi and Srinivasan]{dwivedi2020pielm}
Vikas Dwivedi and Balaji Srinivasan.
\newblock Physics informed extreme learning machine ({PIELM})--a rapid method
  for the numerical solution of partial differential equations.
\newblock \emph{Neurocomputing}, 391:\penalty0 96--118, 2020.
\newblock \doi{10.1016/j.neucom.2019.12.099}.

\bibitem[Eldar et~al.(2010)Eldar, Kuppinger, and B{\"o}lcskei]{eldar2010block}
Yonina~C. Eldar, Patrick Kuppinger, and Helmut B{\"o}lcskei.
\newblock Block-sparse signals: Uncertainty relations and efficient recovery.
\newblock \emph{IEEE Transactions on Signal Processing}, 58\penalty0
  (6):\penalty0 3042--3054, 2010.
\newblock \doi{10.1109/TSP.2010.2044837}.

\bibitem[Ghia et~al.(1982)Ghia, Ghia, and Shin]{ghia1982high}
U.~Ghia, K.~N. Ghia, and C.~T. Shin.
\newblock High-{Re} solutions for incompressible flow using the
  {N}avier-{S}tokes equations and a multigrid method.
\newblock \emph{Journal of Computational Physics}, 48\penalty0 (3):\penalty0
  387--411, 1982.
\newblock \doi{10.1016/0021-9991(82)90058-4}.

\bibitem[Gopal \& Trefethen(2019)Gopal and Trefethen]{gopal2019solving}
Abinand Gopal and Lloyd~N. Trefethen.
\newblock Solving {L}aplace problems with corner singularities via rational
  functions.
\newblock \emph{SIAM Journal on Numerical Analysis}, 57\penalty0 (5):\penalty0
  2074--2094, 2019.

\bibitem[Han et~al.(2018)Han, Jentzen, and E]{han2018solving}
Jiequn Han, Arnulf Jentzen, and Weinan E.
\newblock Solving high-dimensional partial differential equations using deep
  learning.
\newblock \emph{Proceedings of the National Academy of Sciences}, 115\penalty0
  (34):\penalty0 8505--8510, 2018.
\newblock \doi{10.1073/pnas.1718942115}.

\bibitem[Hao et~al.(2024)Hao, Yao, Su, Su, Wang, Lu, Xia, Zhang, Liu, Lu, and
  Zhu]{hao2024pinnacle}
Zhongkai Hao, Jiachen Yao, Chang Su, Hang Su, Ziao Wang, Fanzhi Lu, Zeyu Xia,
  Yichi Zhang, Songming Liu, Lu~Lu, and Jun Zhu.
\newblock {PINNacle}: A comprehensive benchmark of physics-informed neural
  networks for solving {PDEs}.
\newblock In \emph{Advances in Neural Information Processing Systems},
  volume~37, pp.\  76721--76774, 2024.
\newblock \doi{10.52202/079017-2442}.
\newblock URL
  \url{https://proceedings.neurips.cc/paper_files/paper/2024/hash/8c63299fb2820ef41cb05e2ff11836f5-Abstract-Datasets_and_Benchmarks_Track.html}.

\bibitem[Herremans et~al.(2023)Herremans, Huybrechs, and
  Trefethen]{herremans2023resolution}
Astrid Herremans, Daan Huybrechs, and Lloyd~N. Trefethen.
\newblock Resolution of singularities by rational functions.
\newblock \emph{SIAM Journal on Numerical Analysis}, 61\penalty0 (6), 2023.
\newblock \doi{10.1137/23M1551821}.

\bibitem[Hu et~al.(2025)Hu, Cheng, and Dong]{hu2025esa}
Wei Hu, Yi~Cheng, and Chao Dong.
\newblock Comment on ``mix-training physics-informed neural networks for the
  rogue waves of nonlinear {Schr\"odinger} equation'' [chaos, solitons and
  fractals 164 (2022) 112712].
\newblock \emph{Chaos, Solitons \& Fractals}, 200:\penalty0 117069, 2025.
\newblock \doi{10.1016/j.chaos.2025.117069}.
\newblock URL
  \url{https://github.com/wickweidr/ESA-PINNs-PT/tree/fe39356753cd87b7b566941ad1ce8f5de8fc6682}.
\newblock Reported numerical result from the authors' ESA-PINNs-PT repository.

\bibitem[Jagtap et~al.(2020)Jagtap, Kawaguchi, and
  Karniadakis]{jagtap2020adaptive}
Ameya~D. Jagtap, Kenji Kawaguchi, and George~Em Karniadakis.
\newblock Adaptive activation functions accelerate convergence in deep and
  physics-informed neural networks.
\newblock \emph{Journal of Computational Physics}, 404:\penalty0 109136, 2020.

\bibitem[Jagtap et~al.(2022)Jagtap, Shin, Kawaguchi, and
  Karniadakis]{jagtap2022kronecker}
Ameya~D. Jagtap, Yeonjong Shin, Kenji Kawaguchi, and George~Em Karniadakis.
\newblock Deep kronecker neural networks: A general framework for neural
  networks with adaptive activation functions.
\newblock \emph{Neurocomputing}, 468:\penalty0 165--180, 2022.
\newblock URL \url{https://arxiv.org/abs/2105.09513}.

\bibitem[Kang et~al.(2025)Kang, Oh, Hong, and Park]{kang2025pig}
Namgyu Kang, Jaemin Oh, Youngjoon Hong, and Eunbyung Park.
\newblock {PIG}: Physics-informed gaussians as adaptive parametric mesh
  representations.
\newblock In \emph{International Conference on Learning Representations}, 2025.
\newblock URL \url{https://openreview.net/forum?id=y5B0ca4mjt}.

\bibitem[Krishnapriyan et~al.(2021)Krishnapriyan, Gholami, Zhe, Kirby, and
  Mahoney]{krishnapriyan2021characterizing}
Aditi~S. Krishnapriyan, Amir Gholami, Shandian Zhe, Robert~M. Kirby, and
  Michael~W. Mahoney.
\newblock Characterizing possible failure modes in physics-informed neural
  networks.
\newblock In \emph{Advances in Neural Information Processing Systems}, 2021.

\bibitem[Li et~al.(2025{\natexlab{a}})Li, Xia, and Zhang]{li2025xnet}
Xin Li, Zhihong Xia, and Hongkun Zhang.
\newblock Cauchy activation function and {XNet}.
\newblock \emph{Neural Networks}, 188:\penalty0 107375, 2025{\natexlab{a}}.
\newblock \doi{10.1016/j.neunet.2025.107375}.

\bibitem[Li et~al.(2025{\natexlab{b}})Li, Zheng, and Xia]{li2025shallow}
Xin Li, Xiaotao Zheng, and Zhihong Xia.
\newblock From kolmogorov to cauchy: Shallow {XNet} surpasses {KANs}.
\newblock In \emph{Advances in Neural Information Processing Systems},
  volume~38, 2025{\natexlab{b}}.
\newblock URL
  \url{https://papers.nips.cc/paper_files/paper/2025/hash/bb9cd22f3d10c9515b697e7ee8b992b9-Abstract-Conference.html}.

\bibitem[Lipman et~al.(2023)Lipman, Chen, Ben-Hamu, Nickel, and
  Le]{lipman2023flow}
Yaron Lipman, Ricky T.~Q. Chen, Heli Ben-Hamu, Maximilian Nickel, and Matt Le.
\newblock Flow matching for generative modeling.
\newblock In \emph{International Conference on Learning Representations}, 2023.

\bibitem[McGreivy \& Hakim(2024)McGreivy and Hakim]{mcgreivy2024weak}
Nick McGreivy and Ammar Hakim.
\newblock Weak baselines and reporting biases lead to overoptimism in machine
  learning for fluid-related partial differential equations.
\newblock \emph{Nature Machine Intelligence}, 6\penalty0 (10):\penalty0
  1256--1269, 2024.
\newblock \doi{10.1038/s42256-024-00897-5}.

\bibitem[Mhaskar(1996)]{mhaskar1996neural}
H.~N. Mhaskar.
\newblock Neural networks for optimal approximation of smooth and analytic
  functions.
\newblock \emph{Neural Computation}, 8\penalty0 (1):\penalty0 164--177, 1996.

\bibitem[Miao \& Chen(2022)Miao and Chen]{miao2022kpi}
Zheng~Wu Miao and Yong Chen.
\newblock Physics-informed neural networks method in high-dimensional
  integrable systems.
\newblock \emph{Modern Physics Letters B}, 36\penalty0 (01):\penalty0 2150531,
  2022.
\newblock \doi{10.1142/S021798492150531X}.

\bibitem[Nakatsukasa et~al.(2018)Nakatsukasa, S{\`e}te, and
  Trefethen]{nakatsukasa2018aaa}
Yuji Nakatsukasa, Olivier S{\`e}te, and Lloyd~N. Trefethen.
\newblock The {AAA} algorithm for rational approximation.
\newblock \emph{SIAM Journal on Scientific Computing}, 40\penalty0
  (3):\penalty0 A1494--A1522, 2018.

\bibitem[Pal et~al.(2025)Pal, Azizzadenesheli, and Singh]{pal2025learnquad}
Sourav Pal, Kamyar Azizzadenesheli, and Vikas Singh.
\newblock {PINNs} with learnable quadrature.
\newblock In \emph{Advances in Neural Information Processing Systems},
  volume~38, 2025.

\bibitem[Pandey et~al.(2025)Pandey, Pathak, Xu, Mandt, Pritchard, Vahdat, and
  Mardani]{pandey2025heavy}
Kushagra Pandey, Jaideep Pathak, Yilun Xu, Stephan Mandt, Michael Pritchard,
  Arash Vahdat, and Morteza Mardani.
\newblock Heavy-tailed diffusion models.
\newblock In \emph{International Conference on Learning Representations}, 2025.

\bibitem[Pati et~al.(1993)Pati, Rezaiifar, and Krishnaprasad]{pati1993omp}
Y.~C. Pati, R.~Rezaiifar, and P.~S. Krishnaprasad.
\newblock Orthogonal matching pursuit: Recursive function approximation with
  applications to wavelet decomposition.
\newblock In \emph{Proceedings of the 27th Asilomar Conference on Signals,
  Systems and Computers}, volume~1, pp.\  40--44, 1993.
\newblock \doi{10.1109/ACSSC.1993.342465}.

\bibitem[Peregrine(1983)]{peregrine1983water}
D.~H. Peregrine.
\newblock Water waves, nonlinear {Schr\"odinger} equations and their solutions.
\newblock \emph{Journal of the Australian Mathematical Society. Series B.
  Applied Mathematics}, 25\penalty0 (1):\penalty0 16--43, 1983.
\newblock \doi{10.1017/S0334270000003891}.

\bibitem[Raissi et~al.(2019)Raissi, Perdikaris, and
  Karniadakis]{raissi2019physics}
Maziar Raissi, Paris Perdikaris, and George~Em Karniadakis.
\newblock Physics-informed neural networks: A deep learning framework for
  solving forward and inverse problems involving nonlinear partial differential
  equations.
\newblock \emph{Journal of Computational Physics}, 378:\penalty0 686--707,
  2019.

\bibitem[Rathore et~al.(2024)Rathore, Lei, Frangella, Lu, and
  Udell]{rathore2024challenges}
Pratik Rathore, Weimu Lei, Zachary Frangella, Lu~Lu, and Madeleine Udell.
\newblock Challenges in training {PINN}s: A loss landscape perspective.
\newblock In \emph{International Conference on Machine Learning}, 2024.

\bibitem[Shishehbor et~al.(2024)Shishehbor, Hosseinmardi, and
  Bostanabad]{shishehbor2024pgcan}
Mehdi Shishehbor, Shirin Hosseinmardi, and Ramin Bostanabad.
\newblock Parametric encoding with attention and convolution mitigate spectral
  bias of neural partial differential equation solvers.
\newblock \emph{Structural and Multidisciplinary Optimization}, 67\penalty0
  (7):\penalty0 128, 2024.
\newblock \doi{10.1007/s00158-024-03834-7}.

\bibitem[Siegel et~al.(2023)Siegel, Hong, Jin, Hao, and Xu]{siegel2023greedy}
Jonathan~W. Siegel, Qingguo Hong, Xianlin Jin, Wenrui Hao, and Jinchao Xu.
\newblock Greedy training algorithms for neural networks and applications to
  {PDE}s.
\newblock \emph{Journal of Computational Physics}, 484:\penalty0 112084, 2023.
\newblock \doi{10.1016/j.jcp.2023.112084}.

\bibitem[Soussen et~al.(2013)Soussen, Gribonval, Idier, and
  Herzet]{soussen2013joint}
Charles Soussen, R{\'e}mi Gribonval, J{\'e}r{\^o}me Idier, and C{\'e}dric
  Herzet.
\newblock Joint {$k$}-step analysis of orthogonal matching pursuit and
  orthogonal least squares.
\newblock \emph{IEEE Transactions on Information Theory}, 59\penalty0
  (5):\penalty0 3158--3174, 2013.
\newblock \doi{10.1109/TIT.2013.2238606}.

\bibitem[Takamoto et~al.(2022)Takamoto, Praditia, Leiteritz, MacKinlay,
  Alesiani, Pfl{\"u}ger, and Niepert]{takamoto2022pdebench}
Makoto Takamoto, Timothy Praditia, Raphael Leiteritz, Daniel MacKinlay,
  Francesco Alesiani, Dirk Pfl{\"u}ger, and Mathias Niepert.
\newblock {PDEBench}: An extensive benchmark for scientific machine learning.
\newblock In \emph{Advances in Neural Information Processing Systems},
  volume~35, 2022.

\bibitem[Thual et~al.(1985)Thual, Frisch, and H{\'e}non]{thual1985pole}
O.~Thual, U.~Frisch, and M.~H{\'e}non.
\newblock Application of pole decomposition to an equation governing the
  dynamics of wrinkled flame fronts.
\newblock \emph{Journal de Physique}, 46\penalty0 (9):\penalty0 1485--1494,
  1985.

\bibitem[Toscano et~al.(2026)Toscano, Chen, Oommen, Darbon, and
  Karniadakis]{toscano2026variational}
Juan~Diego Toscano, Daniel~T. Chen, Vivek Oommen, J{\'e}r{\^o}me Darbon, and
  George~Em Karniadakis.
\newblock A variational framework for residual-based adaptivity in neural {PDE}
  solvers and operator learning.
\newblock \emph{npj Artificial Intelligence}, 2:\penalty0 32, 2026.
\newblock \doi{10.1038/s44387-026-00084-4}.

\bibitem[Tropp(2004)]{tropp2004greed}
Joel~A. Tropp.
\newblock Greed is good: Algorithmic results for sparse approximation.
\newblock \emph{IEEE Transactions on Information Theory}, 50\penalty0
  (10):\penalty0 2231--2242, 2004.

\bibitem[Wang et~al.(2023)Wang, Lu, Song, and Huang]{wang2023specialized}
Honghui Wang, Lu~Lu, Shiji Song, and Gao Huang.
\newblock Learning specialized activation functions for physics-informed neural
  networks.
\newblock \emph{Communications in Computational Physics}, 34\penalty0
  (4):\penalty0 869--906, 2023.
\newblock \doi{10.4208/cicp.OA-2023-0058}.

\bibitem[Wang et~al.(2021)Wang, Teng, and Perdikaris]{wang2021understanding}
Sifan Wang, Yujun Teng, and Paris Perdikaris.
\newblock Understanding and mitigating gradient flow pathologies in
  physics-informed neural networks.
\newblock \emph{SIAM Journal on Scientific Computing}, 43\penalty0
  (5):\penalty0 A3055--A3081, 2021.

\bibitem[Wu et~al.(2023)Wu, Zhu, Tan, Kartha, and Lu]{wu2023sampling}
Chenxi Wu, Min Zhu, Qinyang Tan, Yadhu Kartha, and Lu~Lu.
\newblock A comprehensive study of non-adaptive and residual-based adaptive
  sampling for physics-informed neural networks.
\newblock \emph{Computer Methods in Applied Mechanics and Engineering},
  403:\penalty0 115671, 2023.
\newblock \doi{10.1016/j.cma.2022.115671}.

\bibitem[Wu et~al.(2026)Wu, Aguiar, Johansson, and Barreau]{wu2025ifef}
Yulun Wu, Miguel Aguiar, Karl~H. Johansson, and Matthieu Barreau.
\newblock Iterative training of physics-informed neural networks with
  fourier-enhanced features.
\newblock In \emph{International Conference on Learning Representations}, 2026.

\bibitem[Zhang et~al.(2026)Zhang, Huang, and Wang]{zhang2026acpkan}
Hangwei Zhang, Zhimu Huang, and Yan Wang.
\newblock {AC-PKAN}: Attention-enhanced and chebyshev polynomial-based
  physics-informed kolmogorov-arnold networks.
\newblock \emph{Transactions on Machine Learning Research}, 2026.
\newblock URL \url{https://arxiv.org/abs/2505.08687}.

\end{thebibliography}
\bibliographystyle{iclr2027_conference}

\clearpage
\appendix
\addtocontents{toc}{\protect\setcounter{tocdepth}{2}}
\renewcommand{\contentsname}{Appendix contents}
\tableofcontents
\clearpage
\section{Mathematical background}
\label{app:theory}

The method rests on two separate questions.  The \emph{right-feature} question asks why a Cauchy representation can be preferable to a finite tanh-derived or Gaussian representation for a rational, algebraically decaying solution.  The \emph{right-place} question asks how the residual can decide whether a particular representation--center--scale basis element adds a direction that the current network does not already contain.  Sections~\ref{app:structure} and~\ref{app:selection} give limited, explicit answers to these questions; Section~\ref{app:frozen-uat} relates them to frozen-feature approximation and states what they do not prove.

\subsection{Right feature: pole geometry and algebraic tails}
\label{app:structure}

We choose these three families to provide complementary profiles within a compact dictionary. Gaussian blocks represent smooth localized bumps, tanh-derived blocks represent transitions and their localized variations, and Cauchy blocks represent rational profiles with power-law tails. Their shared location--scale parameterization allows the PDE residual to compare these profiles and select useful combinations.

\paragraph{Dictionary formulas and shared coefficients.}
\label{app:dictionary}
For the nonperiodized pairs, let $r=x-c$, $d>0$, $w_T=d/\operatorname{arcosh}\sqrt{2}$, and $G(r)=\exp[-(\log 2)r^2/d^2]$. The implementation uses
\begin{equation}
\begin{array}{c|cc}
\text{class} & \phi_1 & \phi_2\\ \hline
\text{Cauchy} & r/(r^2+d^2) & 1/(r^2+d^2)\\
\text{tanh-derived} & \tanh(r/w_T) & \operatorname{sech}^2(r/w_T)\\
\text{Gaussian} & rG(r) & G(r)
\end{array}
\label{eq:dictionary-pairs}
\end{equation}
The parameter $d$ is the half-width at half-height of the even channel. These pairs are used for Peregrine, Benjamin--Ono, Voigt, Burgers, and Allen--Cahn. For the last two, periodic boundary conditions are enforced through the residual rather than by periodizing each feature.

Periodic heat and Michelson--Sivashinsky instead use periodic pairs of period $L=2\pi$. For Cauchy, put $\rho=e^{-2\pi d/L}$ and $z=\rho e^{2\pi\mathrm{i}r/L}$; the odd and even channels are respectively the imaginary and real parts of $(1+z)/(1-z)$. For tanh-derived features, set $z_n=(r+nL)/w_T$ and use
\begin{equation}
\phi_1=\sum_{n=-J}^{J}\tanh z_n-\frac{2r}{L},\qquad
\phi_2=\sum_{n=-J}^{J}\operatorname{sech}^2 z_n,
\quad J=\lceil20w_T/L\rceil+2.
\end{equation}
The linear correction removes the mean slope of the periodized tanh primitive. For Gaussian features, set $w_G=d/\sqrt{2\log2}$, $z_n=(r+nL)/w_G$, and $J=\lceil20w_G/L\rceil+2$. The channels are $\sum_{n=-J}^{J}z_n e^{-z_n^2/2}$ and $\sum_{n=-J}^{J}e^{-z_n^2/2}$. Derivatives are evaluated from these formulas; finite image sums approximate the periodic features.

Every configuration also fits shared spatial functions: $\{1\}$ for the nonperiodized dictionaries and $\{1,\sin x,\cos x\}$ for the periodic dictionaries. These functions are always present and are excluded from neuron counts and the C/T/G totals. Including their Chebyshev time coefficients gives $(q+2K_s)M$ fitted coefficients per real output channel, with $q=1$ or $3$. This yields, for example, $(1+2\cdot5)7=77$ for Benjamin--Ono and $(3+2\cdot8)7=133$ for periodic heat at the maximum retained sizes in Table~\ref{tab:model-size}. The Peregrine field has two real output channels.

\paragraph{Pole geometry and operator compatibility.}
For $r=x-c$ and $d>0$,
\begin{equation}
\frac{1}{x-(c+\mathrm{i}d)}=\frac{r}{r^2+d^2}+\mathrm{i}\frac{d}{r^2+d^2}.
\label{eq:pole-pair}
\end{equation}
The two real Cauchy channels in~\eqref{eq:dictionary-pairs} therefore encode a conjugate pole pair whose real-axis location and pole distance are $(c,d)$.  This gives every selected Cauchy block an interpretable geometry.  It also matches the nonlocal Benjamin--Ono operator.  With the convention $\widehat{Hf}(k)=-\mathrm{i}\,\mathrm{sign}(k)\widehat f(k)$,
\begin{equation}
H\!\left[\frac{d}{r^2+d^2}\right]=\frac{r}{r^2+d^2},\qquad
H\!\left[\frac{r}{r^2+d^2}\right]=-\frac{d}{r^2+d^2},\qquad
H(\partial_{xx}u)=\partial_{xx}Hu.
\label{eq:hilbert}
\end{equation}
Thus the Hilbert part of the residual exchanges the two channels before differentiation instead of introducing a different spatial representation.  These identities motivate a Cauchy option in the dictionary; they do not say that every problem should select it.

\paragraph{A finite-budget tail mismatch.}
Suppose the matched far-field constant has been removed from a target profile and
\begin{equation}
|f(x)|=|A|\,|x|^{-p}+o(|x|^{-p}),\qquad |x|\to\infty,
\label{eq:tail-target}
\end{equation}
with $A\neq0$ and $p>0$.  Any finite Gaussian sum decays exponentially.  A finite tanh-derived sum also approaches zero exponentially after its limiting constant is matched and nondecaying components cancel.  Hence either finite representation $g$ satisfies
\begin{equation}
\lim_{|x|\to\infty}(1+|x|^p)|f(x)-g(x)|=|A|.
\label{eq:tail-gap}
\end{equation}
The weighted criterion makes the leading algebraic tail visible even after the central profile has been fitted.  Equation~\eqref{eq:tail-gap} is an asymptotic statement on the whole line, not a compact-domain error lower bound and not a contradiction of universal approximation.  Together, \eqref{eq:pole-pair}--\eqref{eq:tail-gap} identify a regime in which the Cauchy representation carries useful structure per basis element; the residual still has to decide its location, scale, and necessity.

\subsection{Right place: exact residual decrease for a linear problem}
\label{app:selection}

Consider a linear residual with fixed collocation points and fixed residual weights, absorbed into its response columns. Let $V$ be the current linear residual-response span, $r$ the residual, and $B$ the response columns of a candidate neuron. All projectors below are exact orthogonal projectors, and refitting means an exact, unregularized least-squares solve.  Write $Q=I-P_V$ and $B_\perp=QB$.  Refitting over the enlarged span gives
\begin{equation}
\min_{v\in V,\,\beta}\|r-v-B\beta\|_2^2
=\|(I-P_V)r\|_2^2-\|P_{B_\perp}(I-P_V)r\|_2^2.
\label{eq:block-omp-identity}
\end{equation}
The second term is exactly $S(B)$ in~\eqref{eq:score}. It measures the decrease attributable to the candidate after the existing coefficients readjust. For a single candidate column $b$, it reduces to $|b^\top Qr|^2/\|Qb\|_2^2$ when $Qb\ne0$, the OLS selection criterion \citep{soussen2013joint}; dependent candidates receive zero score. Projection onto the full residualized block span gives its block extension. Standard block OMP uses block correlations \citep{eldar2010block} and need not make the same selection. For a linear PDE with exactly fitted current coefficients, maximizing $S(B)$ therefore chooses the largest squared-residual decrease among the candidates scored. This is an established least-squares identity, applied here to PDE residual responses. Numerical rank truncation and candidate shortlisting can approximate this ideal criterion; the identity does not assert exhaustive optimization over all possible geometries.

For a nonlinear PDE, the same identity applies only to the Gauss--Newton linearization.  CAPINN treats it as a proposal, performs the actual nonlinear coefficient refit, and applies the acceptance test~\eqref{eq:accept}.  Independent residual validation then chooses among the accepted network sizes.  The exact statement is consequently about linear residuals, not a global optimality guarantee for the nonlinear algorithm.

\subsection{Approximation capacity and frozen geometry}
\label{app:frozen-uat}

A scalar ridge network with $n$ hidden units has the form
\begin{equation}
g_n(x)=\sum_{j=1}^{n}a_j\sigma(w_j^\top x+b_j),\qquad x\in\mathbb R^D,
\label{eq:ridge-background}
\end{equation}
where $D$ is the input dimension and $n$ counts scalar ridge units, rather than products of coordinatewise kernels. Theorem~2 of \citet{li2025xnet} establishes universal approximation for multivariate ridge families. Its proof constructs polynomial approximants from univariate approximations along prescribed projection directions, supporting a separation between hidden-feature construction and output-weight fitting. Once the constituent features are fixed, the target polynomial is approximated through its output coefficients. This provides a constructive motivation for fixed-feature approximation, with feature resolution increasing as required by the approximation accuracy. Quantitative approximation results additionally relate network size to attainable error.

For a smooth activation satisfying the nonvanishing-derivative condition of \citet[Theorem~2.1]{mhaskar1996neural}, and a target analytic in a complex polyellipse $\mathcal E_\rho$ containing $[-1,1]^D$, Theorem~2.3 gives a uniform approximation bound of the form
\begin{equation}
E_n(f):=\inf_{g\in\mathcal N_n(\sigma)}\|f-g\|_{L^\infty([-1,1]^D)}
\le C M_\rho e^{-c n^{1/D}},\qquad
M_\rho=\max_{z\in\mathcal E_\rho}|f(z)|,
\label{eq:ridge-analytic-rate}
\end{equation}
where $\mathcal N_n(\sigma)$ is the class in~\eqref{eq:ridge-background}, and $C,c>0$ depend on the fixed approximation assumptions, not on $n$ or $f$. Proposition~2.2 of the same work supplies the activation condition for univariate nonpolynomial functions analytic near a real point, including the scalar Cauchy channels. The rate is exponential in $n$ for $D=1$ and retains the dimension dependence $n^{1/D}$ for larger $D$. It therefore quantifies finite-capacity approximation potential, while leaving the task of finding useful features to the solver.

The constructions in \citet[Theorem~2.1 and Lemma~3.2]{mhaskar1996neural} also separate target-independent hidden parameters from target-dependent output coefficients; the hidden parameters may change with network size. CAPINN selects families and geometry through the PDE residual, freezes accepted geometry, and refits coefficients from physics constraints. Its budget units differ: in the one-dimensional implementation, $K_s$ paired blocks and $q$ shared functions yield $2K_s+q$ spatial channels and $M(2K_s+q)$ fitted coefficients per real output component. Neither the block count nor the coefficient count is directly the ridge-unit count $n$ in~\eqref{eq:ridge-analytic-rate}. For spatial approximation at a fixed time, $D$ denotes spatial dimension; the separate temporal expansion requires its own error analysis. These results describe the underlying approximation capacity, while the effectiveness of CAPINN's constrained dictionaries and residual-guided construction is evaluated experimentally.

\FloatBarrier
\section{Experimental details}
\label{app:experiments}
\label{app:experiment-config}

\subsection{Problem set and evaluation protocol}
\label{app:problem-set}

This appendix specifies the benchmark problems, the CAPINN configuration used for each, and the implementation of every baseline in Table~\ref{tab:benchmark-results}. Section~\ref{sec:experiment-benchmarks} introduces the ten one-dimensional configurations; here we state them formally and report, problem by problem, the settings, sensitivity, computational cost, error maps, and baseline outcomes behind each table entry (additional multi-seed and adaptive-sampling controls are in Appendix~\ref{app:multiseed-rad}).

The original eight-problem roster has two parts. The first five configurations (the Peregrine rogue wave on a conventional and a wide box, the Benjamin--Ono soliton, Gaussian-to-Voigt half-heat evolution, and the Michelson--Sivashinsky equation) have solutions whose analytic structure consists of isolated complex poles or algebraic tails. The next three (periodic heat, viscous Burgers, and Allen--Cahn) are controls: a smooth solution without finite singularities, and two established benchmarks dominated by steep fronts. Two additional PINNacle / AC-PKAN benchmarks, 1D-Reaction and 1D-Wave \citep{hao2024pinnacle,zhang2026acpkan}, extend the comparison to non-rational reaction fronts and standing waves (Appendix~\ref{app:multiseed-rad}).

\paragraph{Evaluation.} Every entry of Table~\ref{tab:benchmark-results} is the relative $L^2$ error $\|\hat u-u\|_2/\|u\|_2$ over the complete space--time scoring grid of its problem (Table~\ref{tab:scoring-grids}). For conventional-box Peregrine the metric is the amplitude error $\||\hat\psi|-|\psi|\|_2/\||\psi|\|_2$ on the $151\times257$ time--space grid of the published comparison; complex fields otherwise use the full complex error. Scoring grids are separate evaluation grids, not the collocation or validation points. References are exact solutions where available and spectral solutions otherwise; the numerical-reference column of Table~\ref{tab:benchmark-results} reports the error of that spectral solver against the exact solution, or its coarse--fine difference when no exact solution exists. All computations use float64 or complex128.

\begin{table}[!htbp]
\centering
\caption{Domains, horizons, scoring grids, and references.}
\label{tab:scoring-grids}
{\fontsize{7.5}{8.6}\selectfont
\setlength{\tabcolsep}{2.4pt}
\begin{tabular}{@{}lllll@{}}
\toprule
Problem & Domain; horizon & Scoring grid & Reference & Numerical ref. \\
\midrule
Peregrine, conv. & $[-2,2];[-2,2]$ & $512\times201$; $257\times151$ (amp.) & exact & Chebyshev, 8.0e-9 \\
Peregrine, wide & $[-20,20];[-3,3]$ & $512\times201$ & exact & Chebyshev, 6.3e-9 \\
Benjamin--Ono & $[-100,100];[0,110]$ & $2048\times56$ & exact & padded Fourier, 2.6e-6 \\
Voigt & $[-20,20];[0,2]$ & $2048\times65$ & exact & padded Fourier, 2.7e-6 \\
Michelson--Sivashinsky & $[-\pi,\pi];[0,4]$ & $1024\times65$ & Fourier spectral & coarse--fine, 1.7e-11 \\
Periodic heat & $[-\pi,\pi];[0,2]$ & $1024\times33$ & exact & 8.2e-16 \\
Burgers & $[-1,1];[0,1]$ & $2048\times201$ & Fourier spectral & coarse--fine, 1.40e-6 \\
Allen--Cahn & $[-1,1];[0,1]$ & $2048\times201$ & Fourier spectral & coarse--fine, 3.71e-6 \\
1D-Reaction & $[0,2\pi];[0,1]$ & $101\times101$ & exact & --- \\
1D-Wave & $[0,1];[0,1]$ & $101\times101$ & exact & --- \\
\bottomrule
\end{tabular}}
\end{table}

\subsection{CAPINN hyper-parameters and sensitivity analysis}
\label{app:capinn-settings}
\label{app:sensitivity}
\label{tab:hyperparameters}

Table~\ref{tab:experiment-settings} lists the per-problem settings for Table~\ref{tab:benchmark-results}. On each interval, coarse candidate pools pair $n_c$ uniform centers with $n_w=7$ geometrically spaced widths in $[w_{\min},w_{\max}]$, and nonlinear coefficient refits use at most 8 Gauss--Newton iterations with relative singular-value cutoff $10^{-10}$.

\begin{table}[!htbp]
\centering
\setlength{\tabcolsep}{4pt}
\caption{Per-problem CAPINN settings used in Table~\ref{tab:benchmark-results}. $N$ is the number of time intervals, $M/n_t$ the Chebyshev temporal modes/nodes per interval, $n_x$ the spatial collocation nodes, $n_c$ the coarse candidate centers, $[w_{\min},w_{\max}]$ the candidate width bracket, $\varepsilon$ the residual tolerance, $K$ the block cap per interval, and $\lambda_e$ the interval-entrance weight.}
\label{tab:experiment-settings}
\begin{tabular}{lrrrrlrrr}
\toprule
Problem & $N$ & $M/n_t$ & $n_x$ & $n_c$ & $[w_{\min},w_{\max}]$ & $\varepsilon$ & $K$ & $\lambda_e$ \\
\midrule
Peregrine, conventional & 16 & 7/11 & 128 & 17 & [0.31, 4.2] & $10^{-6}$ & 14 & 5 \\
Peregrine, wide & 24 & 7/11 & 512 & 33 & [0.31, 4.2] & $10^{-6}$ & 10 & 5 \\
Benjamin--Ono & 55 & 7/11 & 512 & 65 & [0.78125, 25] & $10^{-6}$ & 16 & 3 \\
Voigt & 16 & 7/11 & 512 & 65 & [0.15625, 5] & $10^{-6}$ & 16 & 3 \\
Michelson--Sivashinsky & 32 & 7/11 & 512 & 12 & [0.06, 3.84] & $10^{-6}$ & 20 & 3 \\
Periodic heat & 16 & 7/11 & 512 & 12 & [0.06, 3.84] & $10^{-8}$ & 20 & 3 \\
Burgers & 20 & 6/8 & 769 & 101 & [0.008, 1] & $10^{-6}$ & 32 & 3 \\
Allen--Cahn & 20 & 6/8 & 513 & 101 & [0.008, 1] & $10^{-6}$ & 32 & 30 \\
1D-Reaction & 10 & 6/8 & 128 & 33 & [0.098, 3.1416] & $10^{-6}$ & 16 & 10 \\
1D-Wave & 1 & 30/40 & 101 & 25 & [0.02, 0.5] & $10^{-6}$ & 16 & 10 \\
\bottomrule
\end{tabular}
\end{table}

\begin{figure}[!htbp]
\centering
\includegraphics[width=0.98\textwidth]{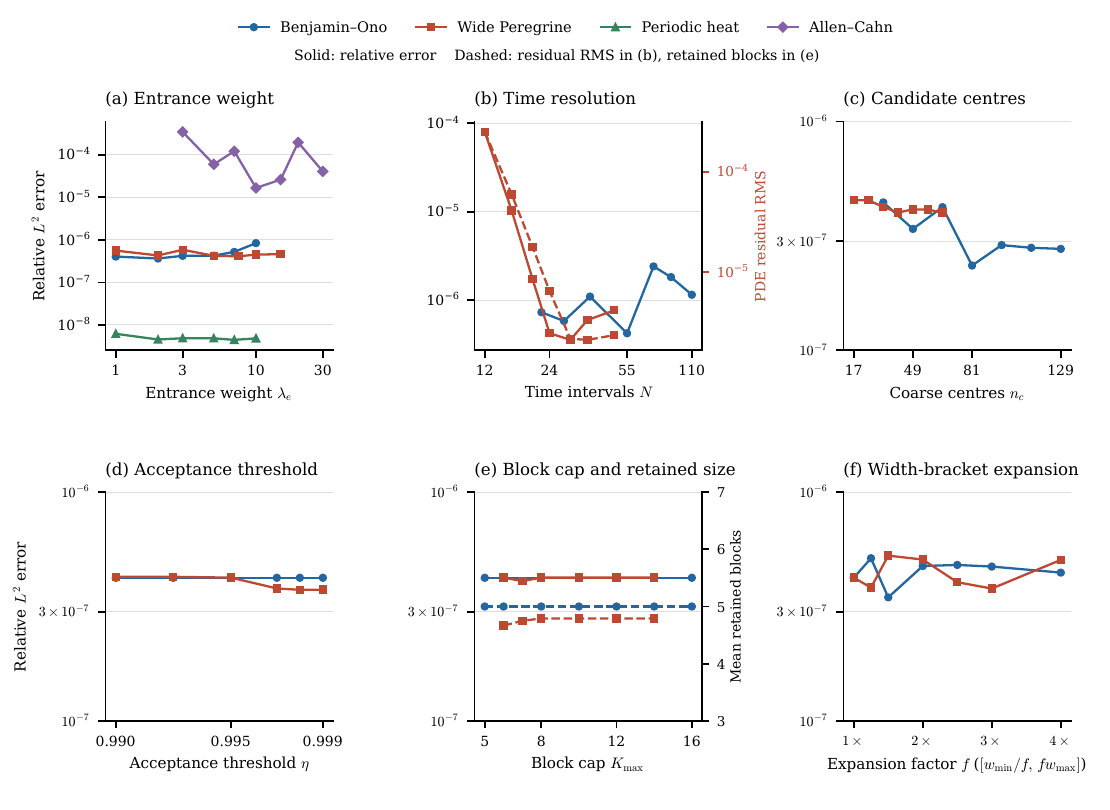}
\caption{Sensitivity of CAPINN to (a) entrance weight $\lambda_e$, (b) time intervals $N$, (c) coarse candidate centers $n_c$, (d) acceptance threshold $\eta$, (e) block cap $K_{\max}$ and retained size, and (f) candidate width span $w_{\max}/w_{\min}$ across 89 float64 GPU configurations (3,222 time intervals). Solid curves show whole-field relative $L^2$ error. In (b), the dashed red curve uses the right axis for wide-Peregrine off-grid PDE residual RMS. In (e), dashed curves use the right axis for mean retained blocks per interval. Panel~(f) widens $[w_{\min}/f,fw_{\max}]$ by factors $f\in[1,4]$ with $n_w=7+\lceil2\log_2 f\rceil$, while the inset sweeps the wide-Peregrine lower endpoint $w_{\min}$ at fixed $w_{\max}=4.2$.}
\label{fig:app-sensitivity}
\end{figure}

\paragraph{What the sensitivity sweeps show.} Figure~\ref{fig:app-sensitivity} varies each hyperparameter around the Table~\ref{tab:experiment-settings} configuration to separate solver robustness from physical resolution requirements:
\begin{itemize}
\item \emph{Self-limiting model size and candidate density (Panels c--e).} Across coarse center counts $n_c\in[17,129]$ and acceptance thresholds $\eta\in[0.990,0.999]$, Benjamin--Ono and wide Peregrine remain in the $10^{-7}$ error range. Increasing the block cap $K_{\max}$ from $5$ to $16$ leaves Benjamin--Ono at exactly $5.00$ retained blocks ($77$ linear coefficients) per interval across all seven caps, while wide Peregrine plateaus at $4.79$ mean blocks ($148.2$ coefficients) from cap $8$ through $14$ ($0$ validation-pruned intervals in all 13 runs). Growth halts via the residual acceptance test rather than exhausting the cap.
\item \emph{Temporal resolution and entrance coupling (Panels a--b).} On wide Peregrine, increasing $N$ from $12$ to $24$ resolves the focusing transition, reducing $L^2$ error from $8.00\times10^{-5}$ to $4.23\times10^{-7}$ and off-grid PDE residual RMS from $2.50\times10^{-4}$ to $6.49\times10^{-6}$, so the unsupervised off-grid residual tracks sufficient temporal resolution without interior labels. On Allen--Cahn, raising $\lambda_e$ from $3$ to $10$--$30$ suppresses interval-seam accumulation ($3.45\times10^{-4}\to1.66\times10^{-5}$--$4.05\times10^{-5}$).
\item \emph{Candidate scale bracket $[w_{\min},w_{\max}]$ (Panel f and Table~\ref{tab:uniform-width}).} The brackets in Table~\ref{tab:experiment-settings} were set intuitively around the initial-condition and domain scales. Figure~\ref{fig:app-sensitivity}(f) shows that widening $[w_{\min},w_{\max}]$ up to a $512\times$ span leaves Benjamin--Ono and wide Peregrine in the $3.5\times10^{-7}$--$5.3\times10^{-7}$ range as long as $w_{\min}$ resolves the finest feature scale (inset). Table~\ref{tab:uniform-width} compares the Table~\ref{tab:experiment-settings} brackets against the mesh-derived rule $[2\Delta x,L]$ ($L=|I_x|/2$, $\Delta x=2L/n_x$) at $n_w\in\{7,11\}$; errors stay within $0.58\times$--$1.51\times$ on seven of eight problems at $n_w=11$ and within $0.82\times$--$1.45\times$ on seven of eight at $n_w=7$ (with larger sensitivity on Allen--Cahn at $n_w=7$ and Michelson--Sivashinsky at $n_w=11$).
\end{itemize}

\begin{table}[!htbp]
\centering

\setlength{\tabcolsep}{3.2pt}
\caption{Whole-field relative $L^2$ error comparing the Table~\ref{tab:experiment-settings} width brackets ($n_w=7$) against the mesh-derived interval $[2\Delta x,L]$ at $n_w=7$ and $n_w=11$ under float64 GPU execution.}
\label{tab:uniform-width}
\begin{tabularx}{\textwidth}{@{}>{\raggedright\arraybackslash}X>{\raggedright\arraybackslash}X>{\raggedright\arraybackslash}Xrrr@{}}
\toprule
Problem & Main $[w_{\min},w_{\max}]$ & Mesh $[2\Delta x,L]$ & \shortstack{Main\\$n_w=7$} & \shortstack{Mesh\\$n_w=7$} & \shortstack{Mesh\\$n_w=11$} \\
\midrule
Peregrine, conv. & [0.31, 4.2] & [0.0625, 2] & 8.84e-07 & 8.63e-07 & 8.04e-07 \\
Peregrine, wide & [0.31, 4.2] & [0.15625, 20] & 4.23e-07 & 4.65e-07 & 6.10e-07 \\
Benjamin--Ono & [0.78125, 25] & [0.78125, 100] & 4.22e-07 & 4.99e-07 & 5.60e-07 \\
Voigt & [0.15625, 5] & [0.15625, 20] & 6.74e-06 & 9.75e-06 & 6.09e-06 \\
MS & [0.06, 3.84] & [0.024544, 3.1416] & 1.34e-03 & 1.71e-03 & 8.56e-03 \\
Periodic heat & [0.06, 3.84] & [0.024544, 3.1416] & 4.87e-09 & 3.98e-09 & 2.80e-09 \\
Burgers & [0.008, 1] & [0.0052016, 1] & 3.91e-06 & 4.83e-06 & 2.70e-06 \\
Allen--Cahn & [0.008, 1] & [0.0077973, 1] & 4.05e-05 & 8.25e-04 & 6.12e-05 \\
\bottomrule
\end{tabularx}
\end{table}

\subsection{Computational cost and parallel GPU execution}
\label{app:cost-scaling}

\begin{figure}[!htbp]
\centering
\includegraphics[width=0.98\textwidth]{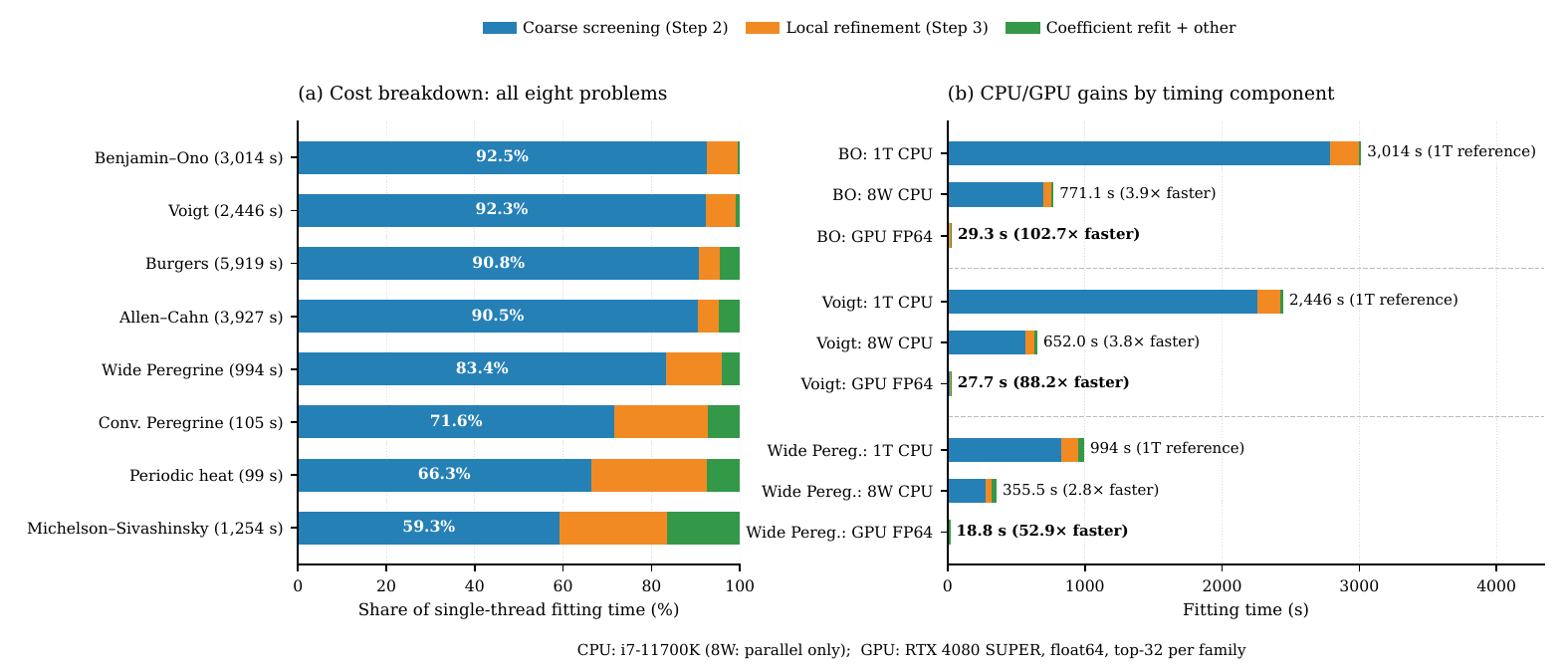}
\caption{Construction cost and gains from parallel candidate evaluation. (a) Single-thread cost across all eight benchmark configurations, grouped into coarse screening (candidate columns and Block-OLS, Step~2), local refinement (Step~3), and coefficient refitting plus remaining overhead (Step~4). Labels inside the blue bars give the coarse-screening share. (b) Stacked fitting-time bars for Benjamin--Ono (BO), Voigt, and wide Peregrine on one CPU thread (Intel Core i7-11700K), eight CPU workers with parallel candidate evaluation, and GPU float64 (NVIDIA RTX 4080 SUPER) with a top-32 shortlist per family. Bar-end labels give total time and speedup over the single-thread run.}
\label{fig:app-cost-scaling}
\end{figure}

Given its configuration, a CAPINN run is deterministic: collocation grids and candidate pools are fixed, and no parameter is randomly initialized. Profiling the single-thread CPU implementation shows that candidate-column construction, Block-OLS scoring, and local refinement account for $83.6\%$--$99.4\%$ of fitting time across the eight benchmark configurations, whereas Gauss--Newton coefficient refitting and remaining overhead occupy $0.5\%$--$15.8\%$ (Figure~\ref{fig:app-cost-scaling}a). Because candidates share the current residual and Jacobian, their scores can be evaluated in parallel before refitting the winning block's coefficients. Our GPU implementation exploits the separable space--time basis and uses a Kronecker--Gram pre-screen to retain a top-32 shortlist per family for explicit projection scoring.

\begin{table}[!htbp]
\centering
\caption{CAPINN runtime and whole-field relative $L^2$ error across execution modes. CPU time is fitting time on an Intel Core i7-11700K; GPU time includes fitting and recorded cache warmup on an NVIDIA RTX 4080 SUPER in float64 with a top-32 shortlist per family. 1T denotes one CPU thread; 8W+cache denotes eight CPU worker processes with vectorized scoring and shared caches. Conventional Peregrine reports full complex-field $L^2$ error ($5.77\times10^{-7}$ amplitude error for both CPU and GPU).}
\label{tab:cpu-gpu-parity}
{\small
\setlength{\tabcolsep}{4.5pt}
\begin{tabular}{@{}lrrrrrr@{}}
\toprule
Problem & 1T CPU & 8W+cache & GPU & Speedup & $L^2$ CPU & $L^2$ GPU \\
\midrule
Peregrine, conv. & 105.5 s & 29.5 s & 10.1 s & 10.5$\times$ & 8.84e-07 & 8.84e-07 \\
Peregrine, wide & 994.3 s & 312.4 s & 18.8 s & 52.9$\times$ & 4.23e-07 & 4.23e-07 \\
Benjamin--Ono & 3014.0 s & 240.6 s & 29.3 s & 102.7$\times$ & 4.22e-07 & 4.22e-07 \\
Voigt & 2445.9 s & 200.4 s & 27.7 s & 88.2$\times$ & 6.74e-06 & 6.74e-06 \\
MS & 1253.8 s & 435.4 s & 113.3 s & 11.1$\times$ & 2.01e-03 & 1.34e-03 \\
Periodic heat & 99.5 s & 26.3 s & 8.3 s & 11.9$\times$ & 4.87e-09 & 4.87e-09 \\
Burgers & 5919.1 s & 1142.6 s & 134.8 s & 43.9$\times$ & 3.74e-06 & 3.91e-06 \\
Allen--Cahn & 3927.4 s & 821.5 s & 131.9 s & 29.8$\times$ & 4.09e-05 & 4.05e-05 \\
\midrule
Suite total & 17759.4 s & 3208.7 s & 474.3 s & 37.4$\times$ & --- & --- \\
\midrule
1D-Reaction & --- & --- & 7.2 s & --- & --- & 6.07e-05 \\
1D-Wave & --- & --- & 11.3 s & --- & --- & 2.08e-06 \\
\bottomrule
\end{tabular}}
\end{table}

Across the eight-problem suite (Table~\ref{tab:cpu-gpu-parity}), eight-worker CPU execution with vectorized scoring and shared caches reduces total time from $17{,}759.4\,\mathrm{s}$ to $3{,}208.7\,\mathrm{s}$ while retaining identical saved geometry and coefficient arrays across all $199$ intervals. Float64 GPU execution brings total time to $474.3\,\mathrm{s}$ ($37.4\times$ speedup; individual solves $8.3$--$134.8\,\mathrm{s}$, plus $7.2\,\mathrm{s}$ and $11.3\,\mathrm{s}$ on 1D-Reaction and 1D-Wave). For conventional and wide Peregrine, Benjamin--Ono, Voigt, and periodic heat, the GPU run matches the CPU family and geometry sequence across all $127/127$ intervals at relative tolerance $10^{-5}$ and absolute tolerance $10^{-12}$, with relative $L^2$ errors differing by at most $0.0033\%$.

\subsection{Baseline implementations}
\label{app:benchmark-notes}
\label{app:frozen-baseline}

\paragraph{Reporting principle.} Each baseline starts from the available published code and reported settings, without target-specific searches. If a method does not support a problem feature, we mark the entry n/a; if it does not converge under its recommended settings, we report the outcome ($^\dagger$) and its reason. Baseline architectures follow the available implementations; equation-specific adaptations, sampling changes, and stopping budgets are stated below. Loss evaluation in memory-sized chunks preserves the objective. In-house baselines are single-seed float64 fits, except Frozen-PINN on periodic heat (five seeds). An independent check reproduced every saved error from the saved model and verified the equation, data, and derivatives.

\paragraph{Vanilla PINN} \citep{raissi2019physics}. A float64 PyTorch port of the authors' TensorFlow code: tanh networks with $8\times20$ hidden units ($4\times100$ with two outputs for the nonlinear Schr\"odinger equation, as in the source), L-BFGS-B with the source tolerances, and Adam first where the source uses it. The same prescribed initial and boundary data as CAPINN are imposed as penalties; the Peregrine networks add the plane-wave background to their output, while the main CAPINN runs fit the full field (Section~\ref{app:peregrine}). Budgets are wall-clock caps of 3300--7200\,s (problem subsections).

\paragraph{PIG} \citep{kang2025pig}. The authors' released two-dimensional recipe on every problem: four feature channels of 800 diagonal Gaussians (3,200 Gaussians), initial width 0.1, and a $4\to16\to$output tanh decoder (16,097 parameters; 16,114 with two outputs). Coordinates are normalized to $[-1,1]$. Training uses Torch L-BFGS with strong-Wolfe line search for at most 2001 outer iterations and one hour, on fixed collocation sites instead of the source's per-iteration resampling. The Helmholtz-specific PDE weight of the source is not transferred.

\paragraph{Frozen-PINN} \citep{datar2024sampled}. The released solvers. The published formulation (Eq.~1 of that paper) covers real scalar fields with linear spatial-derivative operators. We use the released diffusion and Burgers solvers; the Allen--Cahn entry adapts the released periodic nonlinear example and has the structural limitations stated in Section~\ref{app:allen-cahn}. Peregrine (complex field) and Benjamin--Ono, Voigt, and Michelson--Sivashinsky (nonlocal operators) fall outside it and are marked n/a. Frozen-feature extensions to these problems were evaluated separately under pre-registered eligibility gates; none passed, and they are not reported as results of the published method. The reasons are given per problem.

\paragraph{Published values} are taken from the cited papers for the same equation, domain, horizon, and metric. Their scoring grids, seeds, and budgets follow the source and can differ from ours.

\begin{table}[!htbp]
\centering
\caption{Wall-clock runtime (s) for every entry in Table~\ref{tab:benchmark-results} (CPU A = i7-11700K; CPU B = Ultra 7 265K; GPU = RTX 4080 SUPER; CAPINN CPU scaling in Table~\ref{tab:cpu-gpu-parity}; multi-seed tuned/adaptive times in Table~\ref{tab:multiseed-baselines}). PINN/PIG run on GPU (except MS PINN on CPU B); ``(cap)'' marks budget stops. Frozen-PINN runs on CPU A ($0.55\,\mathrm{s}$ and $1.69\,\mathrm{s}$ fit time/seed on heat and Allen--Cahn). Allen--Cahn PIG is published \citep{kang2025pig} ($3{,}279\,\mathrm{s}$ local stall$^\dagger$).}
\label{tab:wall-time}
{\footnotesize
\renewcommand{\arraystretch}{0.92}
\setlength{\tabcolsep}{4.5pt}
\begin{tabular}{@{}lrrrr@{}}
\toprule
Problem & CAPINN (GPU) & Vanilla PINN & Frozen-PINN (CPU A) & PIG (GPU) \\
\midrule
Peregrine (conv.) & 10.1 s & 7200 s (cap) & n/a & 526 s \\
Peregrine (wide) & 18.8 s & 7200 s (cap) & n/a & 1691 s \\
Benjamin--Ono & 29.3 s & 3300 s (cap) & n/a & 2230 s \\
Voigt & 27.7 s & 3600 s (cap) & n/a & 2633 s \\
Periodic heat & 8.3 s & 3600 s (cap) & 0.6 s / seed & 1407 s \\
Michelson--Sivashinsky & 113.3 s & 3600 s (cap, CPU B) & n/a & 3600 s (cap) \\
Burgers & 134.8 s & 262 s & 3.3 s & 3600 s (cap) \\
Allen--Cahn & 131.9 s & 3600 s (cap) & 1.9 s / seed & pub.\ (3279 s loc.$^\dagger$) \\
1D-Reaction & 7.2 s & 28.2 s / seed & 2.3 s / seed & 92.6 s / seed \\
1D-Wave & 11.3 s & 60.1 s / seed & 0.08 s / seed & 180.2 s / seed \\
\bottomrule
\end{tabular}}
\end{table}

\begin{table}[!htbp]
\centering
\caption{Model size. For CAPINN, each of the $N$ intervals retains at most $K_s$ blocks and $P_s=(2K_s+q)MC$ real linear coefficients ($q\in\{1,3\}$ shared spatial modes, $M$ Chebyshev time modes, $C\in\{1,2\}$ real output channels, plus $2K_s$ frozen geometry coordinates; worked examples in Appendix~\ref{app:dictionary}).}
\label{tab:model-size}
{\small
\setlength{\tabcolsep}{3.6pt}
\begin{tabular}{@{}lrrrlll@{}}
\toprule
Problem & \multicolumn{3}{c}{CAPINN (per interval)} & Vanilla PINN & PIG & Frozen-PINN \\
\cmidrule(lr){2-4}
 & $N$ & $K_s$ max & $P_s$ & hidden layers & Gaussians & features \\
\midrule
Peregrine, conventional & 16 & 9 & 266 & $4\times100$ & $4\times800$ & n/a \\
Peregrine, wide & 24 & 8 & 238 & $4\times100$ & $4\times800$ & n/a \\
Benjamin--Ono & 55 & 5 & 77 & $8\times20$ & $4\times800$ & n/a \\
Voigt & 16 & 16 & 231 & $8\times20$ & $4\times800$ & n/a \\
Michelson--Sivashinsky & 32 & 20 & 301 & $8\times20$ & $4\times800$ & n/a \\
Periodic heat & 16 & 8 & 133 & $8\times20$ & $4\times800$ & 1024 inner / 256 outer \\
Burgers & 20 & 32 & 390 & $8\times20$ & $4\times800$ & 550 \\
Allen--Cahn & 20 & 32 & 390 & $8\times20$ & $4\times800$ & 2000 inner / 101 outer \\
1D-Reaction & 10 & 16 & 198 & $8\times20$ & $4\times800$ & 550 \\
1D-Wave & 1 & 9 & 570 & $8\times20$ & $4\times800$ & 550 \\
\bottomrule
\end{tabular}}
\end{table}

\paragraph{Figures.} Each problem subsection shows one row of five panels on the scoring grid: the reference, the CAPINN prediction and absolute error, and the prediction and absolute error of the best in-house baseline (lowest error among our vanilla PINN, PIG, and Frozen-PINN runs). Field panels share the reference color range. The baseline error panel uses a linear scale capped at its 99.5th percentile; an arrow marks saturation. Where CAPINN is more accurate, the CAPINN error panel uses a logarithmic scale from its own 1st percentile up to that same baseline maximum, so its colors indicate how much smaller its errors are while its pattern stays visible. For Burgers, where the baseline is more accurate, both error panels use their own linear scales. Allen--Cahn shows CAPINN only, because Table~\ref{tab:benchmark-results} reports the published PIG value rather than an in-house replication.

\FloatBarrier
\subsection{Peregrine rogue wave}
\label{app:peregrine}

\paragraph{Problem.} The focusing nonlinear Schr\"odinger equation $i\psi_t+\tfrac12\psi_{xx}+|\psi|^2\psi=0$ with the Peregrine solution \citep{peregrine1983water}
$$
\psi(x,t)=e^{it}\left(1-\frac{4(1+2it)}{1+4x^2+4t^2}\right),
$$
on the conventional box $x\in[-2,2]$, $t\in[-2,2]$ and the wide box $x\in[-20,20]$, $t\in[-3,3]$. The initial trace and the Dirichlet traces at both spatial boundaries are prescribed from the exact solution; interior values are never supplied.

\paragraph{Analytic structure.} For fixed $t$, $\psi$ has simple poles at $x=\pm i\delta(t)$ with $\delta(t)=\tfrac12\sqrt{1+4t^2}$, closest to the real axis at the focusing time $t=0$. Away from the core, $|\psi|$ approaches the unit background algebraically, as $x^{-2}$. The wide box exposes this algebraic approach over a larger range.

\paragraph{Configuration.} Tables~\ref{tab:experiment-settings} and~\ref{tab:cpu-gpu-parity}. No background term is supplied: CAPINN fits the full complex field. An earlier configuration added the exact plane wave $e^{it}$ and fitted only the correction; removing it changes the error by less than $0.002\%$ (conventional box, amplitude $5.7658665\times10^{-7}\to5.7659186\times10^{-7}$; wide box $4.2290426\times10^{-7}\to4.2291146\times10^{-7}$), because the constant spatial column with Chebyshev time coefficients represents the background. Fit times are $10.1\,\mathrm{s}$ and $18.8\,\mathrm{s}$ on GPU ($105.5\,\mathrm{s}$ and $994.3\,\mathrm{s}$ on single-thread CPU; Table~\ref{tab:cpu-gpu-parity}).

\paragraph{Results.} Conventional box: amplitude error $5.77\times10^{-7}$ (whole field $8.84\times10^{-7}$ on the $512\times201$ grid). Wide box: $4.23\times10^{-7}$. The analytic-representation ablation below uses the same configuration and cap; these runs retain the supplied background, identically for every representation class.

\begin{center}
\begin{tabular}{lrrrrrl}
\toprule
Box & tanh & Gaussian & Cauchy & tanh + Gaussian & Mixed & C/T/G \\
\midrule
Conventional & 9.71e-7 & 4.89e-5 & 5.83e-7 & 8.77e-7 & 5.77e-7 & 73/8/3 \\
Wide & 1.22e-3 & 3.24e-2 & 4.13e-7 & 2.08e-3 & 4.23e-7 & 109/3/3 \\
\bottomrule
\end{tabular}
\end{center}

\begin{figure}[!htbp]
\centering
\includegraphics[width=\textwidth]{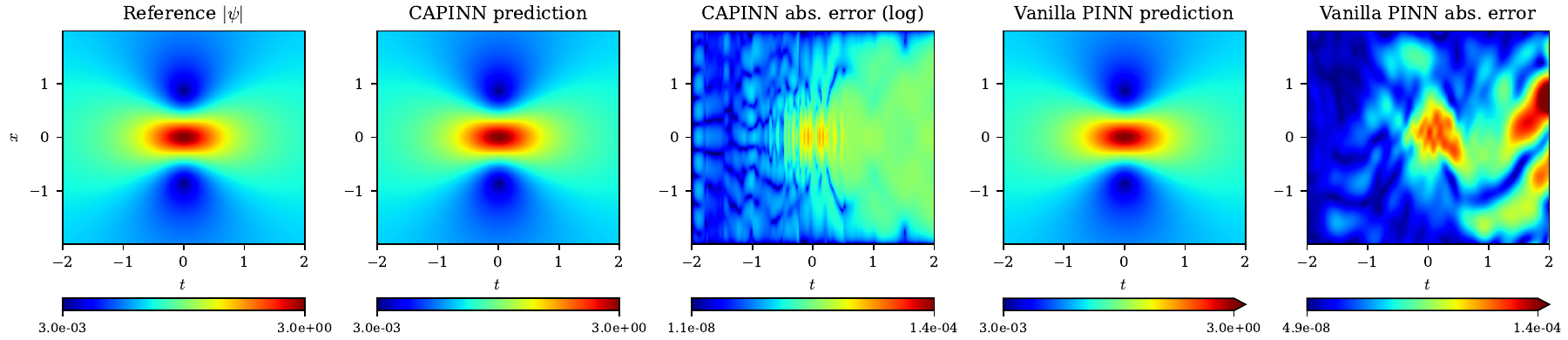}
\caption{Peregrine, conventional box: reference amplitude $|\psi|$, CAPINN and vanilla PINN predictions and complex-field errors. Amplitude relative $L^2$ error: CAPINN $5.77\times10^{-7}$, vanilla PINN $2.32\times10^{-5}$ ($40\times$ larger).}
\label{fig:appendix-peregrine-conventional}
\end{figure}

\begin{figure}[!htbp]
\centering
\includegraphics[width=\textwidth]{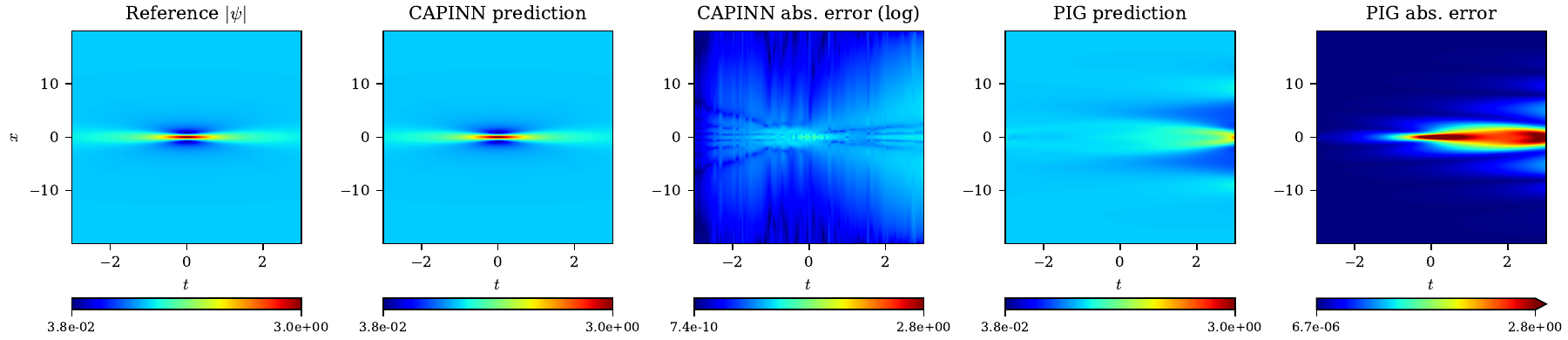}
\caption{Peregrine, wide box: reference amplitude, CAPINN and PIG predictions and complex-field errors. Relative $L^2$ error: CAPINN $4.23\times10^{-7}$, PIG $5.20\times10^{-1}$ (not converged).}
\label{fig:appendix-peregrine-wide}
\end{figure}

\paragraph{Baselines.}
\begin{itemize}
\item \emph{Vanilla PINN.} $4\times100$ network with 513 initial sites, 129 boundary times, and 20,000 Latin-hypercube residual sites. Conventional box: 50,000 Adam steps, then 31,813 L-BFGS-B iterations within the 7200\,s cap, giving amplitude error $2.32\times10^{-5}$. Wide box: 33,626 L-BFGS-B iterations after Adam, reaching $5.66\times10^{-1}$$^\dagger$; the fit misses the focusing event, with peak amplitude 1.18 at $t=0$ against the exact value 3.
\item \emph{PIG.} Conventional box: the optimizer stalls after 526\,s at $2.84\times10^{-3}$; the field at the focus is $-2.999-0.004i$ against the exact $-3$. Wide box: the optimizer stalls after 1691\,s at $5.20\times10^{-1}$$^\dagger$; the focus value is $0.73+0.83i$, and a narrow temporal Gaussian produces large residuals between collocation sites.
\item \emph{Frozen-PINN.} n/a: complex field. A frozen-feature extension for the coupled real and imaginary parts passed its initial-projection check, but its error changed by 18\% when the spatial domain was doubled, failing the pre-registered robustness gate.
\item \emph{Published.} ESA-PINNs-PT reports $(2.48\pm0.38)\times10^{-5}$ amplitude error on the same box and grid \citep{hu2025esa}: a mean over eight float32 runs of a network that learns the full field.
\end{itemize}

\FloatBarrier
\subsection{Benjamin--Ono soliton}
\label{app:benjamin-ono}

\paragraph{Problem.} The Benjamin--Ono equation $u_t+uu_x-\mathcal H u_{xx}=0$, where $\mathcal H$ is the Hilbert transform, with the traveling rational soliton
$$
u(x,t)=\frac{4c}{1+c^2(x-x_0-ct)^2},\qquad c=0.3,\; x_0=0,
$$
on $x\in[-100,100]$, $t\in[0,110]$. The initial trace is prescribed.

\paragraph{Analytic structure.} For fixed $t$, $u$ has simple poles at $x=x_0+ct\pm i/c$ and decays algebraically, as $x^{-2}$. The soliton travels 33 length units over the horizon, so the peak and its tails must be transported over 55 intervals. Because $\mathcal H$ is nonlocal, the operator is evaluated on the whole line: analytically for Cauchy blocks, and for tanh and Gaussian blocks by a 65,536-node FFT on $[-800,800)$ with cubic interpolation to the residual sites.

\paragraph{Configuration.} Tables~\ref{tab:experiment-settings} and~\ref{tab:cpu-gpu-parity} ($29.3\,\mathrm{s}$ on GPU; $3{,}014.0\,\mathrm{s}$ on 1T CPU).

\paragraph{Results.} $4.22\times10^{-7}$. Mixed retains only Cauchy blocks.

\begin{center}
\begin{tabular}{rrrrrl}
\toprule
tanh & Gaussian & Cauchy & tanh + Gaussian & Mixed & C/T/G \\
\midrule
4.52e-4 & 2.55e-3 & 4.22e-7 & 5.93e-4 & 4.22e-7 & 275/0/0 \\
\bottomrule
\end{tabular}
\end{center}

\begin{figure}[!htbp]
\centering
\includegraphics[width=\textwidth]{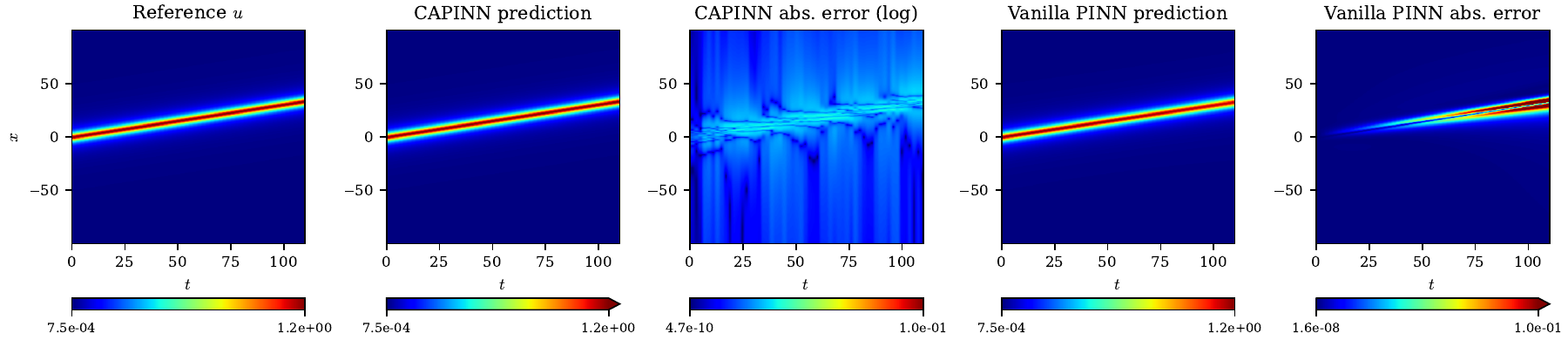}
\caption{Benjamin--Ono: reference, CAPINN and vanilla PINN predictions and errors. Relative $L^2$ error: CAPINN $4.22\times10^{-7}$, vanilla PINN $6.97\times10^{-2}$.}
\label{fig:appendix-benjamin-ono}
\end{figure}

\paragraph{Baselines.}
\begin{itemize}
\item \emph{Vanilla PINN.} $8\times20$ network, 1,025 initial sites (513 in the box, 512 beyond it), 1,485 spatial residual sites over 129 times, soft zero-boundary penalties, and a 3300\,s cap. Error $6.97\times10^{-2}$, with final-time error 0.137; this is a capped finite-box approximation.
\item \emph{PIG.} The optimizer stalls after 2230\,s at $7.21\times10^{-1}$$^\dagger$. The fitted soliton decays and slows: at $t=110$ its peak is 0.33 at $x=13.3$, against 1.2 at $x=33$.
\item \emph{Frozen-PINN.} n/a: nonlocal operator. A frozen-feature extension did not meet the pre-registered initial-projection threshold in physical coordinates.
\item \emph{Published.} No matched published result.
\end{itemize}

\FloatBarrier
\subsection{Gaussian-to-Voigt evolution}
\label{app:voigt}

\paragraph{Problem.} The half-heat equation on the whole line, $u_t=-\gamma(-\partial_{xx})^{1/2}u$ with $\gamma=1$, from Gaussian initial data with standard deviation $\sigma=0.5$, evaluated on the box $x\in[-20,20]$ for $t\in[0,2]$. The solution is the Voigt profile
$$
u(x,t)=(G_\sigma*P_{\gamma t})(x)=\frac{\operatorname{Re}\,w(z)}{\sigma\sqrt{2\pi}},\qquad z=\frac{x+i\gamma t}{\sigma\sqrt2},
$$
where $P_{\gamma t}$ is the Cauchy kernel and $w$ the Faddeeva function.

\paragraph{Analytic structure.} A Gaussian core coexists with algebraic tails $u\sim\gamma t/(\pi x^2)$ for $|x|\to\infty$ and $t>0$. The tails emerge immediately and carry a growing share of the mass. The operator is evaluated as for Benjamin--Ono.

\paragraph{Configuration.} Tables~\ref{tab:experiment-settings} and~\ref{tab:cpu-gpu-parity} ($27.7\,\mathrm{s}$ on GPU; $2{,}445.9\,\mathrm{s}$ on 1T CPU). A check with fourfold padding and eightfold nodes on the short-horizon fits changed $\gamma|D|u$ by less than $5\times10^{-7}$.

\paragraph{Results.} $6.74\times10^{-6}$. Mixed combines all three representation classes and is $7.7\times$ more accurate than the best single-class configuration. On the shorter horizon $t\in[0,0.5]$ the factor is $14.7\times$.

\begin{center}
\begin{tabular}{lrrrrrl}
\toprule
Horizon & tanh & Gaussian & Cauchy & tanh + Gaussian & Mixed & C/T/G \\
\midrule
$t\in[0,2]$ & 2.65e-4 & 8.54e-4 & 5.19e-5 & 2.32e-4 & 6.74e-6 & 85/31/87 \\
$t\in[0,0.5]$ & 7.49e-5 & 4.76e-4 & 6.36e-5 & 5.02e-5 & 4.34e-6 & 23/15/20 \\
\bottomrule
\end{tabular}
\end{center}

\begin{figure}[!htbp]
\centering
\includegraphics[width=\textwidth]{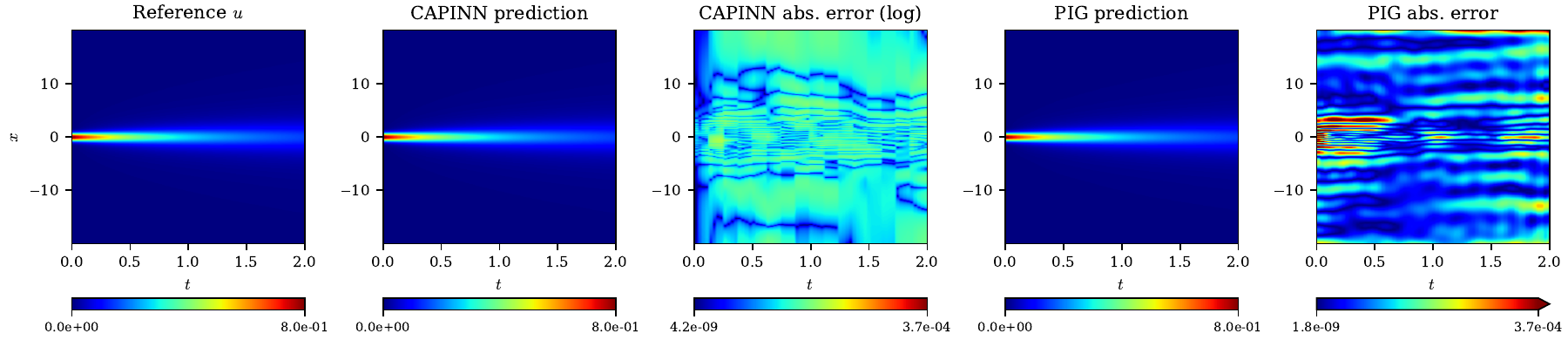}
\caption{Voigt: reference, CAPINN and PIG predictions and errors. Relative $L^2$ error: CAPINN $6.74\times10^{-6}$, PIG $1.57\times10^{-3}$ ($230\times$ larger).}
\label{fig:appendix-voigt}
\end{figure}

\paragraph{Baselines.}
\begin{itemize}
\item \emph{Vanilla PINN.} $8\times20$ network, 1,367 spatial residual sites, and a 3600\,s cap. Error $3.78\times10^{-3}$, a capped finite-box approximation with far-boundary discrepancy $9.2\times10^{-5}$.
\item \emph{PIG.} $1.57\times10^{-3}$. The optimizer stops after 2633\,s, and the gradient at the stop is not stationary. Accuracy is limited by the initial-data fit (error $1.7\times10^{-3}$) and by the algebraic tail near the box edge. The first attempt exceeded GPU memory before its first evaluation; the reported run evaluates the identical objective in chunks of eight time slices.
\item \emph{Frozen-PINN.} n/a: nonlocal operator. No frozen-feature extension candidate passed the pre-registered initial-projection gate.
\item \emph{Published.} No matched published result.
\end{itemize}

\FloatBarrier
\subsection{Michelson--Sivashinsky equation}
\label{app:ms}

\paragraph{Problem.} The slope form of the Michelson--Sivashinsky equation, $u_t+uu_x=\nu u_{xx}+|D|u$ with $\nu=0.12$, where $|D|$ has Fourier multiplier $|k|$, on the periodic domain $x\in[-\pi,\pi]$ with $t\in[0,4]$ and $u(x,0)=0.35\sin x+0.2\sin(2x+0.7)-0.1\cos 3x$.

\paragraph{Analytic structure.} The equation admits exact pole-decomposition solutions, in which the slope is a finite sum of contributions from complex-conjugate poles whose positions evolve by a closed system of ordinary differential equations \citep{thual1985pole}. Our initial data are trigonometric, not of pole form, so no closed-form solution is used. The reference is a Fourier spectral solution; a refined Fourier ETDRK4 solve with 2048 modes and $\Delta t=3.125\times10^{-5}$ agrees with it to $1.7\times10^{-11}$.

\paragraph{Configuration.} Tables~\ref{tab:experiment-settings} and~\ref{tab:cpu-gpu-parity} ($113.3\,\mathrm{s}$ on GPU; $1{,}253.8\,\mathrm{s}$ on 1T CPU).

\paragraph{Tuning.} With the initial $M/n_t=5/7$, the error plateaus at $3.07\times10^{-2}$. Increasing the time resolution to $7/11$ reduces it to $2.01\times10^{-3}$ ($15.3\times$). This change was applied to the Mixed configuration only, after inspecting the result; the single-class ablation below uses the initial setting.

\paragraph{Results.} $1.34\times10^{-3}$ on GPU ($2.01\times10^{-3}$ on single-thread CPU; Table~\ref{tab:cpu-gpu-parity}), the least accurate CAPINN case. The remaining error is dominated by a front crossing the periodic boundary, which all representation classes share. At the initial setting the classes are close; Cauchy alone is most accurate.

\begin{center}
\begin{tabular}{rrrrrl}
\toprule
tanh & Gaussian & Cauchy & tanh + Gaussian & Mixed & C/T/G \\
\midrule
2.94e-2 & 2.96e-2 & 2.72e-2 & 3.60e-2 & 3.07e-2 & 252/160/184 \\
\bottomrule
\end{tabular}
\end{center}

\begin{figure}[!htbp]
\centering
\includegraphics[width=\textwidth]{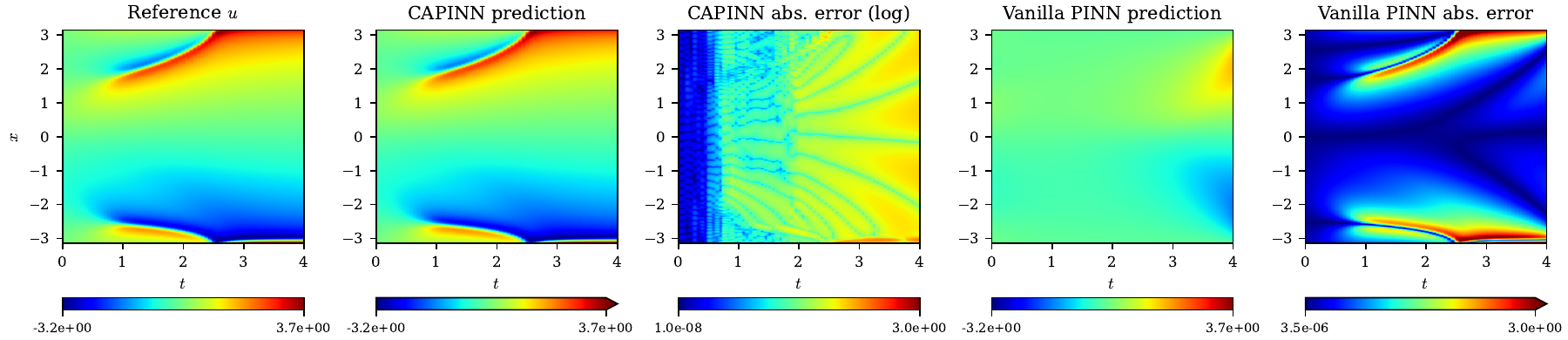}
\caption{Michelson--Sivashinsky: reference, CAPINN and vanilla PINN predictions and errors. Relative $L^2$ error: CAPINN $2.01\times10^{-3}$, vanilla PINN $8.45\times10^{-1}$ (not converged).}
\label{fig:appendix-ms}
\end{figure}

\paragraph{Baselines.}
\begin{itemize}
\item \emph{Vanilla PINN.} $8\times20$ network with periodic value and derivative penalties, 10,000 Adam steps (phase cap 1800\,s) followed by L-BFGS-B, and a 3600\,s cap. Error $8.45\times10^{-1}$$^\dagger$; the PDE residual on unused sites has RMS 0.128.
\item \emph{PIG.} Reaches the 3600\,s cap at $9.88\times10^{-1}$$^\dagger$, with the optimizer stalled; the PDE residual on unused sites has RMS 0.138.
\item \emph{Frozen-PINN.} n/a: nonlocal operator. In a frozen-feature extension, 10 of 15 configurations integrated to $t=4$ and 5 stopped with step-size failures; the completed runs did not pass the PDE-residual and periodic-derivative validation.
\item \emph{Published.} No matched published result for a single-instance solve.
\end{itemize}

\FloatBarrier
\subsection{Periodic heat}
\label{app:heat}

\paragraph{Problem.} $u_t=0.02\,u_{xx}$ on the periodic domain $x\in[-\pi,\pi]$, $t\in[0,2]$, from a periodized normalized Gaussian with center 0.37 and standard deviation 0.12.

\paragraph{Analytic structure.} The Fourier coefficients of the solution decay like $\exp(-(\sigma^2/2+0.02\,t)k^2)$, so the solution is entire in $x$, with no finite singularities. It is a smooth control, in which Gaussian blocks are expected to suffice. The reference evolves the Fourier modes exactly.

\paragraph{Configuration.} Tables~\ref{tab:experiment-settings} and~\ref{tab:cpu-gpu-parity} ($8.3\,\mathrm{s}$ on GPU; $99.5\,\mathrm{s}$ on 1T CPU).

\paragraph{Tuning.} With the initial settings $M/n_t=5/7$ and $\varepsilon=10^{-6}$, the error is $3.23\times10^{-7}$. Increasing the time resolution to $7/11$ and lowering the growth tolerance to $10^{-8}$ reduce it to $4.87\times10^{-9}$ ($66\times$). As for Michelson--Sivashinsky, this applies to the Mixed configuration only; the ablation below uses the initial settings.

\paragraph{Results.} $4.87\times10^{-9}$. CAPINN selects only Gaussian blocks (0/0/91 at the tuned setting) and matches the Gaussian-only error at the initial setting.

\begin{center}
\begin{tabular}{rrrrrl}
\toprule
tanh & Gaussian & Cauchy & tanh + Gaussian & Mixed & C/T/G \\
\midrule
9.47e-7 & 3.23e-7 & 2.85e-5 & 3.23e-7 & 3.23e-7 & 0/0/72 \\
\bottomrule
\end{tabular}
\end{center}

\begin{figure}[!htbp]
\centering
\includegraphics[width=\textwidth]{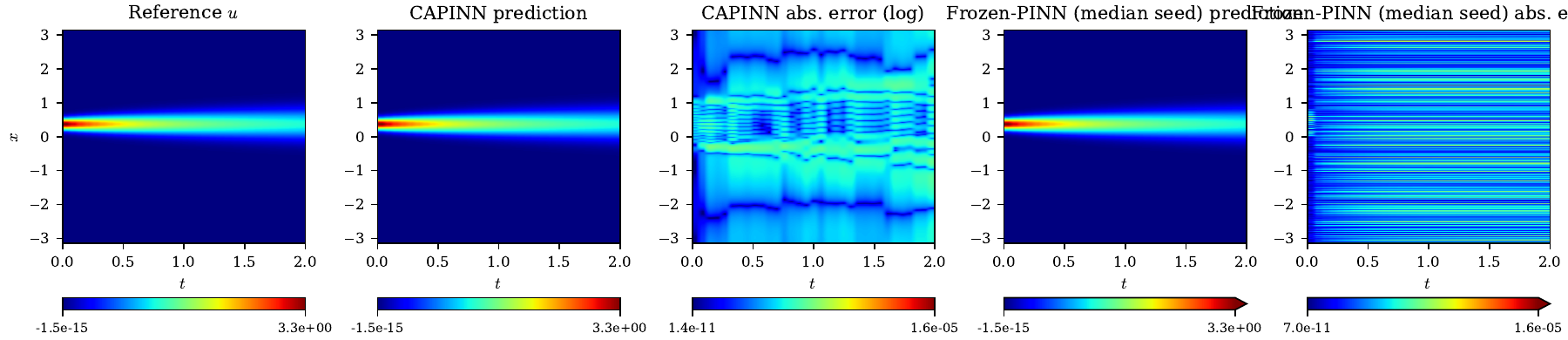}
\caption{Periodic heat: reference, CAPINN and Frozen-PINN (median of five seeds) predictions and errors. Relative $L^2$ error: CAPINN $4.87\times10^{-9}$, Frozen-PINN $1.2\times10^{-5}$ for the seed shown ($2.1\times10^{-5}$ mean over five seeds).}
\label{fig:appendix-heat}
\end{figure}

\paragraph{Baselines.}
\begin{itemize}
\item \emph{Vanilla PINN.} $8\times20$ network, 512 initial and residual sites over 129 times, periodic value and derivative penalties, and a 3600\,s L-BFGS-B cap. Error $4.69\times10^{-5}$.
\item \emph{PIG.} The optimizer stalls after 1407\,s at $1.85\times10^{-4}$.
\item \emph{Frozen-PINN.} The released diffusion solver with 1024 inner and 256 outer features, 512 construction points, ODE tolerance $10^{-8}$, and SVD cutoff $10^{-10}$. The solver's unit diffusion is mapped exactly by the time scaling $s=0.02t$. This configuration was fixed before scoring on our grid. Error $(2.1\pm1.7)\times10^{-5}$ over seeds 1--5, about 0.8\,s per fit.
\item \emph{Published.} No matched published result.
\end{itemize}

\FloatBarrier
\subsection{Viscous Burgers equation}
\label{app:burgers}

\paragraph{Problem.} $u_t+uu_x=(0.01/\pi)u_{xx}$ on $x\in[-1,1]$, $t\in[0,1]$, with $u(x,0)=-\sin\pi x$. We solve it on the periodic domain; the solution is odd, so it satisfies the homogeneous Dirichlet conditions used in the published comparisons.

\paragraph{Properties.} A steep front forms at $x=0$ near $t=1/\pi\approx0.32$, the breaking time of the inviscid problem; its width then scales with the viscosity. The reference is a Fourier ETDRK4 solution; the coarse--fine difference between 1024 and 2048 modes is $1.40\times10^{-6}$.

\paragraph{Configuration.} Tables~\ref{tab:experiment-settings} and~\ref{tab:cpu-gpu-parity} ($134.8\,\mathrm{s}$ on GPU; $5{,}919.1\,\mathrm{s}$ on 1T CPU).

\paragraph{Tuning.} With the initial $n_x=513$, the error is $3.94\times10^{-5}$ and grows after the front forms. Two diagnostics narrowed down the cause. First, the width grid already contains widths down to 0.008, so the front width was available. Second, in a four-interval diagnostic at 1026 nodes, enforcing exact continuity at interval entrances increased the validation residual by a geometric mean of $5.2\times$, so the weighted continuity treatment was kept. Increasing the spatial collocation to $n_x=769$ for every representation configuration reduces the error to $3.74\times10^{-6}$ ($10.5\times$). A small shared sawtooth near $t\approx0.3$ remains.

\paragraph{Results.} $3.91\times10^{-6}$ on GPU ($3.74\times10^{-6}$ on single-thread CPU; Table~\ref{tab:cpu-gpu-parity}). The full mixture is most accurate among the representation configurations. With tanh and Gaussian only, growth stops at interval 6 after a candidate fails the acceptance test; that error reflects the stalled growth rather than the excluded representation class alone.

\begin{center}
\begin{tabular}{rrrrrl}
\toprule
tanh & Gaussian & Cauchy & tanh + Gaussian & Mixed & C/T/G \\
\midrule
9.29e-6 & 1.81e-3 & 1.24e-5 & 3.22e-2 & 3.74e-6 & 212/135/163 \\
\bottomrule
\end{tabular}
\end{center}

\begin{figure}[!htbp]
\centering
\includegraphics[width=\textwidth]{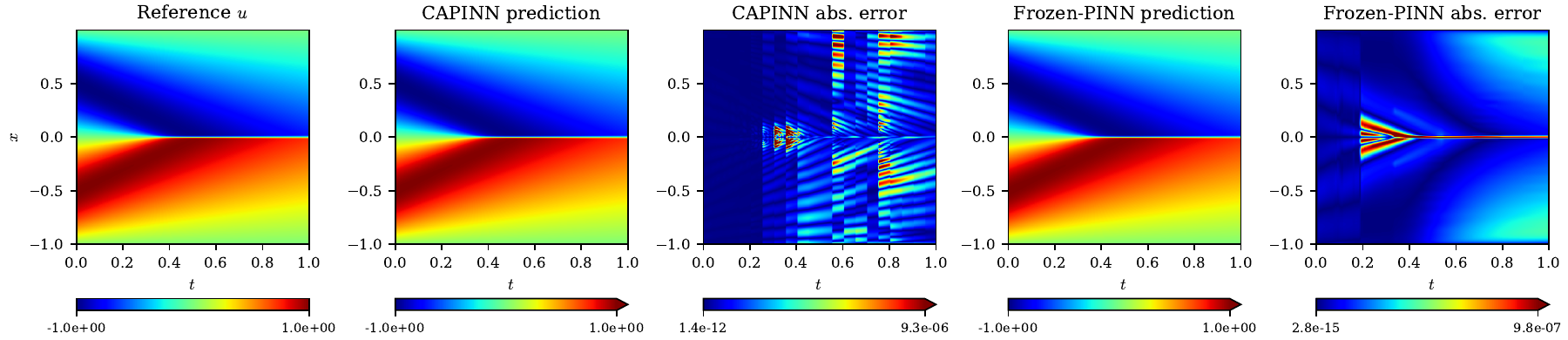}
\caption{Burgers: reference, CAPINN and Frozen-PINN predictions and errors. Relative $L^2$ error: CAPINN $3.74\times10^{-6}$, Frozen-PINN $3.43\times10^{-7}$ ($10.9\times$ smaller than CAPINN).}
\label{fig:appendix-burgers}
\end{figure}

\paragraph{Baselines.}
\begin{itemize}
\item \emph{Vanilla PINN.} The authors' Burgers recipe: $8\times20$ network, 100 initial and boundary observations, and 10,000 Latin-hypercube residual sites plus 456 initial and boundary sites. L-BFGS-B stops on the source gradient tolerance after 262\,s at $9.91\times10^{-4}$.
\item \emph{Frozen-PINN.} The released Burgers solver and accuracy configuration: width 550, nine time blocks, 4,000 initial and 1,000 later interior points, 20,000 resampling points, and LSODA with tolerance $10^{-6}$. It reaches $3.43\times10^{-7}$ in 3.29\,s, $10.9\times$ lower error than CAPINN. The authors report $(2.27\pm0.69)\times10^{-7}$.
\item \emph{PIG.} Reaches the 3600\,s cap at $1.15\times10^{-1}$$^\dagger$; initial, boundary, and PDE errors remain substantial.
\item \emph{Published.} vRBA with SSBroyden reports $8.25\times10^{-9}$ on the authors' grid and budget \citep{toscano2026variational}. This is below our reference's coarse--fine difference, so our scoring cannot rank methods at that level.
\end{itemize}

\FloatBarrier
\subsection{Allen--Cahn equation}
\label{app:allen-cahn}

\paragraph{Problem.} $u_t=10^{-4}u_{xx}+5(u-u^3)$ on the periodic domain $x\in[-1,1]$, $t\in[0,1]$, with $u(x,0)=x^2\cos\pi x$.

\paragraph{Properties.} The reaction drives the solution toward the stable states $\pm1$. Interfaces sharpen to width of order $\sqrt{10^{-4}/5}\approx0.0045$ and then evolve slowly. The initial data are continuous but not smooth under periodic extension: $u_x(\pm1,0)=\mp2$. The reference is a Fourier ETDRK4 solution; the coarse--fine difference between 1024 and 2048 modes is $3.71\times10^{-6}$.

\paragraph{Configuration.} Tables~\ref{tab:experiment-settings} and~\ref{tab:cpu-gpu-parity} ($131.9\,\mathrm{s}$ on GPU; $3{,}927.4\,\mathrm{s}$ on 1T CPU).

\paragraph{Tuning.} With the initial entrance weight $\lambda_e=3$, the error is $3.55\times10^{-4}$ and accumulates across interval boundaries. Raising $\lambda_e$ to 30 for every representation configuration reduces it to $4.09\times10^{-5}$ ($8.7\times$). Localized error at the periodic seam at early times, caused by the derivative jump in the initial data, remains.

\paragraph{Results.} $4.05\times10^{-5}$ on GPU ($4.09\times10^{-5}$ on single-thread CPU; Table~\ref{tab:cpu-gpu-parity}). Here the configuration without the Cauchy representation is most accurate, at $2.24\times10^{-5}$: the problem tests interface resolution and is a counterexample to a uniform benefit from Cauchy enrichment.

\begin{center}
\begin{tabular}{rrrrrl}
\toprule
tanh & Gaussian & Cauchy & tanh + Gaussian & Mixed & C/T/G \\
\midrule
3.81e-5 & 3.22e-4 & 2.08e-4 & 2.24e-5 & 4.09e-5 & 180/217/212 \\
\bottomrule
\end{tabular}
\end{center}

\begin{figure}[!htbp]
\centering
\includegraphics[width=0.6\textwidth]{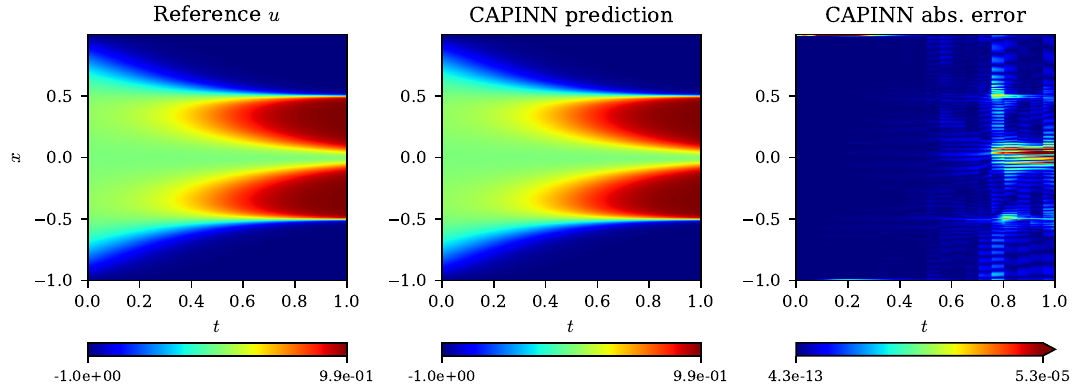}
\caption{Allen--Cahn: reference, CAPINN prediction and error. The error scale is linear and capped at the 99.5th percentile; the saturated values are the early-time seam spikes near $x=\pm1$. Relative $L^2$ error: CAPINN $4.09\times10^{-5}$; published PIG $1.04\times10^{-4}$ and vRBA $1.88\times10^{-6}$.}
\label{fig:appendix-allen-cahn}
\end{figure}

\paragraph{Baselines.}
\begin{itemize}
\item \emph{Vanilla PINN.} $8\times20$ network with periodic penalties and a 3600\,s cap (1,930 Adam steps, then 1,619 L-BFGS-B iterations). Error $9.92\times10^{-1}$$^\dagger$.
\item \emph{PIG.} Table~\ref{tab:benchmark-results} reports the authors' published $(1.04\pm0.41)\times10^{-4}$ over three seeds for exactly this problem \citep[Table~1]{kang2025pig}. Their Allen--Cahn recipe (4,000 Gaussians with feature dimension one, Adam, a causal loss, and NTK-based loss balancing) is not included in the released code, and several of its settings are unstated. Our replication with the released two-dimensional recipe stalls after 3279\,s at $9.91\times10^{-1}$$^\dagger$; Gaussian widths collapse and produce narrow residual spikes between collocation sites.
\item \emph{Frozen-PINN.} No released Allen--Cahn solver exists. Applying the released periodic nonlinear construction (the Kuramoto--Sivashinsky example) with the Allen--Cahn right-hand side gives $2.07^\dagger$ on all five seeds, for two independent reasons: the periodic outer basis contains no constant mode, while $u_0$ has mean $-2/\pi^2$; and the example's initial fit also matches the derivatives $u_x$, $u_{xx}$, and $u_{xxxx}$, while for this $u_0$, $u_x$ jumps from $+2$ to $-2$ across the periodic boundary. Adding a constant outer mode and replacing derivative-matching initialization with a value-only $L^2$ projection reduces the five-seed error to $6.23\times10^{-3}\pm1.7\times10^{-6}$ (Table~\ref{tab:benchmark-results} and Appendix~\ref{app:construction-controls}).
\item \emph{Published.} vRBA with SSBroyden reports $1.88\times10^{-6}$ on the authors' grid and budget \citep{toscano2026variational}; our reference's coarse--fine difference ($3.71\times10^{-6}$) is of the same order.
\end{itemize}

\FloatBarrier
\section{Student-t Flow: out-of-domain evidence}
\label{app:tflow-selection}
\label{sec:experiment-tflow}

We apply CAPINN to Student-t Flow \citep{pandey2025heavy}, the heavy-tailed variant of flow matching \citep{lipman2023flow}, to test residual-guided representation construction beyond PDE solving. The path is $x_t=tx_1+(1-t)n$, with source noise $n\sim t_3(0,I_2)$ and a four-mode, heavy-tailed Student-$t_3$ target. Every configuration has one forced affine block and at most four analytic blocks from the same fixed dictionary: centers on a $5\times5$ grid, endpoint widths $\{0.45,0.9,\sqrt3\}$, and fixed trajectories $tc$. In this two-dimensional setting each analytic block has three spatial functions (a radial profile and two directional components; for the tanh-derived class, $\tanh r_1$, $\tanh r_2$, and their product), four temporal polynomials, and two output dimensions, hence 24 output coefficients; the affine block also has 24, giving every pure and mixed dictionary the same 120-coefficient cap. CAPINN scores blocks from the source-noise residual on a selection split, freezes accepted geometry, refits coefficients on fit data by ridge-regularized least squares (ridge $10^{-7}$, scaled by the mean diagonal of the Gram matrix), and chooses model size by validation noise MSE. The 12,000 paired samples are split 60/15/15/10 into fit, selection, validation, and independent audit sets; generated metrics use a common 80-step RK4 sampler and are never used for selection.

An exploratory five-seed pilot (seeds 20261560--20261564) found the same direction in four paired runs, although pure Cauchy had the lowest mean SW1. It motivated a 20-seed confirmation whose protocol, seeds, primary comparison, and success criteria were fixed before it was run (included in the supplementary material); the pilot is not pooled with the confirmation. On the 20 new paired seeds, Mixed CAPINN retains a Cauchy block in every run and lowers generated sliced Wasserstein-1 (SW1) relative to the otherwise identical mixed dictionary without the Cauchy representation in 18 of them. The paired difference, defined as no-Cauchy SW1 minus Mixed CAPINN SW1, is $0.0574\pm0.0374$ (mean $\pm$ sample standard deviation); its $95\%$ bootstrap interval is $[0.0420,0.0740]$, and an exact one-sided sign-flip test gives $p=3.8\times10^{-6}$. This controlled comparison demonstrates the contribution of Cauchy enrichment to the selected velocity basis in this fixed-budget transport task.

The single-class rows provide descriptive context rather than a second registered comparison. Mixed has the lowest mean SW1, but pure Cauchy's mean includes one high-error seed ($0.853$); its median SW1 is $0.171$, close to Mixed's $0.163$, and Mixed is lower than pure Cauchy in 12 of the 20 paired seeds. Both tail audits favor Mixed on average, but neither was registered as a hypothesis test and both have substantial variation. The registered comparison establishes the gain from Cauchy enrichment; the single-class and tail results characterize its behavior across seeds.

\begin{table}[!htbp]
\centering
\caption{Confirmatory Student-t Flow audit over 20 paired seeds (mean $\pm$ sample SD; SW1 is the pre-registered primary metric, and the two tail columns are descriptive held-out audits).}
\label{tab:tflow-results}
\setlength{\tabcolsep}{2.6pt}

\begin{tabularx}{\textwidth}{@{}>{\raggedright\arraybackslash}Xrr>{\raggedright\arraybackslash}X@{}}
\toprule
Method & coeffs & SW1 $\downarrow$ & paired result \\
\midrule
Pure Cauchy & $111.6\pm22.4$ & .2188 $\pm$ .1716 & --- \\
Mixed CAPINN & $90.0\pm23.2$ & .1851 $\pm$ .0986 & 18/20; $p=3.8\mathrm{e}{-6}$ \\
Mixed without Cauchy & $93.6\pm26.9$ & .2426 $\pm$ .0890 & --- \\
Pure Gaussian & $110.4\pm22.6$ & .2263 $\pm$ .0530 & --- \\
Pure tanh-derived & $98.4\pm25.7$ & .3078 $\pm$ .1637 & --- \\
\bottomrule
\end{tabularx}
\par\medskip
\begin{tabularx}{\textwidth}{@{}>{\raggedright\arraybackslash}Xrr@{}}
\toprule
Method & $q_{99.5}$ rel. err. & tail mass err. \\
\midrule
Pure Cauchy & .1207 $\pm$ .2822 & .00451 $\pm$ .01186 \\
Mixed CAPINN & .0829 $\pm$ .0660 & .00228 $\pm$ .00187 \\
Mixed without Cauchy & .1533 $\pm$ .2293 & .00308 $\pm$ .00490 \\
Pure Gaussian & .1199 $\pm$ .1056 & .00238 $\pm$ .00182 \\
Pure tanh-derived & .1699 $\pm$ .3662 & .00762 $\pm$ .01440 \\
\bottomrule
\end{tabularx}
\normalsize
\end{table}

\begin{figure}[!htbp]
\centering
\includegraphics[width=0.88\textwidth]{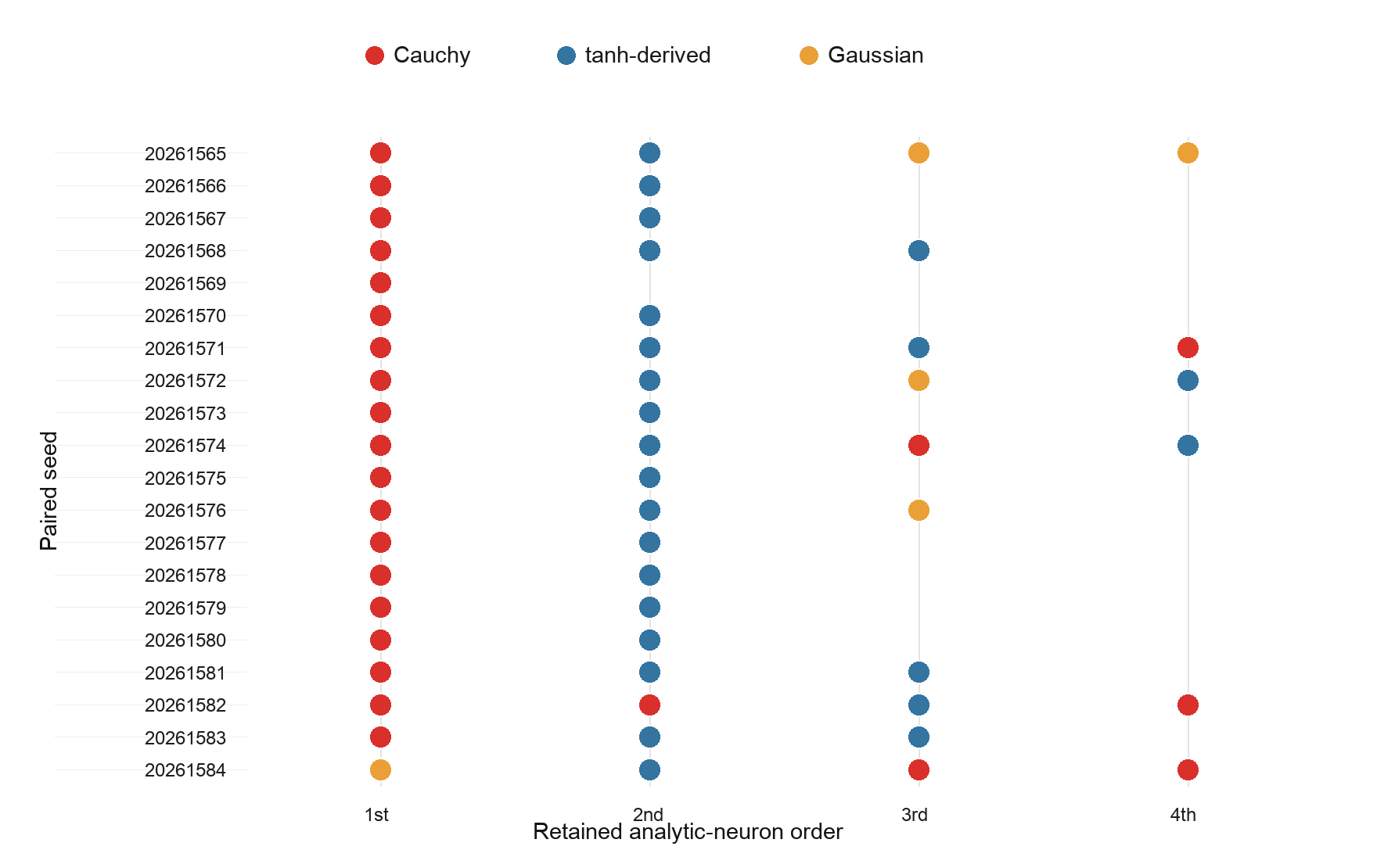}
\caption{Retained analytic blocks by selection order across the 20 confirmatory Mixed Student-t Flow seeds (forced affine block omitted; empty cells indicate candidates pruned by residual validation).}
\label{fig:tflow-selection}
\end{figure}

Figure~\ref{fig:tflow-selection} shows the analytic blocks retained by residual validation across the 20 confirmatory Mixed runs: Cauchy is selected first in 19 of 20 seeds and retained in all 20, while tanh-derived and Gaussian blocks enter as later corrections when validation retains a larger prefix.

\FloatBarrier
\section{Extended ablations and multidimensional PDEs}
\label{app:extended-rebuttal}

This appendix reports the controlled ablations, diagnostic extensions, and multidimensional PDE evaluations referenced in Section~\ref{sec:experiments}.

\subsection{Multi-seed baselines, adaptive collocation, and architecture comparisons}
\label{app:multiseed-rad}

\paragraph{Multi-seed tuning and adaptive collocation.} Across three-seed baseline evaluations (Table~\ref{tab:multiseed-baselines}), hyperparameter tuning, periodic collocation resampling (every 25 Adam steps), and residual-based adaptive collocation (RAD and RAR-D; \citealp{wu2023sampling}) improve PINN and PIG on Burgers ($2.1\times$ and $3.7\times$) and lower Benjamin--Ono PINN error to $1.62\times10^{-3}$, but leave a three-to-six-order-of-magnitude gap relative to CAPINN on rational waves and algebraic tails. Reallocating collocation points concentrates residual weight near the wave peak without altering the exponential spatial decay of $\tanh$ and Gaussian features in $x^{-2}$ tails (Table~\ref{tab:tail-progression-full}). On Burgers and wide Peregrine, we run a 28-configuration search on seed~0 ($2\text{ problems}\times[4\text{ PINN}+(2\text{ fixed}+4\text{ resampled}+4\text{ resampled+L-BFGS})\text{ PIG}]$) and select the setting minimizing the unweighted composite physics-validation score $\sqrt{\mathrm{MSE}_{\mathrm{PDE}}+\mathrm{MSE}_{\mathrm{IC}}+\mathrm{MSE}_{\mathrm{BC}}}$ on held-out interior, initial, and boundary points without solution labels, aggregating seeds $0$--$2$ in the three-seed means. Baseline subgroups share problem-specific wall-clock caps: $600\,\mathrm{s}$ on CPU for all Burgers baselines, $1{,}200\,\mathrm{s}$ on GPU for wide Peregrine baselines, and on Benjamin--Ono a $600\,\mathrm{s}$ GPU cap for uniform PINN and a shared $3{,}600\,\mathrm{s}$ float64 GPU cap for temporal RAD, RAR-D, and resampled PIG (stopping at $1{,}690\,\mathrm{s}$, $298\,\mathrm{s}$, and $1{,}998\,\mathrm{s}$ mean fit times).

\begin{table}[!htbp]
\centering

\setlength{\tabcolsep}{2.8pt}
\caption{Three-seed baseline evaluation (mean $\pm$ sample SD relative $L^2$ error across seeds $0$--$2$) under default and physics-validation-selected hyperparameters, periodic PIG collocation resampling, and residual-based adaptive collocation (RAD and RAR-D; \citealp{wu2023sampling}), alongside deterministic GPU CAPINN (timings in Table~\ref{tab:cpu-gpu-parity}).}
\label{tab:multiseed-baselines}
\begin{tabularx}{\textwidth}{@{}>{\raggedright\arraybackslash}X>{\raggedright\arraybackslash}X>{\raggedright\arraybackslash}X>{\raggedright\arraybackslash}X@{}}
\toprule
Problem & CAPINN (GPU) & PINN (3 seeds)$^a$ & PIG (best 3-seed mode)$^b$ \\
\midrule
Peregrine, conv. & \textbf{8.84e-7} & 1.13e+0 $\pm$ 5.4e-2 & 3.16e-1 $\pm$ 7.6e-2 (resamp.) \\
Peregrine, wide & \textbf{4.23e-7} & 4.30e-1 $\pm$ 3.7e-2 & 4.31e-1 $\pm$ 5.2e-2 (resamp.+L-BFGS) \\
Benjamin--Ono & \textbf{4.22e-7} & 5.20e-3 $\pm$ 2.0e-3$^c$ & 1.04e-1 $\pm$ 2.8e-2 (resamp.) \\
Voigt & \textbf{6.74e-6} & 1.36e-2 $\pm$ 5.0e-5 & 1.39e-2 $\pm$ 7.1e-4 (resamp.) \\
Periodic heat & \textbf{4.87e-9} & 1.73e-4 $\pm$ 6.3e-5 & 1.53e-4 $\pm$ 5.5e-5 (resamp.) \\
Burgers & \textbf{3.91e-6} & 2.98e-4 $\pm$ 6.2e-5$^a$ & 7.45e-2 $\pm$ 8.0e-3 (tuned resamp.)$^b$ \\
Allen--Cahn & \textbf{4.05e-5} & 6.90e-1 $\pm$ 2.7e-1 & 8.36e-2 $\pm$ 1.6e-3 (resamp.) \\
\bottomrule
\end{tabularx}
\par\medskip
\begin{tabularx}{\textwidth}{@{}>{\raggedright\arraybackslash}X>{\raggedright\arraybackslash}X>{\raggedright\arraybackslash}X@{}}
\toprule
Problem & PINN + RAD & PINN + RAR-D \\
\midrule
Peregrine, conv. & --- & --- \\
Peregrine, wide & 4.43e-1 $\pm$ 2.5e-2 & 4.96e-1 $\pm$ 3.3e-3 \\
Benjamin--Ono & 1.62e-3 $\pm$ 1.8e-4 & 3.59e-3 $\pm$ 2.8e-4 \\
Voigt & --- & --- \\
Periodic heat & --- & --- \\
Burgers & 1.09e-3 $\pm$ 8.7e-4 & 6.20e-4 $\pm$ 2.8e-4 \\
Allen--Cahn & --- & --- \\
\bottomrule
\end{tabularx}
\par\vspace{2pt}
\begin{minipage}{\textwidth}

$^a$ On Burgers ($600\,\mathrm{s}$ CPU cap), physics-validation tuning improves 3-seed PINN from $6.16\times10^{-4}\pm1.6\times10^{-4}$ (default) to $2.98\times10^{-4}\pm6.2\times10^{-5}$; on wide Peregrine ($1{,}200\,\mathrm{s}$ GPU cap), validation selects the default setting ($0.430\pm0.037$). $^b$ On Burgers ($600\,\mathrm{s}$ CPU cap), physics-validation tuning improves resampled PIG from $0.274\pm0.025$ to $0.0745\pm0.0080$ (fixed L-BFGS: $0.387\pm0.003$; resampled Adam+L-BFGS: $0.107\pm0.007$). $^c$ $600\,\mathrm{s}$ GPU PINN ($3{,}600\,\mathrm{s}$ CPU PINN is $7.01\times10^{-3}\pm5.4\times10^{-3}$); Benjamin--Ono RAD, RAR-D, and resampled PIG share a $3{,}600\,\mathrm{s}$ float64 GPU cap.
\end{minipage}
\end{table}

\paragraph{1D-Reaction, 1D-Wave, AC-PKAN comparisons, and periodic Frozen-PINN adaptation.} On the 1D-Reaction ($u_t-\rho u(1-u)=0$, $\rho=5$ on $[0,2\pi]\times[0,1]$) and 1D-Wave ($u_{tt}-4u_{xx}=0$ on $[0,1]\times[0,1]$) benchmarks of \citet[Table~1]{zhang2026acpkan} (Table~\ref{tab:reaction-wave-seeds}), unchanged three-family CAPINN attains $6.07\times10^{-5}$ and $2.08\times10^{-6}$ relative $L^2$ error in $10.9\,\mathrm{s}$ and $7.3\,\mathrm{s}$ on GPU ($2.86\times10^{-12}$ in $4.7\,\mathrm{s}$ when harmonic blocks are included on 1D-Wave), improving on both local multi-seed baselines and published AC-PKAN and PINNsFormer results. Under our tested configurations and $60$--$240\,\mathrm{s}$ GPU budgets, the AC-PKAN architecture ($97\text{k}$--$460\text{k}$ parameters) attains relative $L^2$ errors of $1.52\times10^{-2}$ on periodic heat, $1.21\times10^{-2}$ on Voigt, and $0.60$--$3.35$ on wide-domain Peregrine and Benjamin--Ono. Finally, Table~\ref{tab:frozen-pinn-repair} shows how adapting the released periodic Frozen-PINN formulation (written for zero-mean, smooth Kuramoto--Sivashinsky initial data) to Allen--Cahn by appending a constant outer mode and using a value-only $L^2$ initial projection reduces five-seed error by $332\times$ ($2.07\to6.23\times10^{-3}$).

\begin{table}[!htbp]
\centering
\setlength{\tabcolsep}{5pt}
\caption{1D-Reaction and 1D-Wave benchmark comparison: relative mean absolute error (rMAE) and relative root mean square error (rRMSE, equal to relative $L^2$ error). Local baseline values are mean $\pm$ sample SD across seeds; CAPINN is deterministic ($10.9\,\mathrm{s}$ and $7.3\,\mathrm{s}$ on GPU).}
\label{tab:reaction-wave-seeds}
\label{tab:acpkan-transfer}
\begin{tabularx}{\textwidth}{@{}>{\raggedright\arraybackslash}X>{\raggedright\arraybackslash}Xrrr@{}}
\toprule
Problem & Method & Seeds & rMAE & rRMSE \\
\midrule
1D-Reaction & Vanilla PINN & 3 & 1.05e-2 $\pm$ 2.1e-3 & 1.99e-2 $\pm$ 3.6e-3 \\
1D-Reaction & PIG & 3 & 3.48e-3 $\pm$ 3.3e-3 & 1.04e-2 $\pm$ 1.0e-2 \\
1D-Reaction & Frozen-PINN (SWIM-ODE, CPU) & 5 & 2.89e-5 $\pm$ 2.2e-6 & 1.66e-4 $\pm$ 2.0e-5 \\
1D-Reaction & AC-PKAN \citep[Table~1]{zhang2026acpkan} & --- & 3.75e-2 & 9.69e-2 \\
1D-Reaction & PINNsFormer \citep[Table~1]{zhang2026acpkan} & --- & 1.52e-2 & 3.00e-2 \\
1D-Reaction & CAPINN $\{C,T,G\}$ & --- & \textbf{2.18e-5} & \textbf{6.07e-5} \\
\midrule
1D-Wave & Vanilla PINN & 3 & 4.50e-1 $\pm$ 6.0e-2 & 4.47e-1 $\pm$ 4.6e-2 \\
1D-Wave & PIG & 3 & 7.55e-1 $\pm$ 5.8e-2 & 7.50e-1 $\pm$ 5.5e-2 \\
1D-Wave & Frozen-PINN (SWIM-ODE, CPU) & 5 & 3.61e-6 $\pm$ 2.7e-6 & 4.62e-6 $\pm$ 3.3e-6 \\
1D-Wave & Frozen-PINN (space--time tanh, CPU) & 5 & 5.04e-6 $\pm$ 2.1e-6 & 6.11e-6 $\pm$ 2.5e-6 \\
1D-Wave & AC-PKAN \citep[Table~1]{zhang2026acpkan} & --- & 1.10e-3 & 1.10e-3 \\
1D-Wave & PINNsFormer \citep[Table~1]{zhang2026acpkan} & --- & 2.70e-1 & 2.82e-1 \\
1D-Wave & CAPINN $\{C,T,G\}$ & --- & \textbf{1.92e-6} & \textbf{2.08e-6} \\
\bottomrule
\end{tabularx}
\end{table}

\begin{table}[!htbp]
\centering
\setlength{\tabcolsep}{5pt}
\caption{Periodic Frozen-PINN adaptation on Allen--Cahn across five seeds (mean $\pm$ sample SD; details in Section~\ref{app:allen-cahn}).}
\label{tab:frozen-pinn-repair}
\begin{tabularx}{\textwidth}{@{}>{\raggedright\arraybackslash}Xr>{\raggedright\arraybackslash}Xrr@{}}
\toprule
Periodic Frozen-PINN formulation & Outer features $P$ & Whole relative $L^2$ & Initial error & Final error \\
\midrule
Unmodified KS periodic basis & 100 & 2.07e+0 $\pm$ 7.0e-5 & 1.52e+0 & 2.03e+0 \\
$+$ constant outer mode & 101 & 1.88e+0 $\pm$ 1.8e-4 & 1.41e+0 & 1.88e+0 \\
$+$ value-only $L^2$ initial projection & 101 & \textbf{6.23e-3 $\pm$ 1.7e-6} & 1.37e-3 & 1.90e-2 \\
\bottomrule
\end{tabularx}
\end{table}

\FloatBarrier
\subsection{Fixed-budget placement controls and shared-FFT nonlocal evaluation}
\label{app:construction-controls}

\paragraph{Incremental and simultaneous placement at fixed budget.} Holding the $\{ \text{Cauchy}, \text{tanh-derived}, \text{Gaussian} \}$ dictionary and per-interval coefficient count $P$ fixed (Table~\ref{tab:exact-k-full}, expanding main Table~\ref{tab:fixed-budget-construction}), both incremental one-block-at-a-time and simultaneous $K$-block static or random placement leave $O(10^{-1}$--$10^0)$ solution errors, whereas Block-OLS selection and local $(c,d)$ refinement reduce both solution error and the held-out off-grid PDE residual RMS by three to five orders of magnitude. Supplying a Cauchy-enriched dictionary alone is therefore insufficient; the sharp drop in the unsupervised off-grid residual ($1.00\times10^{-6}$ on Benjamin--Ono and $7.05\times10^{-6}$ on wide Peregrine) explains how the solver identifies accurate feature geometry without interior solution labels.

\begin{table}[!htbp]
\centering
\setlength{\tabcolsep}{5pt}
\caption{Fixed-budget construction controls at matched per-interval linear coefficient count $P$: whole-field relative $L^2$ error and held-out off-grid PDE residual RMS. Deterministic arms have no seed variance; random arms report mean $\pm$ population SD over five seeds.}
\label{tab:exact-k-full}
\begin{tabularx}{\textwidth}{@{}>{\raggedright\arraybackslash}X>{\raggedright\arraybackslash}Xrr>{\raggedright\arraybackslash}X@{}}
\toprule
Problem (budget) & Construction protocol & $P$ & Relative $L^2$ & Residual RMS \\
\midrule
Benjamin--Ono ($K=5$) & Block-OLS + local refine & 77 & \textbf{8.52e-6} & \textbf{1.00e-6} \\
 & Block-OLS (coarse grid) & 77 & 2.91e-2 & 8.65e-4 \\
 & Fixed pool (incremental) & 77 & 9.29e-1 & 5.04e-3 \\
 & Random pool (incremental, 5 seeds) & 77 & 1.01e+0 $\pm$ 3.3e-2 & 5.47e-3 \\
 & Random pool (simultaneous, 5 seeds) & 77 & 9.92e-1 $\pm$ 4.9e-3 & 4.23e-3 \\
\midrule
Voigt ($K=13$) & Block-OLS + local refine & 189 & \textbf{2.60e-5} & \textbf{9.26e-6} \\
 & Block-OLS (coarse grid) & 189 & 3.19e-5 & 1.93e-5 \\
 & Fixed pool (incremental) & 189 & 1.23e-1 & 3.22e-2 \\
 & Random pool (incremental, 5 seeds) & 189 & 1.14e-1 $\pm$ 1.9e-2 & 2.74e-2 \\
 & Random pool (simultaneous, 5 seeds) & 189 & 6.81e-1 $\pm$ 1.0e-1 & 4.12e-2 \\
\midrule
Peregrine, wide ($K=5$) & Block-OLS + local refine & 154 & \textbf{1.46e-6} & \textbf{7.05e-6} \\
 & Block-OLS (coarse grid) & 154 & 1.16e-3 & 1.28e-3 \\
 & Fixed pool (incremental) & 154 & 4.69e-1 & 7.92e-2 \\
 & Random pool (incremental, 5 seeds) & 154 & 4.75e-1 $\pm$ 1.1e-2 & 6.30e-2 \\
 & Random pool (simultaneous, 5 seeds) & 154 & 3.48e-1 $\pm$ 5.1e-3 & 7.83e-2 \\
\bottomrule
\end{tabularx}
\end{table}

\paragraph{Shared padded-FFT nonlocal operator evaluation.} Disabling the closed-form Cauchy Hilbert and fractional-Laplacian formulas (Appendix~\ref{app:structure}, Eq.~\ref{eq:hilbert}) on Benjamin--Ono and Voigt and forcing all five family configurations to evaluate the nonlocal operator via the identical 65,536-node padded FFT on $[-800,800)$ preserves the same accuracy order ($4.22\times10^{-7}\to4.04\times10^{-7}$ on Benjamin--Ono and $6.74\times10^{-6}\to9.31\times10^{-6}$ on Voigt; Table~\ref{tab:shared-fft}). Under shared numerical operator evaluation, Mixed CAPINN remains $1{,}119\times$ more accurate than $\tanh$ on Benjamin--Ono and $24.9\times$ more accurate than No~C on Voigt. The gain comes from the Cauchy basis profile rather than the closed-form operator shortcut.

\begin{table}[!htbp]
\centering

\setlength{\tabcolsep}{3.8pt}
\caption{Isolating basis shape from nonlocal operator evaluation on Benjamin--Ono and Voigt (relative $L^2$ error). ``Default'' uses analytic Hilbert/fractional-Laplacian formulas for Cauchy blocks and padded FFT for tanh/Gaussian; ``Shared padded FFT'' forces every family to use the identical 65,536-node FFT on $[-800,800)$.}
\label{tab:shared-fft}
\begin{tabularx}{\textwidth}{@{}>{\raggedright\arraybackslash}X>{\raggedright\arraybackslash}Xrrrrr@{}}
\toprule
Problem & Operator & Cauchy & tanh & Gaussian & No C & Mixed \\
\midrule
Benjamin--Ono & Default & \textbf{4.22e-7} & 4.52e-4 & 2.55e-3 & 5.93e-4 & \textbf{4.22e-7} \\
Benjamin--Ono & Shared FFT$^a$ & \textbf{4.04e-7} & 4.52e-4 & 2.55e-3 & 5.93e-4 & \textbf{4.04e-7} \\
\midrule
Voigt, $t\in[0,2]$ & Default & 5.19e-5 & 2.65e-4 & 8.54e-4 & 2.32e-4 & \textbf{6.74e-6} \\
Voigt, $t\in[0,2]$ & Shared FFT & 5.35e-5 & 2.65e-4 & 8.54e-4 & 2.32e-4 & \textbf{9.31e-6} \\
\bottomrule
\end{tabularx}
\par\vspace{2pt}
\begin{minipage}{\textwidth}

$^a$ Doubling FFT resolution to $131{,}072$ nodes on $[-800,800)$ or $[-1600,1600)$ gives $4.04\times10^{-7}$ and $4.20\times10^{-7}$ for Mixed CAPINN on Benjamin--Ono.
\end{minipage}
\end{table}

\FloatBarrier
\subsection{Regional tail errors, pole alignment, and temporal basis renewal}
\label{app:tail-and-poles}

\begin{figure}[!htbp]
\centering
\includegraphics[width=0.96\textwidth]{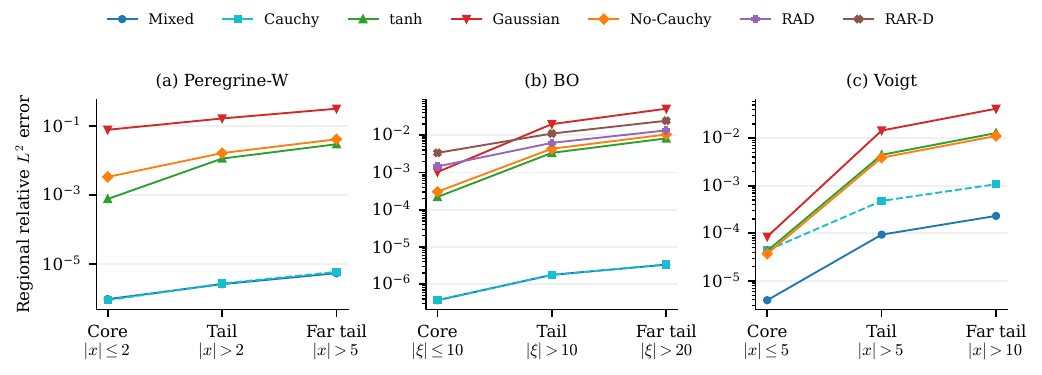}
\caption{Region-restricted relative $L^2$ errors from core to far field on wide Peregrine ($\psi-e^{\mathrm{i}t}$), Benjamin--Ono ($\xi=x-0.3t$), and Voigt. The middle and far-tail zones are nested regions; RAD and RAR-D report three-seed means.}
\label{fig:app-tail-progression}
\end{figure}

\paragraph{Core-to-far-tail error progression and quantitative pole alignment.} Across all non-Cauchy basis and adaptive-sampling arms (Figure~\ref{fig:app-tail-progression} and Table~\ref{tab:tail-progression-full}, expanding main Table~\ref{tab:tail-progression}), relative $L^2$ errors grow by $4.1\times$--$491\times$ from the core to the algebraic far tail, whereas Cauchy enrichment keeps far-tail errors at $3.35\times10^{-6}$ on Benjamin--Ono and $5.40\times10^{-6}$ on wide Peregrine. Table~\ref{tab:pole-alignment-metrics} summarizes the contribution-weighted and unweighted alignment of the dominant Cauchy blocks ($q_j\ge0.1$, carrying $>90\%$ of the summed block $L^2$ norms in Figure~\ref{fig:pole-geometry}) with the withheld analytic pole trajectories ($0.04\%$--$3.11\%$ in center and $1.83\%$--$2.54\%$ in distance).

\begin{table}[!htbp]
\centering
\setlength{\tabcolsep}{5pt}
\caption{Regional relative $L^2$ errors underlying Figure~\ref{fig:app-tail-progression} and main Table~\ref{tab:tail-progression}.}
\label{tab:tail-progression-full}
\begin{tabular}{@{}llrrr@{}}
\toprule
Problem (zone cutoffs) & Method / arm & Core & Mid-tail & Far-tail \\
\midrule
Peregrine, wide ($|x|\le2,>2,>5$) & Mixed & 9.52e-7 & \textbf{2.59e-6} & \textbf{5.40e-6} \\
 & Cauchy & \textbf{8.85e-7} & 2.71e-6 & 5.93e-6 \\
 & tanh & 7.74e-4 & 1.16e-2 & 3.02e-2 \\
 & No C & 3.39e-3 & 1.67e-2 & 4.20e-2 \\
 & Gaussian & 7.94e-2 & 1.69e-1 & 3.25e-1 \\
\midrule
Benjamin--Ono ($|\xi|\le10,>10,>20$) & Mixed / Cauchy & \textbf{3.70e-7} & \textbf{1.77e-6} & \textbf{3.35e-6} \\
 & tanh & 2.20e-4 & 3.37e-3 & 8.24e-3 \\
 & No C & 3.04e-4 & 4.34e-3 & 1.05e-2 \\
 & Gaussian & 1.03e-3 & 1.99e-2 & 5.16e-2 \\
 & PINN + RAD (3 seeds) & 1.45e-3 & 6.23e-3 & 1.35e-2 \\
 & PINN + RAR-D (3 seeds) & 3.36e-3 & 1.11e-2 & 2.45e-2 \\
\midrule
Voigt ($|x|\le5,>5,>10$) & Mixed & \textbf{3.91e-6} & \textbf{9.36e-5} & \textbf{2.32e-4} \\
 & No C & 3.72e-5 & 3.90e-3 & 1.11e-2 \\
 & tanh & 4.26e-5 & 4.47e-3 & 1.28e-2 \\
 & Cauchy & 4.37e-5 & 4.79e-4 & 1.08e-3 \\
 & Gaussian & 8.49e-5 & 1.45e-2 & 4.17e-2 \\
\bottomrule
\end{tabular}
\end{table}

\begin{table}[!htbp]
\centering
\setlength{\tabcolsep}{5pt}
\caption{Dominant Cauchy-block pole-alignment metrics ($q_j\ge0.1$; Share is the fraction of summed contribution norms $\|v_j\|_{L^2}/\sum_k\|v_k\|_{L^2}$, with center and width deviations normalized by exact pole depth $d^*(t)$). Because multiple nearby poles and small correction blocks can represent the same real-axis profile and contribution norms can cancel, these statistics measure post-hoc geometric alignment rather than unique inverse pole identification.}
\label{tab:pole-alignment-metrics}
\begin{tabular}{@{}lrrrr@{}}
\toprule
Problem & Share ($q_j\ge0.1$) & Center error & Width error & Unweighted width error \\
\midrule
Peregrine, wide & $91.5\%$ & $0.04\%$ & $2.54\%$ & $3.52\%$ \\
Benjamin--Ono & $90.6\%$ & $3.11\%$ & $1.83\%$ & $2.28\%$ \\
\bottomrule
\end{tabular}
\end{table}

\paragraph{Temporal basis renewal on 1D-Reaction.} On 1D-Reaction ($u_t=5u(1-u)$ on $[0,2\pi]\times[0,1]$ across 10 intervals), rebuilding the basis on each interval adapts both family composition and feature scale as the initial Gaussian pulse sharpens into a domain-filling logistic front. The line and periodic dictionaries select $19/47/93$ and $42/50/65$ Cauchy/tanh-derived/Gaussian blocks overall ($L^2=6.07\times10^{-5}$ and $1.87\times10^{-4}$), placing narrow $\tanh$ and Cauchy blocks near the active transition layers while broadening the median Gaussian width from $0.56$ on the initial pulse to $2.46$ across the late plateau.

\FloatBarrier
\subsection{Representation beyond individual feature families}
\label{app:extended-1d}

A supplied feature family specifies the available atoms, not the full range of solution profiles that their combinations can approximate. CAPINN selects and refines atoms within a prescribed dictionary; it does not invent symbolic families. We examine the distinction through two complementary tests: known-profile fitting measures the capacity of multiscale spans to represent regularized logarithmic and fractional-power profiles, while six Airy and Bessel differential equations test residual-guided construction with the original Cauchy, tanh-derived and Gaussian dictionary (CTG). An extended dictionary (+Ai,J) then tests the additional benefit of explicitly supplying related special functions.

\paragraph{Representation capacity: regularized logarithmic and fractional-power profiles.}
On $[-1,1]$, we consider $\log(x^2+\varepsilon^2)$, $(x^2+\varepsilon^2)^{1/2}$ and $(x^2+\varepsilon^2)^{1/4}$ with $\varepsilon=0.02$. All three are smooth on the real interval. The Cauchy span contains a constant and $K$ even channels $(x^2+d_j^2)^{-1}$ centered at zero. The No~C span contains a constant, $K/2$ Gaussian channels and $K/2$ $\operatorname{sech}^2$ channels, also centered at zero. Each span therefore has $K+1$ fitted coefficients. Widths are geometrically spaced over the specified interval; each No~C family uses $K/2$ widths.

Coefficients are fitted by least squares on 2,001 uniform nodes, with relative singular-value cutoff $10^{-14}$. Table~\ref{tab:log-branch} reports $\|\hat f-f\|_2/\|f\|_2$ on those same nodes. These are discrete fitting errors for known functions, rather than independent test errors or PDE-solution errors. No residual-guided block selection is used in this span test.

\begin{table}[!htbp]
\centering
\setlength{\tabcolsep}{4pt}
\caption{Discrete fitting errors for regularized profiles, with $K+1$ coefficients in each span. Both tested width intervals are shown; neither endpoint is set from $\varepsilon$. The lower endpoint is twice the grid spacing, while the upper endpoints are the domain half-width $1$ and the wider comparison value $20$.}
\label{tab:log-branch}
\begin{tabular}{@{}lrrrrr@{}}
\toprule
 & & \multicolumn{2}{c}{$d\in[0.002,20]$} & \multicolumn{2}{c}{$d\in[0.002,1]$} \\
\cmidrule(lr){3-4}\cmidrule(lr){5-6}
Profile & $K$ & Cauchy & No C & Cauchy & No C \\
\midrule
$\log(x^2+\varepsilon^2)$ & 16 & 9.63e-06 & 6.36e-04 & 1.00e-04 & 6.35e-05 \\
$(x^2+\varepsilon^2)^{1/2}$ & 16 & 2.42e-07 & 1.16e-04 & 5.61e-04 & 9.36e-05 \\
$(x^2+\varepsilon^2)^{1/4}$ & 16 & 1.06e-06 & 1.88e-04 & 1.52e-04 & 3.87e-05 \\
$\log(x^2+\varepsilon^2)$ & 32 & 1.38e-09 & 7.38e-07 & 4.78e-07 & 5.15e-10 \\
$(x^2+\varepsilon^2)^{1/2}$ & 32 & 5.75e-09 & 6.93e-08 & 3.33e-06 & 6.99e-11 \\
$(x^2+\varepsilon^2)^{1/4}$ & 32 & 1.02e-09 & 1.48e-07 & 8.08e-07 & 1.28e-10 \\
\bottomrule
\end{tabular}
\end{table}

At $K=32$, the wider Cauchy span fits these non-rational profiles to errors of $1.02\times10^{-9}$--$5.75\times10^{-9}$ without logarithmic or fractional-power atoms. Scale coverage matters: on the narrower interval, No~C is more accurate for all three profiles at both displayed sizes. The result establishes accurate finite-span fitting on the sampled real interval, with performance dependent on the available scales. It does not test an unregularized real-axis singularity or identify a complex branch cut.

\paragraph{Residual-guided construction without Airy or Bessel atoms.}
Across six Airy and Bessel differential equations, CTG constructs approximations from equation residuals and prescribed initial or boundary data, without fitting interior reference values. It reaches relative $L^2$ errors of $1.46\times10^{-8}$ on the Airy initial-value problem and $4.96\times10^{-8}$ on the unit-weighted Bessel problem (Table~\ref{tab:airy-bessel}). Thus accurate representations of these solutions can be constructed without including their named special functions.

CTG fits at most 33 linear coefficients for the ODEs and 198 for the space--time problems, compared with 34 and 204 for SWIM-33. These counts exclude feature geometry. Under the recorded settings, CTG has lower solution error than the displayed PINN and PIG configurations on all six tasks and lower error than SWIM-33 on four. The larger SWIM-256 basis, with 257 and 1,542 linear coefficients, is more accurate than CTG on all six tasks. These comparisons characterize accuracy at the stated linear-coefficient budgets, not matched total parameters or computation.

\begin{figure}[!htbp]
\centering
\includegraphics[width=0.98\textwidth]{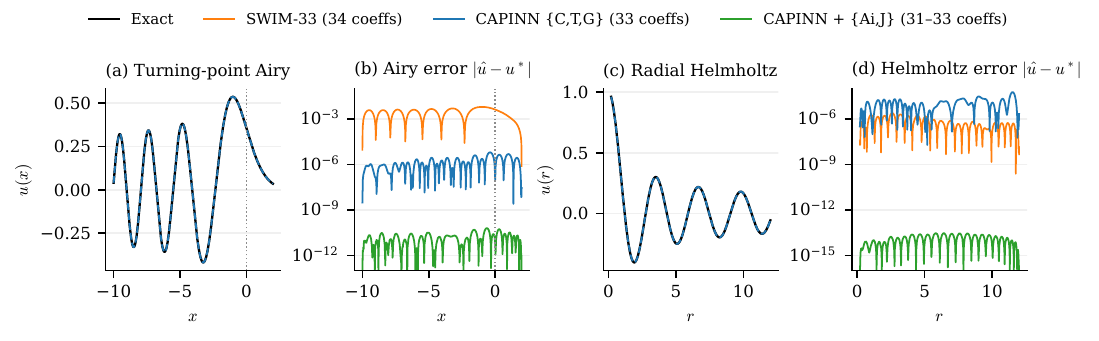}
\caption{Airy and radial Helmholtz tests using CTG and the extended dictionary at a cap of 16 blocks. (a--b) Airy $u''-xu=0$ on $[-10,2]$, with the turning point $x=0$ marked by a dotted line. (c--d) Radial Helmholtz $u_{rr}+u_r/r+4u=0$ on $[0.2,12]$, with reference $J_0(2r)$. The prescribed data are specified in the text.}
\label{fig:app-airy-bessel}
\end{figure}

\paragraph{Using an explicitly enriched dictionary.}
The extended dictionary adds paired channels $[\operatorname{Ai}((x-c)/d),\operatorname{Ai}'((x-c)/d)]$ and $[J_0((x-c)/d),J_1((x-c)/d)]$ to CTG. Their residual-response columns enter the same block-scoring and coefficient-fitting procedure. The supplied extension reduces turning-point Airy error from $6.93\times10^{-6}$ to $2.49\times10^{-10}$ and radial Helmholtz error from $5.95\times10^{-5}$ to $6.03\times10^{-14}$ (Figure~\ref{fig:app-airy-bessel}). These gains demonstrate how construction can exploit additional problem-relevant functions; they are distinct from the original dictionary's ability to approximate these solutions.

\paragraph{Airy and Bessel equations: prescribed data.}
The six differential-equation tests use the following domains and constraints. Initial and boundary values are supplied as stated below; interior reference values are used for evaluation.
\begin{enumerate}
\item \emph{Airy initial-value ODE:} $u''-xu=0$ on $[-2,3]$, with $u(0)=1$ and $u'(0)=0$. The reference is the corresponding linear combination of $\operatorname{Ai}$ and $\operatorname{Bi}$. The equation is collocated at 501 uniform nodes and evaluated at 1,000 nodes.
\item \emph{Turning-point Airy:} $u''-xu=0$ on $[-10,2]$, with $u(-10)=\operatorname{Ai}(-10)$ and $u(2)=\operatorname{Ai}(2)$. The reference $\operatorname{Ai}(x)$ oscillates for negative $x$ and decays for positive $x$. A 513-node grid supplies 511 interior PDE nodes and the two endpoints; evaluation uses 1,025 nodes.
\item \emph{KdV--Airy wave:} $u_t+u_{xxx}=0$ on $[-10,4]\times[1,1.5]$, with reference $u^*(x,t)=(3t)^{-1/3}\operatorname{Ai}(x/(3t)^{1/3})$. The fit uses $u(x,1)=u^*(x,1)$ and both $u=u^*$ and $u_x=u_x^*$ at both spatial endpoints. Thus this test supplies compatible value and derivative traces, rather than only endpoint values. It uses one time interval, six Chebyshev time modes, $161\times9$ PDE collocation nodes and $257\times21$ evaluation nodes.
\item \emph{Bessel initial-value ODE:} $u''+u'/x+u=0$ on $(0,10]$, with $u(0)=1$ and $u'(0)=0$, and reference $J_0(x)$. On a 270-node grid including zero, the axis row is $2u''(0)+u(0)=0$, the regular limit for a smooth solution satisfying $u'(0)=0$. Evaluation uses 1,000 nodes. This is the unit-weighted residual formulation.
\item \emph{Radial Helmholtz:} $u_{rr}+u_r/r+4u=0$ on $[0.2,12]$, with $u(0.2)=J_0(0.4)$ and $u(12)=J_0(24)$. The fit additionally uses the compatible derivative datum $u_r(0.2)=-2J_1(0.4)$. This extra datum is part of the tested protocol. A 513-node grid supplies 511 interior PDE nodes and the two endpoints; evaluation uses 1,025 nodes.
\item \emph{Cylinder diffusion:} $ru_t-\nu(ru_{rr}+u_r)=0$ for $0<r<5$, $t\in[0,0.5]$, with $\nu=0.1$. The prescribed data are $u(r,0)=J_0(2r)$, axis symmetry $u_r(0,t)=0$, and $u(5,t)=e^{-0.4t}J_0(10)$. The exact separable solution is $u^*(r,t)=e^{-0.4t}J_0(2r)$. The fit uses one time interval, six temporal modes, 161 initial-data nodes, and $159\times9$ interior PDE nodes; evaluation uses $257\times21$ nodes.
\end{enumerate}

\paragraph{Candidate geometry and coefficient fitting.}
Each family uses nine geometrically spaced candidate widths and a uniform center grid, as listed in Table~\ref{tab:d4-search-settings}. All six tests use four local refinement rounds in center and log-width and a cap of 16 blocks. The table records the actual configurations; these runs do not all use a common mesh-to-domain width rule. In particular, the Helmholtz center pool includes zero although the PDE domain starts at $0.2$.

\begin{table}[!htbp]
\centering
\setlength{\tabcolsep}{4pt}
\caption{CAPINN candidate pools for the recorded Airy/Bessel runs. Each width interval contains nine geometric samples per family. The center range also bounds local center refinement.}
\label{tab:d4-search-settings}
\begin{tabular}{@{}llrl@{}}
\toprule
Task & Center range & Centers & Width interval \\
\midrule
Airy initial-value ODE & $[-2,3]$ & 33 & $[0.02,2.5]$ \\
Turning-point Airy & $[-10,2]$ & 33 & $[24/512,6]$ \\
KdV--Airy wave & $[-10,4]$ & 25 & $[0.15,6]$ \\
Bessel initial-value ODE & $[0,10]$ & 33 & $[20/269,5]$ \\
Radial Helmholtz & $[0,12]$ & 33 & $[23.6/512,6]$ \\
Cylinder diffusion & $[0,5]$ & 25 & $[0.0625,2.5]$ \\
\bottomrule
\end{tabular}
\end{table}

These linear test implementations score candidate blocks by their residual-response columns, refine their geometry, and refit all coefficients by truncated-SVD least squares after each addition. Initial and boundary constraint rows are multiplied by 50 for the ODE tests and by 20 for the time-dependent tests. The relative SVD cutoff is $10^{-12}$ except for KdV--Airy, which uses $10^{-7}$. Construction runs to 16 blocks and retains the best prefix among the constructed models. For the Airy and Bessel initial-value ODEs, the prefix score uses PDE residuals at independent midpoint nodes together with the prescribed data constraints. The other four tests use training-residual RMS plus a $10^{-10}$ penalty on the norm of column-scaled coefficients. Thus independent midpoint validation is specific to the two initial-value ODEs in this study.

\begin{table}[!htbp]
\centering
\setlength{\tabcolsep}{4.8pt}
\caption{Relative discrete $L^2$ solution errors on the evaluation grids. CTG uses Cauchy, tanh-derived and Gaussian blocks; +Ai,J adds Airy and Bessel blocks. SWIM-33 and SWIM-256 use 33 and 256 frozen features. Entries are single recorded runs; PINN and PIG show the lowest solution error among the evaluated configurations for each task. The compact CTG/SWIM-33 comparison concerns fitted linear coefficient counts, not matched total parameters or computation.}
\label{tab:airy-bessel}
\begin{tabularx}{\textwidth}{@{}>{\raggedright\arraybackslash}Xrrrrrr@{}}
\toprule
Task & PINN & PIG & SWIM-33 & SWIM-256 & CTG & +Ai,J \\
\midrule
Airy ODE ($[-2,3]$) & 5.10e-4 & 7.38e-1 & 9.92e-7 & \textbf{7.05e-10} & 1.46e-8 & 1.30e-8 \\
Turning-point Airy ($[-10,2]$) & 1.00e+0 & 4.29e-2 & 1.15e-2 & 7.51e-9 & 6.93e-6 & \textbf{2.49e-10} \\
KdV--Airy wave ($[-10,4]\times[1,1.5]$) & 9.61e-3 & 2.80e-3 & 2.74e-3 & 1.43e-4 & 1.44e-4 & \textbf{1.42e-4} \\
Bessel ODE ($[0,10]$) & 6.39e-3 & 1.12e-4 & 1.60e-8 & \textbf{3.86e-12} & 4.96e-8 & 1.99e-10 \\
Radial Helmholtz ($[0.2,12]$) & 4.38e-1 & 1.14e-4 & 3.37e-6 & 2.37e-9 & 5.95e-5 & \textbf{6.03e-14} \\
Cylinder diffusion ($[0,5]\times[0,0.5]$) & 6.68e-3 & 6.55e-1 & 1.40e-6 & 2.43e-9 & 7.19e-8 & \textbf{6.94e-11} \\
\bottomrule
\end{tabularx}
\end{table}

\FloatBarrier

\subsection{Two-dimensional and structured high-dimensional PDEs}
\label{app:2d-pdes}
\label{app:high-d}

\paragraph{Two-dimensional steady Navier--Stokes.} Tables~\ref{tab:ns-sine-multigrid} and~\ref{tab:ns-unit-lid} expand main Table~\ref{tab:ns-2d} and Figure~\ref{fig:ns-2d} on steady 2D lid-driven cavity Navier--Stokes on $[0,1]^2$. At $\mathrm{Re}=100$, Mixed CAPINN ($894$ linear coefficients and $396$ geometry scalars across 61 Cauchy and 38 Gaussian blocks; $1{,}290$ total scalars) achieves $6.65\times$ lower full-vector velocity error than parameter-matched 2D PIG ($1{,}291$ scalars trained on the same $97^2$ interior and $4\times97$ boundary collocation points) across both $193^2$ and $385^2$ Taylor--Hood FEM128 grids. At $\mathrm{Re}=500$, Mixed CAPINN matches PGCAN on COMSOL ($1.45\%$ vs.\ $1.42\%$ speed error) and improves on single-family and fixed-Gaussian controls by $1.6\times$--$4.1\times$. On the singular unit-lid cavity ($u_{\mathrm{lid}}=1$, $\mathrm{Re}=100$; Table~\ref{tab:ns-unit-lid}), three Sobol construction seeds evaluated without corner cropping reach $2.75\%$--$3.68\%$ full-domain vector error against FEM96 and $0.22\%$--$0.25\%$ centerline RMS against \citet{ghia1982high}, versus $8.91\%$--$9.07\%$ for validation-tuned fixed Gaussians.

\begin{table}[!htbp]
\centering
\setlength{\tabcolsep}{5pt}
\caption{Sine-lid Navier--Stokes multi-grid evaluations at $\mathrm{Re}=100$ (against FEM128 and COMSOL) and family/placement controls at $\mathrm{Re}=500$ on COMSOL.}
\label{tab:ns-sine-multigrid}
\begin{tabularx}{\textwidth}{@{}>{\raggedright\arraybackslash}X>{\raggedright\arraybackslash}Xrr@{}}
\toprule
Setting / Method & Evaluation / Basis configuration & Vector error & Speed error \\
\midrule
Sine-lid $\mathrm{Re}=100$: CAPINN Mixed & $193^2$ FEM128 (adaptive $\{C,G\}$) & \textbf{0.0228\%} & \textbf{0.0156\%} \\
Sine-lid $\mathrm{Re}=100$: PIG local (3 seeds) & $193^2$ FEM128 ($1{,}291$ scalars) & 0.1518\% & 0.1148\% \\
Sine-lid $\mathrm{Re}=100$: CAPINN Mixed & $385^2$ FEM128 (adaptive $\{C,G\}$) & \textbf{0.0226\%} & \textbf{0.0156\%} \\
Sine-lid $\mathrm{Re}=100$: PIG local (3 seeds) & $385^2$ FEM128 ($1{,}291$ scalars) & 0.1516\% & 0.1154\% \\
Sine-lid $\mathrm{Re}=100$: CAPINN Mixed & COMSOL (adaptive $\{C,G\}$) & \textbf{0.0384\%} & \textbf{0.0279\%} \\
\midrule
Sine-lid $\mathrm{Re}=500$: CAPINN Mixed & COMSOL (adaptive $\{C,G\}$) & \textbf{1.52\%} & \textbf{1.45\%} \\
Sine-lid $\mathrm{Re}=500$: CAPINN Cauchy & COMSOL (adaptive $C$) & 2.44\% & 2.36\% \\
Sine-lid $\mathrm{Re}=500$: CAPINN Gaussian & COMSOL (adaptive $G$) & 2.59\% & 2.52\% \\
Sine-lid $\mathrm{Re}=500$: Fixed Gaussian & COMSOL (fixed Chebyshev grid, $w=0.5$) & 6.36\% & 5.94\% \\
\bottomrule
\end{tabularx}
\end{table}

\begin{table}[!htbp]
\centering
\setlength{\tabcolsep}{5pt}
\caption{Singular unit-lid Navier--Stokes at $\mathrm{Re}=100$: full-domain vector error ($\%$, 3 seeds $\pm$ sample SD) against FEM96 and 34-point Ghia centerline RMS \citep{ghia1982high}. For Fixed Gaussian, the three FEM96 rows use the validation-selected width multiplier $0.5$ ($12.33\%$ on $193^2$ at default width), while $^a$ reports the default-width centerline RMS.}
\label{tab:ns-unit-lid}
\begin{tabularx}{\textwidth}{@{}>{\raggedright\arraybackslash}Xrrr>{\raggedright\arraybackslash}X@{}}
\toprule
Evaluation & Cauchy & Gaussian & Mixed & Fixed Gaussian \\
\midrule
$97^2$ FEM96 ($\%$) & \textbf{2.99 $\pm$ 0.06} & 5.70 $\pm$ 0.59 & 3.68 $\pm$ 0.68 & 9.07 \\
$193^2$ FEM96 ($\%$) & \textbf{2.83 $\pm$ 0.07} & 5.51 $\pm$ 0.60 & 3.49 $\pm$ 0.66 & 8.93 \\
$385^2$ FEM96 ($\%$) & \textbf{2.75 $\pm$ 0.08} & 5.46 $\pm$ 0.61 & 3.41 $\pm$ 0.67 & 8.91 \\
\midrule
Ghia 34-pt centerline RMS & 2.53e-3 $\pm$ 8.1e-6 & 4.10e-3 $\pm$ 9.0e-4 & \textbf{2.19e-3 $\pm$ 3.0e-4} & 1.19e-2$^a$ \\
\bottomrule
\end{tabularx}
\end{table}

\paragraph{Time-dependent $(2+1)$D KP-I lump propagation.} On $(2+1)$D KP-I lump propagation ($(u_t+6uu_x+u_{xxx})_x-3u_{yy}=0$ in coupled form $v_x=u_y$ over 10 time intervals on $[-8,8]^2\times[0,0.5]$ for the exact translating lump $u(x,y,t)=4\,[1+y^2-(x-3t)^2]/[1+(x-3t)^2+y^2]^2$; Table~\ref{tab:kpi-full}), 2D radial Cauchy blocks reduce full-time relative $L^2$ error by $15.8\times$ relative to matched 2D radial Gaussians ($3.35\times10^{-3}$ vs.\ $5.30\times10^{-2}$ at $K=32$ blocks/interval) and by $8.3\times$ relative to static initial-condition Cauchy placement without per-interval geometry renewal ($2.78\times10^{-2}$).

\begin{table}[!htbp]
\centering
\setlength{\tabcolsep}{5pt}
\caption{$(2+1)$D KP-I lump propagation across radial basis families, per-interval block budgets $K$, and fixed-initial-geometry controls (3-seed mean $\pm$ sample SD; $P_{\max}$ counts real linear coefficients across $(u,v)$ per interval).}
\label{tab:kpi-full}
\begin{tabularx}{\textwidth}{@{}>{\raggedright\arraybackslash}X>{\raggedright\arraybackslash}Xrr>{\raggedright\arraybackslash}X@{}}
\toprule
Radial basis and construction protocol & Blocks/int.\ $K$ & $P_{\max}$ & Space--time $L^2$ & Final-interval tail \\
\midrule
2D Radial Cauchy (adaptive per interval) & 32 & 582 & \textbf{3.35e-3 $\pm$ 1.8e-4} & \textbf{2.31e-3} \\
2D Radial Cauchy (fixed initial geometry) & 32 & 582 & 2.78e-2 $\pm$ 1.2e-2 & 7.35e-2 \\
2D Radial Gaussian (adaptive per interval) & 32 & 582 & 5.30e-2 $\pm$ 1.6e-2 & 4.86e-2 \\
\midrule
2D Radial Cauchy (adaptive per interval) & 16 & 294 & \textbf{2.33e-2 $\pm$ 3.6e-3} & \textbf{2.58e-2} \\
2D Radial Cauchy (fixed initial geometry) & 16 & 294 & 9.69e-2 $\pm$ 5.4e-2 & 1.70e-1 \\
2D Radial Gaussian (adaptive per interval) & 16 & 294 & 1.65e-1 $\pm$ 1.6e-2 & 1.34e-1 \\
\bottomrule
\end{tabularx}
\end{table}

\paragraph{Structured higher-dimensional PDEs ($5$D--$100$D).} On rotationally symmetric $5$D--$100$D benchmarks using isotropic radial blocks $r=\|\mathbf{x}-\mathbf{c}\|_2$ on the ambient coordinates $\mathbf{x}\in\mathbb{R}^d$ (including the ambient $d$-dimensional Laplacian; main Table~\ref{tab:high-d}), residual-guided selection retains Cauchy blocks on algebraic initial profiles and selects zero Cauchy blocks on smooth polynomial heat:
\begin{enumerate}
\item \emph{Whole-space nonlinear Allen--Cahn ($10$D and $50$D; \citealp{han2018solving}):} $u_t=\Delta u+u-u^3$ on $\mathbb{R}^d\times[0,0.3]$ with rational initial condition $u(\mathbf{x},0)=(2+0.4\|\mathbf{x}\|_2^2)^{-1}$ ($6$ intervals, $4$ temporal modes, $K\le 6$ blocks/interval; $147{,}456$ scrambled Sobol $\mathcal{N}(0,0.6I_d)$ evaluation points; radial BDF reference coarse--fine gap $1.62\times10^{-6}$ in $10$D and $1.43\times10^{-7}$ in $50$D). Mixed CAPINN reduces error by $39.5\times$ and $110.5\times$ over No~C ($3.04\times10^{-6}$ and $1.71\times10^{-5}$), whereas a random-placement control without Block-OLS or refinement gives $6.16\times10^{-2}$ ($10$D) and $9.13\times10^{-2}$ ($50$D).
\item \emph{Unit-ball Neumann heat (HNd, $5$D and $10$D; \citealp{hao2024pinnacle}):} $u_t-\Delta u/d=-(\|\mathbf{x}\|_2^2/d)\exp(\|\mathbf{x}\|_2^2/2+t)$ on $\|\mathbf{x}\|_2\le 1$, $t\in[0,1]$, with exact Neumann boundary condition $\partial_n u=\exp(1/2+t)$ and exact solution $u^*(\mathbf{x},t)=\exp(\|\mathbf{x}\|_2^2/2+t)$ ($5$ intervals, $4$ temporal modes).
\item \emph{Unit-ball polynomial heat ($100$D; \citealp{datar2024sampled}):} $u_t-\Delta u=0$ on $\|\mathbf{x}\|_2\le 1$, $t\in[0,1]$, with exact Dirichlet boundary data for $u^*(\mathbf{x},t)=t+\|\mathbf{x}\|_2^2/(2d)$, where Mixed CAPINN selects zero Cauchy blocks (C/T/G = 0/5/25) and reaches $6.62\times10^{-15}\pm1.25\times10^{-16}$ in $5.41\,\mathrm{s}$ on GPU.
\end{enumerate}
\FloatBarrier

\end{document}